\documentclass[letterpaper]{article} %
\usepackage{aaai2027_appendix}  %
\usepackage[hyphens]{url}  %
\usepackage{graphicx} %
\usepackage{natbib}  %
\usepackage{caption} %
\usepackage{algorithm}
\usepackage{algorithmic}

\usepackage{amsmath} %
\usepackage{amsfonts}
\usepackage{booktabs}
\usepackage{amssymb}  %
\usepackage{xcolor}   %
\usepackage{pifont}
\usepackage{makecell}  %
\usepackage{multirow}
\usepackage{array}
\usepackage[table]{xcolor}
\usepackage{subfig}
\usepackage{subcaption}

\usepackage{titlesec}
\usepackage{xcolor}
\usepackage{listings}
\usepackage{float}
\usepackage{placeins}

\definecolor{pyblue}{RGB}{30,80,160}
\definecolor{pygreen}{RGB}{40,120,70}
\definecolor{pypurple}{RGB}{140,50,140}%

\lstdefinestyle{pythonpaper}{
    language=Python,
    backgroundcolor=\color{white},
    basicstyle=\ttfamily\scriptsize,
    keywordstyle=\color{pyblue}\bfseries,
    commentstyle=\color{pygreen},
    stringstyle=\color{pypurple},
    showstringspaces=false,
    breaklines=true,
    columns=fullflexible,
    frame=none,
    aboveskip=2pt,
    belowskip=2pt
}

\floatstyle{ruled}
\newfloat{code}{t}{loc}
\floatname{code}{Code}
\usepackage{newfloat}
\usepackage{listings}
\DeclareCaptionStyle{ruled}{labelfont=normalfont,labelsep=colon,strut=off} %
\floatstyle{ruled}
\newfloat{listing}{tb}{lst}{}
\floatname{listing}{Listing}
\newcommand{\instcell}[1]{%
  \parbox[c]{\linewidth}{%
    \raggedright
    \linespread{0.88}\selectfont
    #1%
  }%
}

\title{ReWARD: Cross-Domain Reward Estimation with Aligned Representation Directions for Level Generation via Reinforcement Learning}
\author{
    In-Chang Baek\textsuperscript{\rm 1},
    Geumhwan Hwang\textsuperscript{\rm 1},
    Zehua Jiang\textsuperscript{\rm 2},
    Julian Togelius\textsuperscript{\rm 2},
    KyungJoong Kim\textsuperscript{\rm 1}\corresponding
}
\affiliations{
    \textsuperscript{\rm 1}Gwangju Institute of Science and Technology, Gwangju, Republic of Korea\\
    \textsuperscript{\rm 2}New York University, Brooklyn, NY, USA\\
    inchang.baek@gm.gist.ac.kr, kjkim@gist.ac.kr
}

\newcommand{\std}[1]{$\pm{}${#1}}
\renewcommand{\std}[1]{%
  {\raisebox{0.15ex}{\scalebox{0.7}{$\pm$#1}}}%
}
\newcommand{\best}[1]{\textbf{#1}}
\newcommand{\secondbest}[1]{\underline{#1}}

\newcommand{\sigmark}[1]{%
  \rlap{\textsuperscript{\normalfont #1}}%
}

\newcommand{\method}{ReWARD} 

\begin{document}

\maketitle

\begin{abstract}
Recent research in Procedural Content Generation via Reinforcement Learning (PCGRL) has increasingly adopted natural-language instructions as a flexible and scalable conditioning modality for controllable game content generation.
A key step toward more generalizable PCGRL is to develop policies that reuse transferable design principles while adapting them to domain-specific conventions.
However, cross-domain generalization remains challenging because condition semantics are domain-dependent, while target-domain supervision is often sparse.
We propose \method{}, which aligns semantic representation directions across domains while preserving domain-specific condition meanings and predicts rewards for unannotated target-domain instructions.
In a five-fold domain-wise evaluation, our approach improves average unseen-domain controllability by 12.1\% relative to the strongest prior baseline, demonstrating effective adaptation under limited supervision across all five target domains.
\end{abstract}

\begin{links}
    \link{Project Page}{https://bic4907.github.io/ReWARD/}
    % \link{Code}{https://github.com/...}
    % \link{Extended version}{https://arxiv.org/abs/...}
\end{links}

\section{Introduction}
A central goal of procedural content generation via machine learning (PCGML) is to develop generative systems that can support diverse design domains rather than isolated content settings. PCGML has explored a broad range of approaches, including search-based methods, evolutionary algorithms, and reinforcement learning (RL) \cite{summerville2018pcgml}, with applications ranging from offline generation to AI-assisted applications \cite{delarosa2021mixed}.
Prior work has explored general and multi-domain level generation through search-based and constructive methods \cite{khalifa2016general,beaupre2018design}, whereas learning-based approaches such as generator distillation remain focused on individual domains \cite{nie2025moonshine}.
Together, these efforts reflect a growing interest in developing reusable generators that can operate across diverse domains while accommodating their distinct mechanics, structures, and design conventions.

\begin{figure}[!t]
    \centering
    \includegraphics[width=1.0\linewidth]{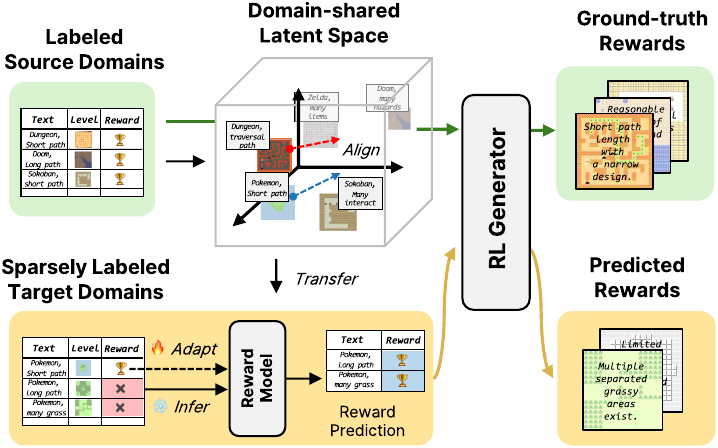}
    \caption{\textbf{ReWARD overview.} A shared latent space learned from multiple game domains enables reward inference for unlabeled domains, thereby improving reinforcement learning generalization to text inputs of unlabeled domains.}
    \label{fig:teasure}
\end{figure}

Procedural content generation via RL (PCGRL) provides a promising foundation by learning generation policies through environment interaction without requiring a corpus of training levels \cite{khalifa2020pcgrl}. Recent studies have extended its controllability \cite{earle2021learning}, scalable environments \cite{jiang2022learning,earle2024scaling}, 3D game domains \cite{jiang2022learning}, graph generation \cite{rupp2024g}, multi-agent settings \cite{earle2025video}, and reward coding \cite{baek2026pcgrllm}.
To broaden the modalities for controlling generation, prior work explored text conditioning through supervised instruction--level alignment \cite{baek2025ipcgrl,kim2026multi}, followed by representation learning with reduced reliance on paired supervision \cite{baek2025human}.
However, extending instruction-conditioned PCGRL across domains poses two challenges.
Equivalent design intents may be expressed differently across games, while the same condition may denote domain-specific targets.
Moreover, datasets collected from diverse sources often provide reward annotations for only a subset of domains, leaving many target-domain instructions unavailable for policy training.
A generalizable policy must therefore preserve domain-specific semantics while transferring condition--reward knowledge to sparsely annotated domains.

We propose \textbf{\method}, a cross-domain reward-transfer RL framework for instruction-conditioned content generation under limited reward supervision. As illustrated in Figure~\ref{fig:teasure}, it learns a domain-shared instruction--level space from labeled source domains, using contrastive learning and directional alignment to preserve domain-specific condition semantics while encouraging equivalent changes across domains. A structured reward model then adapts to sparse target annotations and infers the reward type and target condition of unlabeled instructions, converting them into executable rewards for the RL generator. This transfers condition--reward knowledge across domains and enables effective target-domain adaptation with limited supervision.

To address limited reward supervision and domain-dependent instruction grounding, we ask two central questions:
\textit{Can knowledge from labeled source domains support instruction grounding in a new target domain with limited reward annotations?}
Furthermore,
\textit{can cross-domain alignment improve the learning of fine-grained, domain-specific condition representations across multiple domains?}
Our results show that \method{} improves target-domain controllability under limited reward supervision while learning transferable, domain-aware representations.
Our key contributions are:

\begin{itemize}
    \item \textbf{Predictive reward transfer under limited supervision.}
    We expand supervision for RL training by introducing a reward estimator that transfers knowledge from labeled source domains to unannotated target-domain instructions.

    \item \textbf{Cross-domain representation alignment.}
    We propose a directional alignment objective that encodes semantically equivalent condition changes consistently across domains while preserving their domain-specific condition scales.
    
    \item \textbf{Cross-domain transfer analysis.}
    We provide insights into how inter-domain similarity and source--target specificity affect beneficial transfer through pairwise analysis across five domains.
\end{itemize}

\section{Related Work}

\subsubsection{Controllable and language-conditioned PCGRL.}
\label{sec:bg_pcgrl}
PCGRL \cite{khalifa2020pcgrl} formulates level generation as sequential decision-making, requiring no data or only a small dataset for policy alignment.
The level state \(s_t\) represents the current game level, the action \(a_t\) modifies its tiles, and the reward \(r_t\) measures progress toward a specified design objective.
This formulation supports various level-design tasks, such as creating traversable paths and placing game objects.
To improve the reusability of trained generators across diverse design objectives, subsequent studies have increasingly focused on learning controllable policies that adapt their generation behavior to user-specified conditions.

Controllable PCGRL \cite{earle2021learning} extends this formulation by learning a conditional policy \(\pi(a \mid s,c)\), where a condition vector \(c\) specifies desired level properties and a parameterized reward function evaluates their satisfaction. This framework has been applied to 2D levels \cite{earle2021learning}. However, predefined scalar conditions provide a limited interface for expressing higher-level design intent. IPCGRL \cite{baek2025ipcgrl} addresses this limitation by incorporating a BERT-based text encoder \cite{devlin2019bert}, enabling natural-language instructions to condition the generation policy. Building on IPCGRL, MIPCGRL \cite{kim2026multi} learns objective-aware instruction representations to improve controllability under compositional multi-objective instructions.
VIPCGRL \cite{baek2025human} uses a small amount of human-provided demonstration data to align agent-generated content with human design styles, enabling more human-aligned controllable generation.

Despite these advances, instruction-conditioned PCGRL has primarily been studied within individual domains, leaving the cross-domain consistency of equivalent condition changes underexplored and potentially \textit{limiting cross-domain transfer}.
They are also constrained by \textit{limited reward supervision}, since reward-unannotated target instructions cannot contribute to policy learning, restricting generalization across diverse commands. This motivates domain-aware semantic alignment and reward prediction for sparsely annotated instructions.

\subsubsection{Semantic reward learning from multimodal representations.}
\label{sec:bg_shared_latent}
Contrastive multimodal representations have enabled semantic reward signals for RL training.
Building on CLIP's zero-shot alignment \cite{radford2021learning}, pretrained multimodal representations have been used for semantic evaluation and reward estimation \cite{hessel2021clipscore,rocamonde2024vision,sontakke2023roboclip}, while task-adapted representations support finer-grained control \cite{du2023vision,fu2024,ma2023liv}.
For procedural generation, VIPCGRL \cite{baek2025human} learns a task-adapted representation across text, levels, and sketches and uses their similarity as an auxiliary reward to align policy behavior with the given instruction.
However, existing task-adapted representations do not explicitly account for how condition semantics vary across domains.
In multi-domain settings, the same qualitative descriptor can correspond to different spatial structures or numerical goals depending on the domain.

This raises a central question: \textit{how can equivalent condition changes be aligned across domains without erasing the domain-specific grounding required for accurate control?}
Prior work has explored relational representation structures through global language-guided domain shifts \cite{dunlap2022using}, continuous target ordering \cite{zha2023rank}, and pairwise visual--textual directions \cite{yu2024clipceil}.
However, these studies mainly focus on shared ordering or cross-modal transformations at the global or instance level.
They do not explicitly address conditions that change along a shared scale but manifest as different structures across domains.
This motivates domain-aware semantic alignment and reward prediction in
sparsely annotated target domains.

\begin{figure}[!t]
    \centering
    \includegraphics[width=1.0\linewidth]{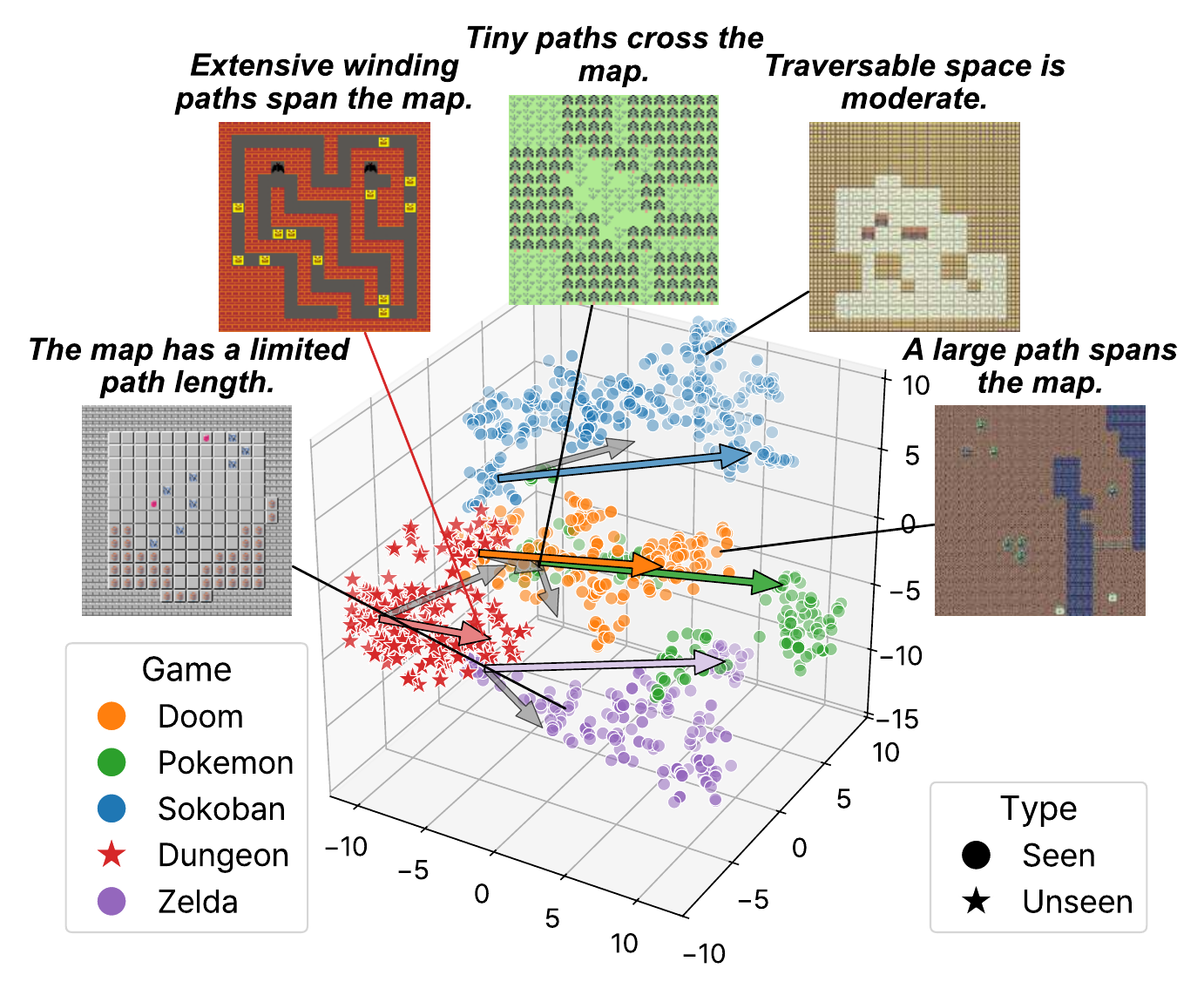}
    \caption{\textbf{Multi-domain shared representation.}
    Our representation preserves domain-specific structures for seen and unseen domains while aligning corresponding semantic directions across domains, as indicated by the arrows, to support transfer to unseen domains.}
    \label{fig:shared_rep}
\end{figure}

\begin{figure*}[!ht]
    \centering
    \includegraphics[width=1.0\linewidth]{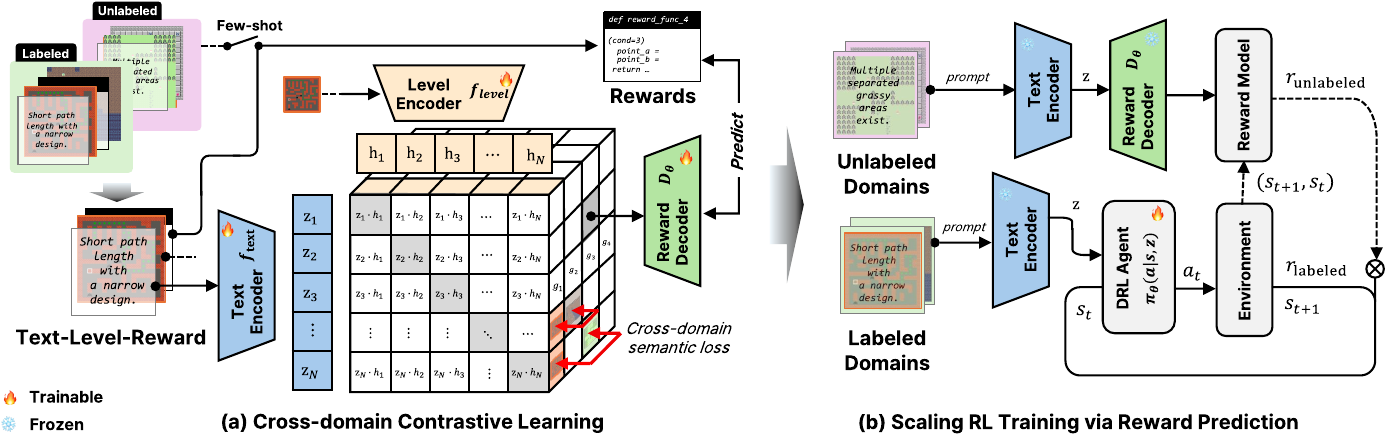}
    \caption{\textbf{ReWARD training procedure.} The proposed method follows a two-step training process: (a) learning a text–level shared representation and training a reward decoder on labeled instructions, and (b) training an RL agent on labeled and reward-unannotated instructions using rewards predicted from their text inputs by the frozen decoder.}
    \label{fig:overview}
\end{figure*}

\section{Dataset}
\label{sec:method_dataset}
We construct a multi-domain dataset of text--level pairs from five publicly available game domains: Doom and Zelda from the Video Game Level Corpus (VGLC) \cite{VGLC}, Dungeon level dataset from \cite{baek2025human}, Pok\'emon from \cite{merino2023five}, and Sokoban from the Boxoban dataset \cite{guez2019investigation}.
We preprocess all levels into a unified $\mathbf{s}_t \in \{0,1\}^{16 \times 16 \times 5}$, where tiles with equivalent functional roles across domains are mapped to the shared channels, following prior domain-independent level abstractions \cite{snodgrass2020multi}.
As the original datasets lack reward annotations, we construct them for controlled evaluation. During training, all source-domain annotations and only 3\% of target-domain annotations are exposed, leaving the remaining target-domain pairs reward-unannotated.
The resulting dataset contains 22K text--level pairs across five games and five level generation tasks.

Each level is paired with natural-language instructions using a controlled, game-specific vocabulary.
Functionally similar tiles are described using different game-specific object, item, or enemy terms.
Differences in their per-level counts and spatial arrangements create game-specific condition distributions, giving the same qualitative descriptor different numerical or structural targets across games.
We preserve these domain-specific terms and condition ranges in the instructions, requiring the RL policy to interpret each condition relative to the structure of its game domain.
Further dataset construction details are provided in Appendix~I.

\section{Methodology}
\label{sec:method}

Instruction-conditioned generation across multiple domains requires a shared condition space that captures transferable semantics while preserving how each condition is realized within a specific domain. \method{} learns such a domain-aware representation (Figure~\ref{fig:shared_rep}) and uses it to transfer reward knowledge to sparsely annotated target domains, enabling policy generalization to new domains (Figure~\ref{fig:overview}).

\label{sec:reward_decoder}
\subsubsection{Multi-domain text--level representation.}

Shared text--level representations can ground natural-language conditions in the structural properties of game levels, thereby supporting instruction-conditioned generation~\cite{baek2025human}. For reward transfer across domains, however, the representation must capture common condition semantics without discarding domain-specific realizations.
A pretrained text representation alone does not provide this structural grounding, while naively aligning multiple domains can obscure differences in how the same condition is realized.
We therefore learn a shared text--level space that preserves both transferable condition semantics and domain-specific level characteristics.

Given an instruction $x_i$ and its corresponding level $s_i$, the text and level encoders produce 64-dimensional representations:
\begin{equation}
    \mathbf{z}_i=f_{\mathrm{text}}(x_i),
    \qquad
    \mathbf{h}_i=f_{\mathrm{level}}(s_i).
\end{equation}
The text encoder consists of a frozen CLIP backbone~\cite{radford2021learning} followed by a trainable projection network, while the level encoder uses a trainable residual CNN and projection network.
Inspired by CoordConv \cite{liu2018intriguing}, we augment the level input with two coordinate channels for spatial context and spatially broadcast one-hot domain channels for domain context.

Because multiple instructions and levels can express the same design condition, we formulate text--level alignment as a symmetric multi-positive InfoNCE objective~\cite{khosla2020supervised}. Samples sharing the same domain, reward type, and target condition are treated as positives.
For a mini-batch indexed by $B$, let $\mathcal{P}(i)$ denote the positive set of sample $i$, and let $\ell_{ij}=\mathrm{sim}(\mathbf{z}_i,\mathbf{h}_j)$.
The contrastive loss is
\begin{equation}
\begin{aligned}
\mathcal{L}_{\mathrm{con}}
=
-\frac{1}{2|B|}
\sum_{i\in B}
\Bigg[
&
\log
\frac{
    \sum_{j\in\mathcal{P}(i)}
    \exp(\ell_{ij}/\tau)
}{
    \sum_{k\in B}\exp(\ell_{ik}/\tau)
}
\\
+
&
\log
\frac{
    \sum_{j\in\mathcal{P}(i)}
    \exp(\ell_{ji}/\tau)
}{
    \sum_{k\in B}\exp(\ell_{ki}/\tau)
}
\Bigg],
\end{aligned}
\label{eq:contrastive}
\end{equation}
where $\mathrm{sim}(\cdot,\cdot)$ denotes cosine similarity and $\tau$ is a learnable temperature. 
Although this objective grounds instruction semantics in their corresponding
level structures, its positive--negative matching constrains only sample-level
proximity and does not explicitly preserve the ordinal geometry of target
conditions~\cite{zha2023rank}.\
Consequently, semantically equivalent condition changes remain directionally unconstrained across domains.

\subsubsection{Reward prediction from shared representations.}
\label{sec:predictive_reward_model}
We use the learned instruction representation to infer the parameters of meta-reward functions over level-design objectives. In a sparsely
annotated target domain, many text--level pairs lack executable reward
specifications, limiting conventional RL to the annotated subset. A reward
decoder trained on the available annotations predicts specifications for the
remaining instructions, thereby expanding the supervision for policy
learning.

The decoder predicts a discrete reward-function type and a continuous parameter, rather than predicting a transition-level scalar reward from embedding similarity.
The former selects shared level-design objectives across different domains, while the latter specifies the target value of its level property.
Together, the selected objective and target parameter instantiate a domain-specific reward function grounded in the given instruction.
This transfers condition--reward
knowledge while keeping the resulting reward grounded in an explicit level
property.

For each reward-labeled instruction, let $y_i\in\{1,\ldots,K\}$ denote its
reward-function type, corresponding to one of $K$ level-design objectives,
and let $c_i\in[0,1]$ denote its normalized reward function parameter. Given the
instruction representation $\mathbf{z}_i$, the decoder predicts reward-type
logits and type-specific condition values:
\begin{equation}
    \mathbf{q}_i,\hat{\mathbf{c}}_i
    =
    D_{\theta}(\mathbf{z}_i),
    \qquad
    \mathbf{q}_i\in\mathbb{R}^{K},
    \quad
    \hat{\mathbf{c}}_i\in[0,1]^K.
\end{equation}
The decoder is jointly optimized for reward-type classification and
target-condition regression:
\begin{equation}
    \mathcal{L}_{\mathrm{dec}}
    =
    \mathbb{E}_{i\sim\mathcal{D}_L}
    \left[
        \lambda_{\mathrm{cls}}
        \operatorname{CE}(\mathbf{q}_i,y_i)
        +
        \lambda_{\mathrm{reg}}
        \left|\hat{c}_{i,y_i}-c_i\right|
    \right],
\label{eq:reward_decoder}
\end{equation}

where $\mathcal{D}_L$ denotes the set of reward-labeled training samples.
The two terms identify the level-design objective and estimate its target
value, respectively.
Joint optimization
with the representation objective encourages the shared instruction space to
retain the information required for reward-parameter inference.
For a reward-unannotated target-domain instruction, the decoder infers the
reward parameters as
\begin{equation}
    \hat{y}_i
    =
    \arg\max_k q_{i,k},
    \qquad
    \hat{v}_i
    =
    \mathcal{N}^{-1}_{\hat{y}_i}
    \left(\hat{c}_{i,\hat{y}_i}\right),
\end{equation}
where $\mathcal{N}^{-1}_{k}$ denotes a denormalization function.
Following the improvement-based formulation used in controllable level
generation \cite{earle2021learning,baek2025ipcgrl}, we define the shared
meta-reward as the temporal reduction in the $\ell_1$ distance to the target:
\begin{equation}
    \mathcal{R}(s_{t-1},s_t;y,v)
    =
    \left|v-f_y(s_{t-1})\right|_1
    -
    \left|v-f_y(s_t)\right|_1,
\label{eq:meta_reward}
\end{equation}
where $f_y(s)$ is the objective-specific level evaluator associated with
level-design objective $y$. The meta-reward is positive when a transition
moves the evaluated level property closer to its target. The predicted reward
is instantiated as
\begin{equation}
    r_t^{\mathrm{pred}}
    =
    \mathcal{R}
    \left(
        s_{t-1},s_t;
        \hat{y}_i,\hat{v}_i
    \right).
\label{eq:predicted_reward}
\end{equation}
Thus, the decoder performs amortized inference over the parameters of a
shareable reward set rather than learning a separate reward function for
each instruction. Once the parameters are inferred, the reward is computed
directly from the level states, providing explicit objective-grounded
supervision for otherwise unannotated target-domain instructions.

\begin{figure*}[!t]
    \centering

    \begin{minipage}[t]{0.19\textwidth}
        \centering
        \includegraphics[width=\linewidth]
        {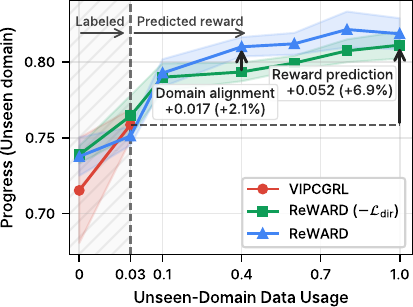}

        \small (a) Doom
    \end{minipage}
    \hfill
    \begin{minipage}[t]{0.19\textwidth}
        \centering
        \includegraphics[width=\linewidth]
        {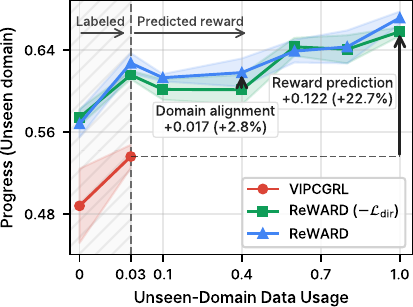}

        \small (b) Pokémon
    \end{minipage}
    \hfill
    \begin{minipage}[t]{0.19\textwidth}
        \centering
        \includegraphics[width=\linewidth]
        {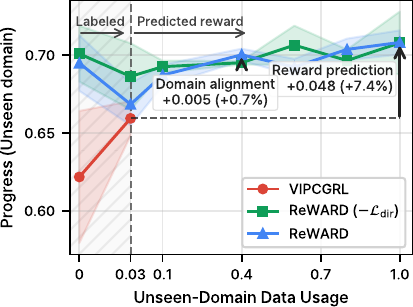}

        \small (c) Sokoban
    \end{minipage}
    \hfill
    \begin{minipage}[t]{0.19\textwidth}
        \centering
        \includegraphics[width=\linewidth]
        {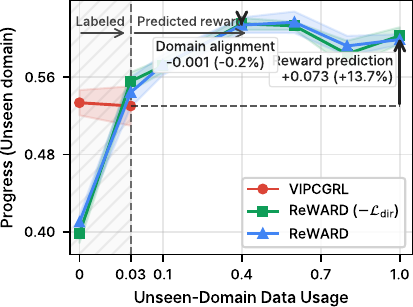}

        \small (d) Dungeon
    \end{minipage}
    \hfill
    \begin{minipage}[t]{0.19\textwidth}
        \centering
        \includegraphics[width=\linewidth]
        {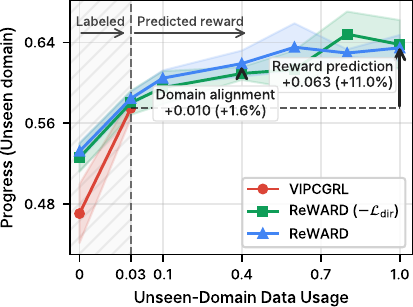}

        \small (e) Zelda
    \end{minipage}

    \caption{\textbf{Scaling RL training in unseen domains through predicted reward supervision.}
    The hatched region denotes the labeled few-shot data available for direct RL training, while the region to the right of the dashed vertical line denotes additional unlabeled instruction--level data. Existing baselines cannot use these additional data without reward annotations, whereas \method{} predicts their reward signals and incorporates them into RL training.}
    \label{fig:unseen_ratio_progress}
\end{figure*}

\subsubsection{Cross-domain semantic alignment.}
\label{sec:cross_domain}
For a given reward type, quantitative changes in the target condition should
induce semantically consistent changes in the representation space. Directly
aligning absolute representations is undesirable because domains may realize
the same condition through different structures and feasible ranges. We
therefore align only the semantic direction induced by quantitative condition
changes, without matching the absolute locations or distributions of
domain-specific representations. Crucially, the aligned quantity is not an
instance-level offset or a domain centroid, but a group-level semantic
direction estimated separately for each domain and reward type.
Figure~\ref{fig:shared_rep} illustrates this desired geometry:
domain-specific representation structures remain distinct, while equivalent
quantitative condition changes induce consistent semantic directions across
domains. We formalize this relationship as follows.

Let $g_i$, $y_i$, and $c_i$ denote the domain, reward type, and normalized
target condition of sample $i$, respectively, and define
$\mathcal{I}_{g,k}=\{i\mid g_i=g,\;y_i=k\}$. Using the normalized text
representation
$\tilde{\mathbf{z}}_i=\mathbf{z}_i/\|\mathbf{z}_i\|_2$, we estimate the
condition-induced semantic direction of each domain--reward-type group as
\begin{equation}
    \mathbf{v}_{g,k}
    =
    \sum_{i\in\mathcal{I}_{g,k}}
    (c_i-\bar{c}_{g,k})
    (\tilde{\mathbf{z}}_i-\bar{\mathbf{z}}_{g,k}),
    \qquad
    \mathbf{d}_{g,k}
    =
    \frac{\mathbf{v}_{g,k}}
    {\|\mathbf{v}_{g,k}\|_2},
\label{eq:condition_direction}
\end{equation}
where $\bar{c}_{g,k}$ and $\bar{\mathbf{z}}_{g,k}$ denote the corresponding
group-wise means. The centered vector $\mathbf{v}_{g,k}$ summarizes the
semantic variation in the representation associated with quantitative
condition values while removing the group-specific offset. Its normalized
form $\mathbf{d}_{g,k}$ retains only the direction of this variation.
This direction corresponds to the normalized least-squares slope of the representation with respect to the target condition.

For each reward type, we align valid semantic-direction estimates across
domains using cosine distance:
\begin{equation}
    \mathcal{L}_{\mathrm{dir}}
    =
    \frac{1}{|\mathcal{P}|}
    \sum_{(g,g',k)\in\mathcal{P}}
    \left[
        1-\cos
        \left(
            \mathbf{d}_{g,k},
            \mathbf{d}_{g',k}
        \right)
    \right],
\label{eq:directional_loss}
\end{equation}
where $\mathcal{P}$ contains pairs of distinct domains with valid direction
estimates for the same reward type. Because this objective aligns only the
orientation of condition-induced semantic changes, it preserves the shared
relational semantics of quantitative conditions without forcing
domain-specific representations or condition scales to coincide.

The complete joint training objective is
\begin{equation}
    \mathcal{L}
    =
    \lambda_{\mathrm{con}}\mathcal{L}_{\mathrm{con}}
    +
    \mathcal{L}_{\mathrm{dec}}
    +
    \lambda_{\mathrm{dir}}\mathcal{L}_{\mathrm{dir}}.
\end{equation}
Here, $\mathcal{L}_{\mathrm{con}}$ provides pointwise text--level grounding,
$\mathcal{L}_{\mathrm{dec}}$ preserves reward-predictive information, and
$\mathcal{L}_{\mathrm{dir}}$ regularizes the cross-domain geometry of
quantitative condition semantics.
Appendix~C shows that this semantic alignment generally improves few-shot reward prediction, although its benefit varies across target domains.

\section{Experiment Setup}
\subsubsection{Hypothesis.}
\label{sec:hypothesis}
To examine whether the proposed method improves data efficiency and representation quality in multi-domain learning, we formulate two research hypotheses:
(i) reward prediction and cross-domain alignment improve generalization to unseen games by transferring condition--reward knowledge from labeled game domains; accordingly, we investigate how instruction generalization improves as increasing amounts of unseen-domain data are incorporated through predicted reward supervision; and
(ii) cross-domain alignment improves multi-domain condition representations by encoding equivalent quantitative condition changes consistently while preserving domain-specific scales.

\begin{table*}[!t]
\centering
\tiny
\setlength{\tabcolsep}{1.1pt}
\renewcommand{\arraystretch}{0.90}
\caption{\textbf{Generalization performance with different unseen games.}
We report Progress scores when each game is held out as the unseen domain.
Unseen denotes performance on the held-out domain, while Seen denotes performance on the remaining four full-seen domains.
Best results are shown in bold, and second-best results are underlined.}
\label{tab:quantitative_main}

\resizebox{\textwidth}{!}{
\begin{tabular}{l cc cc cc cc cc}
\toprule
 & \multicolumn{2}{c}{Doom}
 & \multicolumn{2}{c}{Pokémon}
 & \multicolumn{2}{c}{Sokoban}
 & \multicolumn{2}{c}{Dungeon}
 & \multicolumn{2}{c}{Zelda} \\
\cmidrule(lr){2-3}
\cmidrule(lr){4-5}
\cmidrule(lr){6-7}
\cmidrule(lr){8-9}
\cmidrule(lr){10-11}
 & Unseen & Seen
 & Unseen & Seen
 & Unseen & Seen
 & Unseen & Seen
 & Unseen & Seen \\
\midrule

VLM-RM \cite{rocamonde2024vision}
& 0.208\std{0.04} & 0.192\std{0.02}
& 0.190\std{0.03} & 0.171\std{0.01}
& 0.225\std{0.06} & 0.195\std{0.02}
& 0.169\std{0.03} & 0.154\std{0.01}
& 0.218\std{0.03} & 0.235\std{0.02} \\

IPCGRL \cite{baek2025ipcgrl}
& 0.707\std{0.02} & 0.647\std{0.01}
& 0.579\std{0.01} & 0.674\std{0.01}
& 0.626\std{0.01} & 0.677\std{0.00}
& 0.463\std{0.01} & 0.688\std{0.01}
& 0.583\std{0.01} & 0.686\std{0.01} \\

MIPCGRL \cite{kim2026multi}
& 0.723\std{0.01} & 0.638\std{0.01}
& 0.565\std{0.01} & 0.661\std{0.01}
& 0.655\std{0.02} & 0.658\std{0.01}
& 0.472\std{0.01} & 0.676\std{0.00}
& 0.563\std{0.01} & 0.678\std{0.01} \\

VIPCGRL \cite{baek2025human}
& 0.759\std{0.01} & 0.659\std{0.01}
& 0.536\std{0.01} & 0.678\std{0.00}
& 0.665\std{0.01} & 0.689\std{0.01}
& 0.530\std{0.02} & 0.701\std{0.01}
& 0.574\std{0.01} & 0.695\std{0.00} \\

\textbf{\method{} ($-\mathcal{L}_{\mathrm{dir}}$)}
& \secondbest{0.811\sigmark{***}\std{0.01}}
& \secondbest{0.669\std{0.01}}
& \secondbest{0.658\sigmark{***}\std{0.00}}
& \secondbest{0.704\sigmark{**}\std{0.01}}
& \best{0.713\sigmark{*}\std{0.02}}
& \secondbest{0.699\std{0.01}}
& \best{0.603\sigmark{***}\std{0.01}}
& \secondbest{0.721\sigmark{*}\std{0.01}}
& \best{0.637\sigmark{**}\std{0.02}}
& \best{0.726\sigmark{**}\std{0.01}} \\

\textbf{\method{}}
& \best{0.819\sigmark{***}\std{0.01}}
& \best{0.673\sigmark{*}\std{0.01}}
& \best{0.672\sigmark{***}\std{0.01}}
& \best{0.719\sigmark{**}\std{0.02}}
& \best{0.713\sigmark{***}\std{0.01}}
& \best{0.703\sigmark{*}\std{0.01}}
& \secondbest{0.599\sigmark{**}\std{0.01}}
& \best{0.729\sigmark{*}\std{0.02}}
& \secondbest{0.633\sigmark{**}\std{0.01}}
& \secondbest{0.719\sigmark{*}\std{0.01}} \\

\bottomrule
\end{tabular}
}

\vspace{1pt}
\begin{minipage}{\textwidth}
\tiny\raggedleft
\textit{Significant improvements over VIPCGRL are determined using paired one-sided
$t$-tests:
\raisebox{-0.35ex}{\textsuperscript{*}}$p<0.05$,
\raisebox{-0.35ex}{\textsuperscript{**}}$p<0.01$, and
\raisebox{-0.35ex}{\textsuperscript{***}}$p<0.001$.}
\par
\end{minipage}
\end{table*}

\subsubsection{Dataset.}
\label{sec:exp_dataset}
We consider the five game domains described in the preceding Dataset section and construct five domain-level evaluation splits, treating each game as the target domain in turn. In each split, the other four games serve as reward-labeled \emph{seen} domains. We evaluate both zero-shot transfer, with no target-domain reward annotations, and few-shot adaptation, with annotations for only 3\% of the target-domain data. This corresponds to approximately 130 reward-labeled samples per target domain, or roughly 30 samples for each generation task. The remaining target-domain samples are treated as reward-unannotated.

\subsubsection{Baselines.}
\label{sec:baselines}
We compare \method{} with three instruction-conditioned PCGRL baselines: IPCGRL \cite{baek2025ipcgrl}, MIPCGRL \cite{kim2026multi}, and VIPCGRL \cite{baek2025human}, which rely on reward-labeled data. We also include finetuned VLM-RM \cite{rocamonde2024vision}, a fully unsupervised reward model that can train on all unlabeled instructions using rewards derived from pretrained VLM representations.
\method{} instead predicts rewards for unlabeled instructions, while $-\mathcal{L}_{\mathrm{dir}}$ and $-\mathcal{L}_{\mathrm{dec}}$ denote ablations that remove the cross-domain alignment loss and reward-decoder loss, respectively.

\subsubsection{Benchmark.}
\label{sec:benchmark}
The 2D level-generation task is a widely used benchmark for evaluating RL-based generative policies \cite{earle2024scaling}.
To support multiple games, we employ a unified state representation that maps semantically equivalent tiles across domains \cite{snodgrass2020multi}.
We consider five generation tasks defined by the number of regions, maximum traversable path length, and the placement of interactive, hazard, and collectible tiles. The number of target-domain instructions used for training is varied according to the specified supervision ratio, while all source-domain training instructions remain available. Evaluation is performed on 200 test instructions for each domain, with each instruction tested from 10 independently initialized levels.

\subsubsection{Metrics.}
\label{sec:eval_metric}
\textit{Progress} \cite{earle2021learning} quantifies the controllability of the model by measuring how successfully the agent generates a game level that satisfies the input instruction. Specifically, it evaluates the task-specific quality of the generated level based on the outcome of the agent's condition-dependent actions, rather than evaluating individual actions directly. Progress is measured as the relative improvement from the initial level state $s_0$ to the terminal state $s_T$ with respect to the instruction-paired goal condition $v_{\mathrm{goal}}$. Let $f_{\mathrm{metric}}$ map a level state to a scalar value in the corresponding goal-relevant metric space:
\begin{equation}
\mathrm{Progress}(s_0, s_T, v_{\mathrm{goal}})
=
1 -
\left|
\frac{
v_{\mathrm{goal}} - f_{\mathrm{metric}}(s_T)
}{
v_{\mathrm{goal}} - f_{\mathrm{metric}}(s_0)
}
\right|.
\label{eq:progress}
\end{equation}
As shown in Eq.~\ref{eq:progress}, a higher Progress score indicates that the level produced through the agent's actions more closely satisfies the condition specified by the instruction.

\subsubsection{Implementations.}
\label{sec:implementation}
ReWARD follows a two-stage training procedure: the shared representation and reward decoder are first optimized using the available reward-labeled samples, after which the decoder supplies executable reward specifications for reward-unannotated target instructions during policy training. Condition normalization uses the same fixed task-specific ranges across all experiments.
For a controlled comparison, all methods use the same policy architecture and are trained with PPO \cite{schulman2017proximal} for 20 million timesteps. Results are averaged over five independent runs, and all other hyperparameters and optimization settings are provided in Appendix H.

\section{Experimental Results}

\subsubsection{Predicted-reward scaling for unseen domains.}
\label{sec:quanti_analysis}
As shown in Figure~\ref{fig:unseen_ratio_progress}, predicted reward supervision improves adaptation across the five target-domain settings, while the additional benefit of cross-domain alignment varies across domains.
Even without target-domain reward annotations, \method{} achieves a significant average improvement over VIPCGRL, indicating that reward estimation can be transferred from labeled source domains.
Nevertheless, its relatively modest absolute performance in this setting suggests that source-domain knowledge alone does not provide sufficiently reliable reward grounding for direct deployment.
Limited target-domain supervision grounds the reward predictor, allowing otherwise unlabeled instructions to contribute executable rewards for policy optimization.
This expands the available task distribution and improves the generalization of the instruction-conditioned policy.
Directional alignment provides a complementary gain by promoting the transfer of condition--reward structures across domains.

We benchmark the proposed approach against prior methods by treating each domain as the target in turn and the remaining domains as fully reward-labeled sources.
As shown in Table~\ref{tab:quantitative_main}, \method{} outperforms all prior baselines on both the unseen target domain and the seen source domains across all five folds.
It also improves performance on the seen source domains, indicating that the learned representation can incorporate limited supervision from a new target domain while maintaining strong controllability across the source domains.
Appendix~A further shows that its gains over all baselines are statistically significant in all seen- and unseen-domain settings.
Comparison with $-\mathcal{L}_{\mathrm{dir}}$ further indicates that directional alignment provides additional benefits in several domains, although its effect is target-domain dependent.
Overall, transferring structured reward knowledge from fully labeled source domains enables \method{} to ground instructions and learn effective policies in a sparsely supervised target domain.

\begin{table}[!h]
\centering
\footnotesize
\setlength{\tabcolsep}{4pt}
\renewcommand{\arraystretch}{1.0}
\caption{\textbf{Full-shot controllability with varying numbers of training domains.}
We report mean Progress scores for models trained with different numbers of
fully reward-labeled domains.}
\label{tab:fullshot_progress}

\begin{tabular}{@{}lccc@{}}
\toprule
Method
& 2 Domains
& 3 Domains
& 5 Domains \\
\midrule

IPCGRL
& $0.602\std{0.00}$
& $0.625\std{0.00}$
& $0.648\std{0.00}$ \\

MIPCGRL
& $0.610\std{0.01}$
& $0.618\std{0.01}$
& $0.634\std{0.01}$ \\

VIPCGRL
& $0.603\std{0.01}$
& $0.638\std{0.00}$
& $0.684\std{0.01}$ \\

\textbf{\method{} ($-\mathcal{L}_{\mathrm{dec}}$)}
& $0.614\std{0.00}$
& $\best{0.656\sigmark{**}\std{0.00}}$
& $0.700\std{0.00}$ \\

\textbf{\method{} ($-\mathcal{L}_{\mathrm{dir}}$)}
& $\secondbest{0.625\sigmark{*}\std{0.01}}$
& $\secondbest{0.648\sigmark{**}\std{0.00}}$
& $\secondbest{0.704\sigmark{*}\std{0.01}}$ \\

\textbf{\method{}}
& $\best{0.627\sigmark{*}\std{0.01}}$
& $0.641\std{0.01}$
& $\best{0.707\sigmark{*}\std{0.01}}$ \\

\bottomrule
\end{tabular}

\vspace{1pt}
\begin{minipage}{\linewidth} \tiny\raggedleft \textit{Paired one-sided $t$-tests against VIPCGRL: \textsuperscript{*}$p<0.05$ and \textsuperscript{**}$p<0.01$.} \par \end{minipage}

\end{table}

\begin{table*}[t]
\centering
\caption{\textbf{Domain-specific grounding of shared path semantics.}
The shared descriptors \texttt{minimal}, \texttt{traversable}, and \texttt{lengthy} correspond to different target path lengths across game domains. \method{} grounds these descriptors according to each domain-specific scale, producing path lengths closer to their targets than the baseline. \textit{Target} and \textit{Result} denote the desired and achieved path lengths, respectively.}
\label{tab:domain_specific_semantic_transition}
\scriptsize
\setlength{\tabcolsep}{2pt}
\renewcommand{\arraystretch}{1.0}
\begin{tabular}{@{}
>{\centering\arraybackslash}m{.075\textwidth}
>{\raggedright\arraybackslash\sloppy}m{.285\textwidth}
>{\raggedright\arraybackslash\sloppy}m{.285\textwidth}
>{\raggedright\arraybackslash\sloppy}m{.285\textwidth}
@{}}
\toprule
Instruction
& \instcell{In \textit{Doom}, the
  \texttt{\{minimal\textbar{}\allowbreak{}traversable\textbar{}\allowbreak{}lengthy\}}
  path stretches through the map.}
& \instcell{In \textit{Dungeon}, the
  \texttt{\{minimal\textbar{}\allowbreak{}traversable\textbar{}\allowbreak{}lengthy\}}
  path stretches through the map.}
& \instcell{In \textit{Pok\'emon}, the
  \texttt{\{minimal\textbar{}\allowbreak{}traversable\textbar{}\allowbreak{}lengthy\}}
  path stretches through the map.}
\\
\midrule
VIPCGRL & \parbox[t]{\linewidth}{\centering \makebox[\linewidth][s]{\begin{minipage}[t]{.32\linewidth}\centering \includegraphics[width=\linewidth]{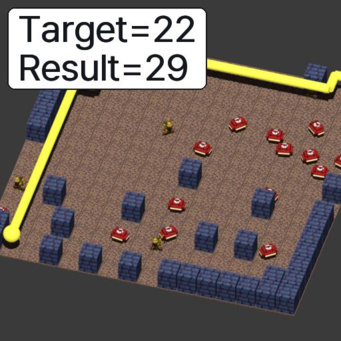}\end{minipage}\hfill\begin{minipage}[t]{.32\linewidth}\centering \includegraphics[width=\linewidth]{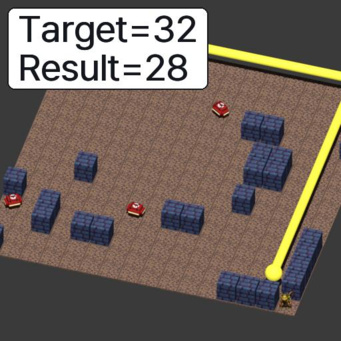}\end{minipage}\hfill\begin{minipage}[t]{.32\linewidth}\centering \includegraphics[width=\linewidth]{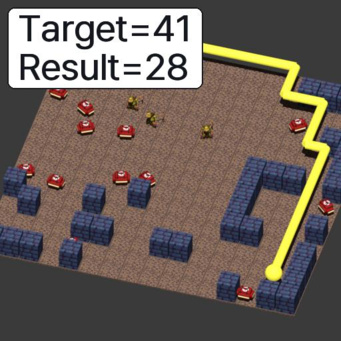}\end{minipage}}} & \parbox[t]{\linewidth}{\centering \makebox[\linewidth][s]{\begin{minipage}[t]{.32\linewidth}\centering \includegraphics[width=\linewidth]{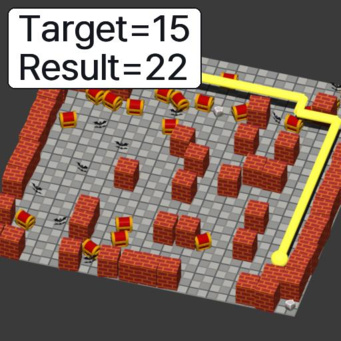}\end{minipage}\hfill\begin{minipage}[t]{.32\linewidth}\centering \includegraphics[width=\linewidth]{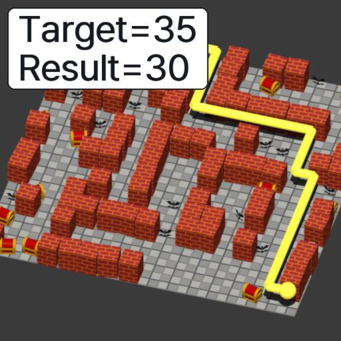}\end{minipage}\hfill\begin{minipage}[t]{.32\linewidth}\centering \includegraphics[width=\linewidth]{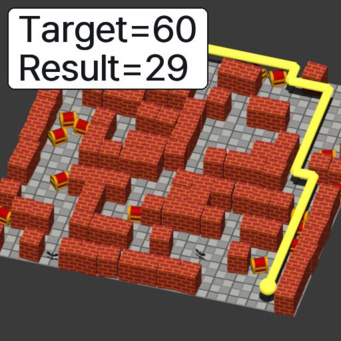}\end{minipage}}} & \parbox[t]{\linewidth}{\centering \makebox[\linewidth][s]{\begin{minipage}[t]{.32\linewidth}\centering \includegraphics[width=\linewidth]{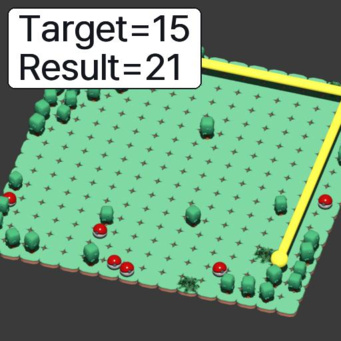}\end{minipage}\hfill\begin{minipage}[t]{.32\linewidth}\centering \includegraphics[width=\linewidth]{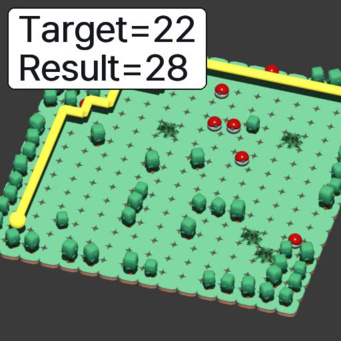}\end{minipage}\hfill\begin{minipage}[t]{.32\linewidth}\centering \includegraphics[width=\linewidth]{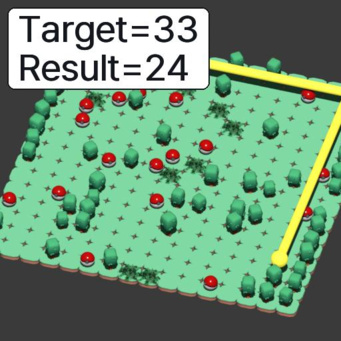}\end{minipage}}} \\
\method{} & \parbox[t]{\linewidth}{\centering \makebox[\linewidth][s]{\begin{minipage}[t]{.32\linewidth}\centering \includegraphics[width=\linewidth]{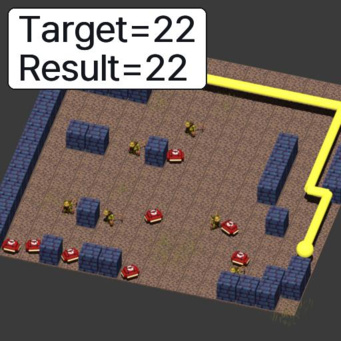}\end{minipage}\hfill\begin{minipage}[t]{.32\linewidth}\centering \includegraphics[width=\linewidth]{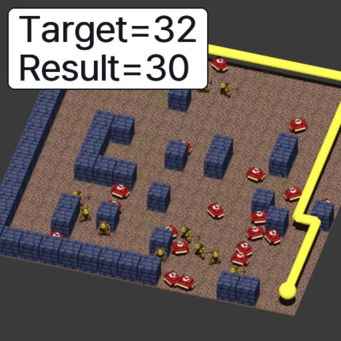}\end{minipage}\hfill\begin{minipage}[t]{.32\linewidth}\centering \includegraphics[width=\linewidth]{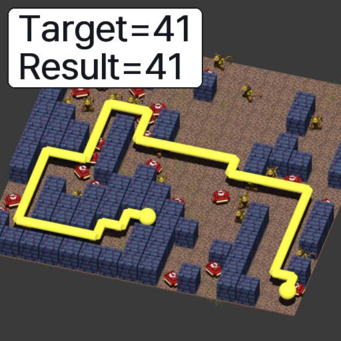}\end{minipage}}} & \parbox[t]{\linewidth}{\centering \makebox[\linewidth][s]{\begin{minipage}[t]{.32\linewidth}\centering \includegraphics[width=\linewidth]{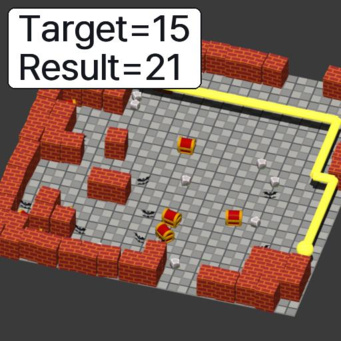}\end{minipage}\hfill\begin{minipage}[t]{.32\linewidth}\centering \includegraphics[width=\linewidth]{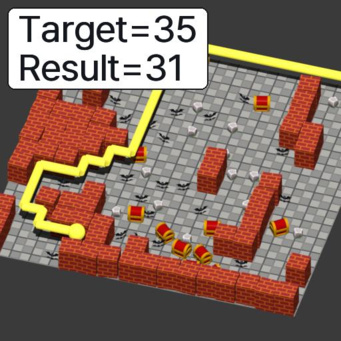}\end{minipage}\hfill\begin{minipage}[t]{.32\linewidth}\centering \includegraphics[width=\linewidth]{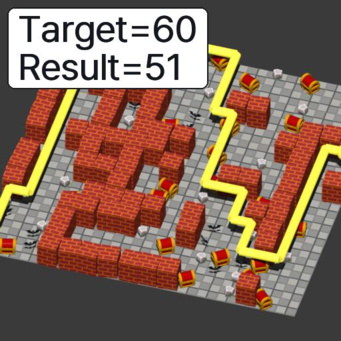}\end{minipage}}} & \parbox[t]{\linewidth}{\centering \makebox[\linewidth][s]{\begin{minipage}[t]{.32\linewidth}\centering \includegraphics[width=\linewidth]{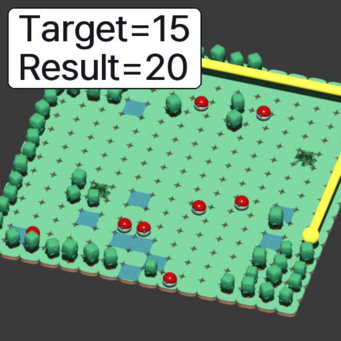}\end{minipage}\hfill\begin{minipage}[t]{.32\linewidth}\centering \includegraphics[width=\linewidth]{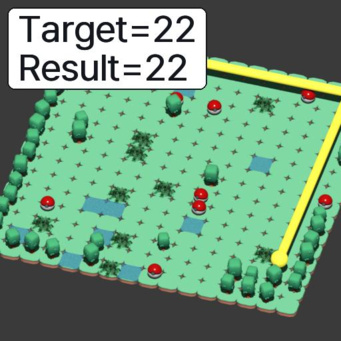}\end{minipage}\hfill\begin{minipage}[t]{.32\linewidth}\centering \includegraphics[width=\linewidth]{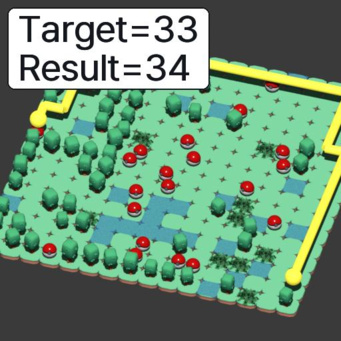}\end{minipage}}} \\
\bottomrule
\end{tabular}
\end{table*}

\subsubsection{Multi-domain representation quality for conditional policy.}
\label{sec:quali_analysis}
The proposed representation serves both as input to the reward predictor and as the condition vector for the policy.
Its ability to preserve and distinguish domain-specific condition semantics therefore affects how accurately an RL agent translates them into controlled behavior.
We assess this role in a full-shot setting, where all methods train on the same complete instruction set and ground-truth rewards, providing a controlled downstream measure of representation utility.
As more domains are learned simultaneously, the representation must preserve a broader range of domain-specific meanings while maintaining consistent semantic structure across domains.

To examine increasing multi-domain complexity, we construct joint-training settings with two, three, and five domains and evaluate full ReWARD and two ablated variants.
As shown in Table~\ref{tab:fullshot_progress}, both ablated variants outperform the prior methods across all settings, suggesting that both objectives contribute useful structure to the condition representations.
Full ReWARD performs best with two and five domains, whereas an ablated variant performs best with three, showing that the benefit of combining the objectives varies across settings.
Overall, \method{} learns effective multi-domain condition representations that support both reward prediction and precise policy control.

\subsubsection{Qualitative results.}
\label{sec:quantitative_results}
As shown in Table~\ref{tab:domain_specific_semantic_transition}, \method{} translates shared linguistic conditions into domain-appropriate quantitative targets. By organizing shared condition semantics while retaining domain-specific scales, ReWARD produces values closer to the intended targets than the baseline.

\section{Discussion}
\label{sec:discussion}
\subsubsection{Reward transferability across different domains.}
\label{sec:source_target}
\textit{Why can reward transfer improve learning in a sparsely supervised target domain?}
To investigate this question, pairwise source-to-target transfer is evaluated under fixed target supervision.
For each ordered source--target pair, a model is trained with the sparsely labeled target data and one fully labeled source domain, and the transfer gain is computed as the difference in target-domain performance relative to target-only training.
Transfer gains are related to source--target heterogeneity in level properties, quantified by the standardized Jensen--Shannon Divergence (JS Divergence) between their condition distributions \cite{endres2003new,measuring2025yucheon}.

\begin{figure}[]
    \centering

    \begin{minipage}[t]{0.49\linewidth}
        \centering
        \includegraphics[width=\linewidth]
        {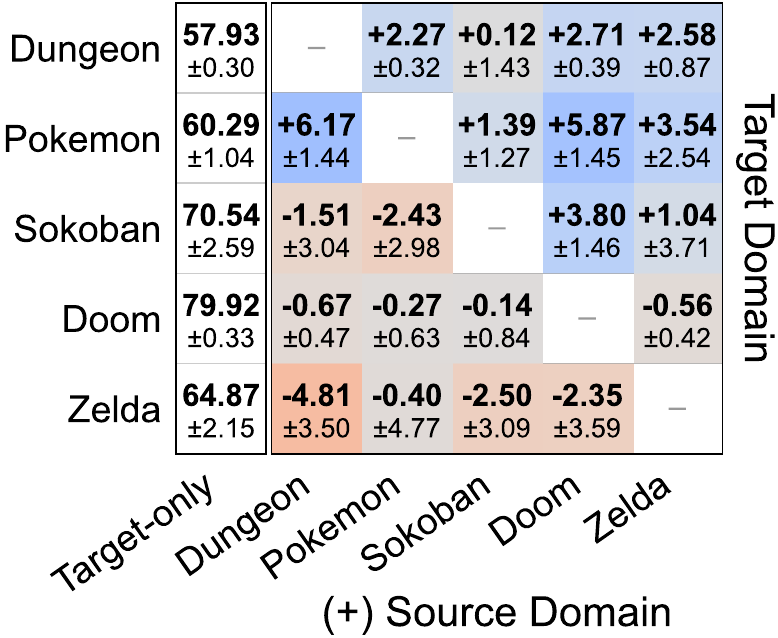}
    \end{minipage}
    \hfill
    \begin{minipage}[t]{0.49\linewidth}
        \centering
        \includegraphics[width=\linewidth]
        {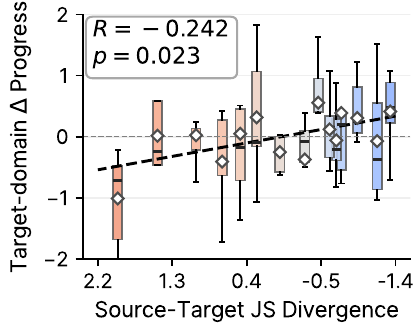}
    \end{minipage}
    \caption{\textbf{Pairwise source-to-target transfer under few-shot adaptation.}
    Each cell shows the change in target Progress after adding one source domain.
    The asymmetric patterns suggest that transfer gains vary with differences in source--target domain similarity.}
    \label{fig:domain_transferability}
\end{figure}

As shown in Figure~\ref{fig:domain_transferability}, the weak but significant negative association suggests that transfer is generally more beneficial between domains with similar condition distributions.
Such domains may provide reusable condition--reward relationships that complement sparse target annotations.
However, the asymmetric pairwise outcomes indicate that transfer remains source--target specific, suggesting that compatible sources should be selected rather than indiscriminately aggregated.
Recent work estimates source utility from a small labeled target set without full downstream training \cite{nguyen2023simple}; applying this approach to \method{} could reduce exhaustive pairwise evaluation and negative transfer.

\section{Conclusion and Future Work}
\label{sec:conclusion}
This work introduced \method{}, a framework for instruction-conditioned RL under domain-dependent condition semantics and sparse target-domain reward supervision. By learning transferable semantic representations and predicting structured reward parameters for unannotated target instructions, \method{} converts language supervision into executable rewards for policy learning, improving controllability in sparsely annotated domains. These findings show that reward-knowledge transfer supports adaptation across heterogeneous domains when reward specification is limited. More broadly, reward prediction provides a scalable approach to instruction-conditioned RL when language instructions are available but domain-specific rewards are costly to define.

\method{} primarily addresses domain differences in observable level properties and condition scales, but does not explicitly model gameplay mechanics or player interactions. Structural alignment alone cannot ensure that transferred knowledge produces content playable under domain-specific mechanics. Future work should incorporate playability evaluation and domain-specific transition dynamics into representation and reward learning, enabling RL generators to learn transferable priors over how level structures support gameplay across domains with different mechanics.

\section*{Acknowledgments}
This work was supported by the National Research Foundation of Korea (NRF) grant funded by the Korea government (MSIT) (RS-2025-16902996, RS-2026-25520248).
This work was supported by the Institute of Information \& Communications Technology Planning \& Evaluation (IITP) grant funded by the Korea government (MSIT) (IITP-2026-RS-2026-25614465, AI Star Fellowship Support Program, No.~2019-0-01842, Artificial Intelligence Graduate School Program (GIST)).
This research was financially supported by the Ministry of Trade, Industry, and Energy (MOTIE), Korea, under the ``Global Industrial Technology Cooperation Center program'' supervised by the Korea Institute for Advancement of Technology (KIAT) (Grant No.~P0028435).
We appreciate the high-performance GPU computing support of HPC-AI Open Infrastructure via GIST SCENT.

\bibliography{aaai2027}

\begin{thebibliography}{38}
\providecommand{\natexlab}[1]{#1}

\bibitem[{Baek et~al.(2026{\natexlab{a}})Baek, Kim, Earle, Jiang, Noh,
  Togelius, and Kim}]{baek2026pcgrllm}
Baek, I.-C.; Kim, S.-H.; Earle, S.; Jiang, Z.; Noh, J.-H.; Togelius, J.; and
  Kim, K.-J. 2026{\natexlab{a}}.
\newblock {PCGRLLM}: Large language model-driven reward design for procedural
  content generation reinforcement learning.
\newblock \emph{IEEE Transactions on Games}, 1--14.

\bibitem[{Baek et~al.(2025)Baek, Kim, Lee, Kim, and Kim}]{baek2025ipcgrl}
Baek, I.-C.; Kim, S.-H.; Lee, S.-Y.; Kim, D.-H.; and Kim, K.-J. 2025.
\newblock IPCGRL: Language-Instructed Reinforcement Learning for Procedural
  Level Generation.
\newblock In \emph{2025 IEEE Conference on Games (CoG)}, 1--8. IEEE.

\bibitem[{Baek et~al.(2026{\natexlab{b}})Baek, Lee, Kim, Hwang, and
  Kim}]{baek2025human}
Baek, I.-C.; Lee, S.; Kim, S.-H.; Hwang, G.; and Kim, K.-J. 2026{\natexlab{b}}.
\newblock Human-Aligned Procedural Level Generation Reinforcement Learning via
  Text-Level-Sketch Shared Representation.
\newblock \emph{IEEE Transactions on Games}, 1--14.

\bibitem[{Beaupre et~al.(2018)Beaupre, Wiles, Briggs, and
  Smith}]{beaupre2018design}
Beaupre, S.; Wiles, T.; Briggs, S.; and Smith, G. 2018.
\newblock A design pattern approach for multi-game level generation.
\newblock In \emph{Proceedings of the AAAI Conference on Artificial
  Intelligence and Interactive Digital Entertainment}, volume~14, 145--151.

\bibitem[{Delarosa et~al.(2021)Delarosa, Dong, Ruan, Khalifa, and
  Togelius}]{delarosa2021mixed}
Delarosa, O.; Dong, H.; Ruan, M.; Khalifa, A.; and Togelius, J. 2021.
\newblock Mixed-initiative level design with {RL} {Brush}.
\newblock In \emph{Artificial Intelligence in Music, Sound, Art and Design:
  10th International Conference, EvoMUSART 2021, Held as Part of EvoStar 2021,
  Virtual Event, April 7--9, 2021, Proceedings 10}, 412--426. Springer.

\bibitem[{Devlin et~al.(2019)Devlin, Chang, Lee, and
  Toutanova}]{devlin2019bert}
Devlin, J.; Chang, M.-W.; Lee, K.; and Toutanova, K. 2019.
\newblock {BERT}: Pre-training of deep bidirectional transformers for language
  understanding.
\newblock In \emph{Proceedings of the 2019 conference of the North American
  chapter of the association for computational linguistics: human language
  technologies, volume 1 (long and short papers)}, 4171--4186.

\bibitem[{Du et~al.(2023)Du, Konyushkova, Denil, Raju, Landon, Hill,
  de~Freitas, and Cabi}]{du2023vision}
Du, Y.; Konyushkova, K.; Denil, M.; Raju, A.; Landon, J.; Hill, F.; de~Freitas,
  N.; and Cabi, S. 2023.
\newblock Vision-Language Models as Success Detectors.
\newblock In \emph{Proceedings of The 2nd Conference on Lifelong Learning
  Agents}, volume 232 of \emph{Proceedings of Machine Learning Research},
  120--136. PMLR.

\bibitem[{Dunlap et~al.(2022)Dunlap, Mohri, Guillory, Zhang, Darrell, Gonzalez,
  Raghunathan, and Rohrbach}]{dunlap2022using}
Dunlap, L.; Mohri, C.; Guillory, D.; Zhang, H.; Darrell, T.; Gonzalez, J.~E.;
  Raghunathan, A.; and Rohrbach, A. 2022.
\newblock Using language to extend to unseen domains.
\newblock In \emph{The Eleventh International Conference on Learning
  Representations}.

\bibitem[{Earle et~al.(2021)Earle, Edwards, Khalifa, Bontrager, and
  Togelius}]{earle2021learning}
Earle, S.; Edwards, M.; Khalifa, A.; Bontrager, P.; and Togelius, J. 2021.
\newblock Learning Controllable Content Generators.
\newblock In \emph{2021 IEEE Conference on Games (CoG)}, 1--9. IEEE.

\bibitem[{Earle, Jiang, and Togelius(2024)}]{earle2024scaling}
Earle, S.; Jiang, Z.; and Togelius, J. 2024.
\newblock Scaling, Control and Generalization in Reinforcement Learning Level
  Generators.
\newblock In \emph{2024 IEEE Conference on Games (CoG)}, 1--8. IEEE.

\bibitem[{Earle et~al.(2025)Earle, Jiang, Vinitsky, and
  Togelius}]{earle2025video}
Earle, S.; Jiang, Z.; Vinitsky, E.; and Togelius, J. 2025.
\newblock Video game level design as a multi-agent reinforcement learning
  problem.
\newblock In \emph{Proceedings of the AAAI Conference on Artificial
  Intelligence and Interactive Digital Entertainment}, volume~21, 32--42.

\bibitem[{Endres and Schindelin(2003)}]{endres2003new}
Endres, D.~M.; and Schindelin, J.~E. 2003.
\newblock A New Metric for Probability Distributions.
\newblock \emph{IEEE Transactions on Information Theory}, 49(7): 1858--1860.

\bibitem[{Fu et~al.(2024)Fu, Zhang, Wu, Xu, and Boulet}]{fu2024}
Fu, Y.; Zhang, H.; Wu, D.; Xu, W.; and Boulet, B. 2024.
\newblock FuRL: Visual-Language Models as Fuzzy Rewards for Reinforcement
  Learning.
\newblock In \emph{Proceedings of the 41st International Conference on Machine
  Learning}.

\bibitem[{Guez et~al.(2019)Guez, Mirza, Gregor, Kabra, Racani{\`e}re, Weber,
  Raposo, Santoro, Orseau, Eccles et~al.}]{guez2019investigation}
Guez, A.; Mirza, M.; Gregor, K.; Kabra, R.; Racani{\`e}re, S.; Weber, T.;
  Raposo, D.; Santoro, A.; Orseau, L.; Eccles, T.; et~al. 2019.
\newblock An investigation of model-free planning.
\newblock In \emph{International conference on machine learning}, 2464--2473.
  PMLR.

\bibitem[{Hessel et~al.(2021)Hessel, Holtzman, Forbes, Le~Bras, and
  Choi}]{hessel2021clipscore}
Hessel, J.; Holtzman, A.; Forbes, M.; Le~Bras, R.; and Choi, Y. 2021.
\newblock {CLIPScore}: A reference-free evaluation metric for image captioning.
\newblock In \emph{Proceedings of the 2021 conference on empirical methods in
  natural language processing}, 7514--7528.

\bibitem[{Jiang et~al.(2022)Jiang, Earle, Green, and
  Togelius}]{jiang2022learning}
Jiang, Z.; Earle, S.; Green, M.; and Togelius, J. 2022.
\newblock Learning Controllable 3D Level Generators.
\newblock In \emph{Proceedings of the 17th International Conference on the
  Foundations of Digital Games}, 1--9.

\bibitem[{Khalifa et~al.(2020)Khalifa, Bontrager, Earle, and
  Togelius}]{khalifa2020pcgrl}
Khalifa, A.; Bontrager, P.; Earle, S.; and Togelius, J. 2020.
\newblock {PCGRL}: Procedural content generation via reinforcement learning.
\newblock In \emph{Proceedings of the AAAI Conference on Artificial
  Intelligence and Interactive Digital Entertainment}, volume~16, 95--101.

\bibitem[{Khalifa et~al.(2016)Khalifa, Perez-Liebana, Lucas, and
  Togelius}]{khalifa2016general}
Khalifa, A.; Perez-Liebana, D.; Lucas, S.~M.; and Togelius, J. 2016.
\newblock General video game level generation.
\newblock In \emph{Proceedings of the Genetic and Evolutionary Computation
  Conference 2016}, 253--259.

\bibitem[{Khosla et~al.(2020)Khosla, Teterwak, Wang, Sarna, Tian, Isola,
  Maschinot, Liu, and Krishnan}]{khosla2020supervised}
Khosla, P.; Teterwak, P.; Wang, C.; Sarna, A.; Tian, Y.; Isola, P.; Maschinot,
  A.; Liu, C.; and Krishnan, D. 2020.
\newblock Supervised contrastive learning.
\newblock \emph{Advances in neural information processing systems}, 33:
  18661--18673.

\bibitem[{Kim et~al.(2026)Kim, Hwang, Baek, Lee, and Kim}]{kim2026multi}
Kim, S.-H.; Hwang, G.-H.; Baek, I.-C.; Lee, S.-Y.; and Kim, K.-J. 2026.
\newblock Multi-Objective Instruction-Aware Representation Learning in
  Procedural Content Generation Reinforcement Learning.
\newblock In \emph{2026 IEEE Conference on Games (CoG)}, 1--8. IEEE.

\bibitem[{Li et~al.(2025)Li, Wang, Zhang, Yuan, and Liu}]{measuring2025yucheon}
Li, Y.; Wang, Z.; Zhang, Q.; Yuan, B.; and Liu, J. 2025.
\newblock Measuring Diversity of Game Scenarios.
\newblock \emph{IEEE Transactions on Games}, 17(3): 558--581.

\bibitem[{Liu et~al.(2018)Liu, Lehman, Molino, Petroski~Such, Frank, Sergeev,
  and Yosinski}]{liu2018intriguing}
Liu, R.; Lehman, J.; Molino, P.; Petroski~Such, F.; Frank, E.; Sergeev, A.; and
  Yosinski, J. 2018.
\newblock An intriguing failing of convolutional neural networks and the
  {CoordConv} solution.
\newblock \emph{Advances in neural information processing systems}, 31.

\bibitem[{Lucas and Volz(2019)}]{lucas2019tile}
Lucas, S.~M.; and Volz, V. 2019.
\newblock Tile pattern KL-divergence for analysing and evolving game levels.
\newblock In \emph{Proceedings of the Genetic and Evolutionary Computation
  Conference}, 170--178.

\bibitem[{Ma et~al.(2023)Ma, Kumar, Zhang, Bastani, and Jayaraman}]{ma2023liv}
Ma, Y.~J.; Kumar, V.; Zhang, A.; Bastani, O.; and Jayaraman, D. 2023.
\newblock {LIV}: Language-image representations and rewards for robotic
  control.
\newblock In \emph{International Conference on Machine Learning}, 23301--23320.
  PMLR.

\bibitem[{Merino et~al.(2023)Merino, Negri, Rajesh, Charity, and
  Togelius}]{merino2023five}
Merino, T.; Negri, R.; Rajesh, D.; Charity, M.; and Togelius, J. 2023.
\newblock The five-dollar model: generating game maps and sprites from sentence
  embeddings.
\newblock In \emph{Proceedings of the AAAI Conference on Artificial
  Intelligence and Interactive Digital Entertainment}, volume~19, 107--115.

\bibitem[{Nguyen et~al.(2023)Nguyen, Tran, Ho, Dinh, Tran, Hassner, and
  Nguyen}]{nguyen2023simple}
Nguyen, C.~N.; Tran, P.; Ho, L. S.~T.; Dinh, V.; Tran, A.~T.; Hassner, T.; and
  Nguyen, C.~V. 2023.
\newblock Simple transferability estimation for regression tasks.
\newblock In \emph{Uncertainty in Artificial Intelligence}, 1510--1521. PMLR.

\bibitem[{Nie et~al.(2025)Nie, Middleton, Merino, Kanagaraja, Kumar, Zhuang,
  and Togelius}]{nie2025moonshine}
Nie, Y.; Middleton, M.; Merino, T.; Kanagaraja, N.; Kumar, A.; Zhuang, Z.; and
  Togelius, J. 2025.
\newblock Moonshine: Distilling Game Content Generators into Steerable
  Generative Models.
\newblock In \emph{Proceedings of the AAAI Conference on Artificial
  Intelligence}, volume~39, 14344--14351.

\bibitem[{Radford et~al.(2021)Radford, Kim, Hallacy, Ramesh, Goh, Agarwal,
  Sastry, Askell, Mishkin, Clark et~al.}]{radford2021learning}
Radford, A.; Kim, J.~W.; Hallacy, C.; Ramesh, A.; Goh, G.; Agarwal, S.; Sastry,
  G.; Askell, A.; Mishkin, P.; Clark, J.; et~al. 2021.
\newblock Learning transferable visual models from natural language
  supervision.
\newblock In \emph{International conference on machine learning}, 8748--8763.
  PMLR.

\bibitem[{Rocamonde et~al.(2024)Rocamonde, Montesinos, Nava, Perez, and
  Lindner}]{rocamonde2024vision}
Rocamonde, J.; Montesinos, V.; Nava, E.; Perez, E.; and Lindner, D. 2024.
\newblock Vision-language models are zero-shot reward models for reinforcement
  learning.
\newblock In \emph{International Conference on Learning Representations},
  volume 2024, 28446--28463.

\bibitem[{Rupp and Eckert(2024)}]{rupp2024g}
Rupp, F.; and Eckert, K. 2024.
\newblock {G-PCGRL}: Procedural graph data generation via reinforcement
  learning.
\newblock In \emph{2024 IEEE Conference on Games (CoG)}, 1--8. IEEE.

\bibitem[{Schulman et~al.(2017)Schulman, Wolski, Dhariwal, Radford, and
  Klimov}]{schulman2017proximal}
Schulman, J.; Wolski, F.; Dhariwal, P.; Radford, A.; and Klimov, O. 2017.
\newblock Proximal policy optimization algorithms.
\newblock \emph{arXiv preprint arXiv:1707.06347}.

\bibitem[{Snodgrass and Sarkar(2020)}]{snodgrass2020multi}
Snodgrass, S.; and Sarkar, A. 2020.
\newblock Multi-domain level generation and blending with sketches via
  example-driven {BSP} and variational autoencoders.
\newblock In \emph{Proceedings of the 15th international conference on the
  foundations of digital games}, 1--11.

\bibitem[{Sontakke et~al.(2023)Sontakke, Zhang, Arnold, Pertsch, B{\i}y{\i}k,
  Sadigh, Finn, and Itti}]{sontakke2023roboclip}
Sontakke, S.; Zhang, J.; Arnold, S.; Pertsch, K.; B{\i}y{\i}k, E.; Sadigh, D.;
  Finn, C.; and Itti, L. 2023.
\newblock {RoboCLIP}: One demonstration is enough to learn robot policies.
\newblock \emph{Advances in Neural Information Processing Systems}, 36:
  55681--55693.

\bibitem[{Summerville et~al.(2018)Summerville, Snodgrass, Guzdial, Holmgård,
  Hoover, Isaksen, Nealen, and Togelius}]{summerville2018pcgml}
Summerville, A.; Snodgrass, S.; Guzdial, M.; Holmgård, C.; Hoover, A.~K.;
  Isaksen, A.; Nealen, A.; and Togelius, J. 2018.
\newblock Procedural Content Generation via Machine Learning (PCGML).
\newblock \emph{IEEE Transactions on Games}, 10(3): 257--270.

\bibitem[{Summerville et~al.(2016)Summerville, Snodgrass, Mateas, and
  Ontañón}]{VGLC}
Summerville, A.~J.; Snodgrass, S.; Mateas, M.; and Ontañón, S. 2016.
\newblock The VGLC: The Video Game Level Corpus.
\newblock \emph{Proceedings of the 7th Workshop on Procedural Content
  Generation}.

\bibitem[{Yu, Yoo, and Lin(2024)}]{yu2024clipceil}
Yu, X.; Yoo, S.; and Lin, Y. 2024.
\newblock {CLIPCEIL}: Domain generalization through {CLIP} via channel
  refinement and image-text alignment.
\newblock \emph{Advances in Neural Information Processing Systems}, 37:
  4267--4294.

\bibitem[{Zha et~al.(2023)Zha, Cao, Son, Yang, and Katabi}]{zha2023rank}
Zha, K.; Cao, P.; Son, J.; Yang, Y.; and Katabi, D. 2023.
\newblock {Rank-N-Contrast}: Learning continuous representations for
  regression.
\newblock \emph{Advances in Neural Information Processing Systems}, 36:
  17882--17903.

\bibitem[{Zhu et~al.(2024)Zhu, Peng, Liang, Han, Wan, Fu, and
  Chen}]{zhu2024evaluate}
Zhu, T.; Peng, B.; Liang, J.; Han, T.; Wan, H.; Fu, J.; and Chen, J. 2024.
\newblock How to evaluate semantic communications for images with vitscore
  metric?
\newblock \emph{IEEE Transactions on Cognitive Communications and Networking},
  10(5): 1744--1758.

\end{thebibliography}

\clearpage
\onecolumn

\makeatletter
\renewcommand{\@seccntformat}[1]{\csname the#1\endcsname\quad}
\makeatother

\appendix 
\setcounter{secnumdepth}{3}

\renewcommand{\thesection}{\Alph{section}}
\renewcommand{\thesubsection}{\thesection.\arabic{subsection}}
\renewcommand{\thesubsubsection}{\thesubsection.\arabic{subsubsection}}

\titleformat{\section}
  {\normalfont\Large\bfseries\raggedright}
  {\thesection.}
  {0.6em}
  {}
\titleformat{\subsubsection}
  {\normalfont\normalsize\bfseries\raggedright}
  {\thesubsubsection}
  {0.6em}
  {}
\begin{center}
    {\LARGE\bfseries Appendix}
\end{center}
\vspace{1em}

\newcommand{\tile}[1]{\textit{#1}}
\newcommand{\mapsize}[2]{\ensuremath{#1 \times #2}}
\newcommand{\pokemon}{Pok\'{e}mon}

\section{Few-shot Generation Results}
As shown in Table~\ref{tab:fewshot_quantitative}, \method{} consistently improves controllability across unseen reward-sparse target domains while preserving performance on the reward-labeled source domains. The strong performance without $\mathcal{L}_{\mathrm{dir}}$ indicates that predictive reward supervision is the primary driver of few-shot generalization, while the full model shows that cross-domain alignment provides a complementary, domain-dependent benefit. These results confirm that limited target-domain annotations are sufficient to ground reward prediction and support reliable policy adaptation.

\begin{table*}[!h]
\centering
\tiny
\setlength{\tabcolsep}{1.1pt}
\renewcommand{\arraystretch}{0.90}
\caption{\textbf{Few-shot generalization to unseen domains.}
Each domain is treated as the unseen target in turn, with reward annotations provided for only 3\% of its data during training.
Unseen denotes performance on the target domain, while Seen denotes performance on the remaining four fully reward-labeled source domains.
Best results are shown in bold, and second-best results are underlined.}
\label{tab:fewshot_quantitative}

\resizebox{\textwidth}{!}{
\begin{tabular}{l cc cc cc cc cc}
\toprule
 & \multicolumn{2}{c}{Doom}
 & \multicolumn{2}{c}{Pokémon}
 & \multicolumn{2}{c}{Sokoban}
 & \multicolumn{2}{c}{Dungeon}
 & \multicolumn{2}{c}{Zelda} \\
\cmidrule(lr){2-3}
\cmidrule(lr){4-5}
\cmidrule(lr){6-7}
\cmidrule(lr){8-9}
\cmidrule(lr){10-11}
 & Unseen & Seen
 & Unseen & Seen
 & Unseen & Seen
 & Unseen & Seen
 & Unseen & Seen \\
\midrule

VLM-RM \cite{rocamonde2024vision}
& 0.208\std{0.04} & 0.192\std{0.02}
& 0.190\std{0.03} & 0.171\std{0.01}
& 0.225\std{0.06} & 0.195\std{0.02}
& 0.169\std{0.03} & 0.154\std{0.01}
& 0.218\std{0.03} & 0.235\std{0.02} \\

IPCGRL \cite{baek2025ipcgrl}
& 0.707\std{0.02} & 0.647\std{0.01}
& 0.579\std{0.01} & 0.674\std{0.01}
& 0.626\std{0.01} & 0.677\std{0.00}
& 0.463\std{0.01} & 0.688\std{0.01}
& 0.583\std{0.01} & 0.686\std{0.01} \\

MIPCGRL \cite{kim2026multi}
& 0.723\std{0.01} & 0.638\std{0.01}
& 0.565\std{0.01} & 0.661\std{0.01}
& 0.655\std{0.02} & 0.658\std{0.01}
& 0.472\std{0.01} & 0.676\std{0.00}
& 0.563\std{0.01} & 0.678\std{0.01} \\

VIPCGRL \cite{baek2025human}
& 0.759\std{0.01} & 0.659\std{0.01}
& 0.536\std{0.01} & 0.678\std{0.00}
& 0.665\std{0.01} & 0.689\std{0.01}
& 0.530\std{0.02} & 0.701\std{0.01}
& 0.574\std{0.01} & 0.695\std{0.00} \\

\textbf{\method{} ($-\mathcal{L}_{\mathrm{dir}}$)}
& \secondbest{0.811\sigmark{***}\std{0.01}}
& \secondbest{0.669\std{0.01}}
& \secondbest{0.658\sigmark{***}\std{0.00}}
& \secondbest{0.704\sigmark{**}\std{0.01}}
& \best{0.713\sigmark{*}\std{0.02}}
& \secondbest{0.699\std{0.01}}
& \best{0.603\sigmark{***}\std{0.01}}
& \secondbest{0.721\sigmark{*}\std{0.01}}
& \best{0.637\sigmark{**}\std{0.02}}
& \best{0.726\sigmark{**}\std{0.01}} \\

\textbf{\method{}}
& \best{0.819\sigmark{***}\std{0.01}}
& \best{0.673\sigmark{*}\std{0.01}}
& \best{0.672\sigmark{***}\std{0.01}}
& \best{0.719\sigmark{**}\std{0.02}}
& \best{0.713\sigmark{***}\std{0.01}}
& \best{0.703\sigmark{*}\std{0.01}}
& \secondbest{0.599\sigmark{**}\std{0.01}}
& \best{0.729\sigmark{*}\std{0.02}}
& \secondbest{0.633\sigmark{**}\std{0.01}}
& \secondbest{0.719\sigmark{*}\std{0.01}} \\

\rowcolor{gray!15}
\method{} (ground-truth reward)
& 0.827\std{0.01}
& 0.671\std{0.02}
& 0.706\std{0.02}
& 0.612\std{0.00}
& 0.711\std{0.01}
& 0.693\std{0.01}
& 0.673\std{0.02}
& 0.713\std{0.02}
& 0.704\std{0.02}
& 0.722\std{0.01} \\

\bottomrule
\end{tabular}
}

\vspace{1pt}
\begin{minipage}{\textwidth}
\tiny\raggedleft
\textit{Significant improvements over VIPCGRL are determined using paired one-sided
$t$-tests:
\raisebox{-0.35ex}{\textsuperscript{*}}$p<0.05$,
\raisebox{-0.35ex}{\textsuperscript{**}}$p<0.01$, and
\raisebox{-0.35ex}{\textsuperscript{***}}$p<0.001$.}
\par
\end{minipage}
\end{table*}

\paragraph{Upper-bound comparison.}
While \method{} uses rewards predicted for otherwise unlabeled target-domain instructions, we additionally evaluate an oracle variant that replaces these predictions with ground-truth rewards. This oracle provides an empirical upper bound on the performance achievable under perfect reward inference. As shown in Table~\ref{tab:fewshot_quantitative}, \method{} approaches the oracle performance across most domains, with only domain-dependent gaps on selected targets. This result indicates that the learned reward decoder recovers much of the supervision provided by ground-truth rewards, allowing the proposed framework to operate close to its oracle upper bound without requiring exhaustive target-domain reward annotations.

\subsection{Statistical Analysis}
Table~\ref{tab:fewshot_significance} shows that few-shot \method{} significantly improves unseen-domain controllability over all baselines across the five target domains.
The gains over VIPCGRL vary in magnitude but remain significant for every
unseen target domain.
The similar performance of the alignment ablation indicates that predictive reward supervision provides the primary transfer benefit, while cross-domain alignment contributes complementary improvements in selected domains.

\begin{table*}[!h]
\centering
\tiny
\setlength{\tabcolsep}{1.1pt}
\renewcommand{\arraystretch}{1.00}
\caption{\textbf{Performance differences and statistical comparisons for few-shot generation.}
Each entry reports the mean performance change followed by the corresponding
$p$-value. Significant comparisons are shown in bold.}
\label{tab:fewshot_significance}

\resizebox{\textwidth}{!}{
\begin{tabular}{ll cc cc cc cc cc}
\toprule
& & \multicolumn{2}{c}{Doom}
& \multicolumn{2}{c}{Pok\'emon}
& \multicolumn{2}{c}{Sokoban}
& \multicolumn{2}{c}{Dungeon}
& \multicolumn{2}{c}{Zelda} \\
\cmidrule(lr){3-4}
\cmidrule(lr){5-6}
\cmidrule(lr){7-8}
\cmidrule(lr){9-10}
\cmidrule(lr){11-12}

Target method & Baseline
& Seen & Unseen
& Seen & Unseen
& Seen & Unseen
& Seen & Unseen
& Seen & Unseen \\
\midrule

\textbf{\method{}}
& VLM-RM
& \textbf{+0.482 ($<$.001)}
& \textbf{+0.611 ($<$.001)}
& \textbf{+0.549 ($<$.001)}
& \textbf{+0.481 ($<$.001)}
& \textbf{+0.508 ($<$.001)}
& \textbf{+0.488 ($<$.001)}
& \textbf{+0.575 ($<$.001)}
& \textbf{+0.430 ($<$.001)}
& \textbf{+0.484 ($<$.001)}
& \textbf{+0.416 ($<$.001)} \\

\cmidrule(lr){2-12}

& IPCGRL
& \textbf{+0.026 (0.004)}
& \textbf{+0.111 ($<$.001)}
& \textbf{+0.046 (0.004)}
& \textbf{+0.092 ($<$.001)}
& \textbf{+0.026 ($<$.001)}
& \textbf{+0.087 ($<$.001)}
& \textbf{+0.040 (0.008)}
& \textbf{+0.136 ($<$.001)}
& \textbf{+0.033 (0.011)}
& \textbf{+0.051 (0.002)} \\

\cmidrule(lr){2-12}

& MIPCGRL
& \textbf{+0.035 (0.007)}
& \textbf{+0.096 ($<$.001)}
& \textbf{+0.058 (0.002)}
& \textbf{+0.106 ($<$.001)}
& \textbf{+0.045 ($<$.001)}
& \textbf{+0.058 (0.001)}
& \textbf{+0.053 ($<$.001)}
& \textbf{+0.127 ($<$.001)}
& \textbf{+0.040 (0.007)}
& \textbf{+0.071 ($<$.001)} \\

\cmidrule(lr){2-12}

& VIPCGRL
& \textbf{+0.014 (0.047)}
& \textbf{+0.060 ($<$.001)}
& \textbf{+0.041 (0.003)}
& \textbf{+0.135 ($<$.001)}
& \textbf{+0.015 (0.029)}
& \textbf{+0.048 ($<$.001)}
& \textbf{+0.028 (0.024)}
& \textbf{+0.069 (0.002)}
& \textbf{+0.023 (0.021)}
& \textbf{+0.060 (0.002)} \\

\midrule

\textbf{\method{}} ($-\mathcal{L}_{\mathrm{dir}}$)
& VLM-RM
& \textbf{+0.478 ($<$.001)}
& \textbf{+0.604 ($<$.001)}
& \textbf{+0.533 ($<$.001)}
& \textbf{+0.468 ($<$.001)}
& \textbf{+0.504 ($<$.001)}
& \textbf{+0.487 ($<$.001)}
& \textbf{+0.568 ($<$.001)}
& \textbf{+0.434 ($<$.001)}
& \textbf{+0.491 ($<$.001)}
& \textbf{+0.419 ($<$.001)} \\

\cmidrule(lr){2-12}

& IPCGRL
& \textbf{+0.022 (0.010)}
& \textbf{+0.104 ($<$.001)}
& \textbf{+0.030 (0.003)}
& \textbf{+0.079 ($<$.001)}
& \textbf{+0.022 (0.014)}
& \textbf{+0.087 ($<$.001)}
& \textbf{+0.033 (0.014)}
& \textbf{+0.140 ($<$.001)}
& \textbf{+0.040 (0.002)}
& \textbf{+0.054 (0.004)} \\

\cmidrule(lr){2-12}

& MIPCGRL
& \textbf{+0.031 (0.007)}
& \textbf{+0.088 ($<$.001)}
& \textbf{+0.043 ($<$.001)}
& \textbf{+0.093 ($<$.001)}
& \textbf{+0.041 (0.003)}
& \textbf{+0.058 (0.013)}
& \textbf{+0.045 ($<$.001)}
& \textbf{+0.131 ($<$.001)}
& \textbf{+0.047 (0.003)}
& \textbf{+0.074 (0.003)} \\

\cmidrule(lr){2-12}

& VIPCGRL
& +0.010 (0.082)
& \textbf{+0.052 ($<$.001)}
& \textbf{+0.026 (0.005)}
& \textbf{+0.122 ($<$.001)}
& +0.010 (0.172)
& \textbf{+0.048 (0.006)}
& \textbf{+0.020 (0.046)}
& \textbf{+0.073 ($<$.001)}
& \textbf{+0.030 (0.005)}
& \textbf{+0.063 (0.009)} \\

\bottomrule
\end{tabular}
}

\vspace{1pt}
\begin{minipage}{\textwidth}
\tiny
Positive and negative changes indicate higher and lower target-method
performance than the corresponding baseline.
Paired one-sided $t$-tests are conducted over five matched seeds.
Bold entries have a $p$-value below 0.05.
\end{minipage}
\end{table*}

\newpage

\subsection{Comprehensive Evaluation of Generation Quality}

\subsubsection{Metrics}
\label{app:fewshot_comprehensive_metric}
We evaluate generation performance in terms of controllability, local pattern
similarity, global semantic similarity, and structural diversity:

\begin{itemize}
    \setlength{\itemsep}{4pt}

    \item \textbf{Progress ($\uparrow$)} measures controllability as the
    relative reduction in distance to the target condition between the initial
    state $s_0$ and terminal state $s_T$ \cite{earle2021learning}:
    \begin{equation}
        \mathrm{Progress}(s_0,s_T; y,v)
        =
        1-
        \left|
        \frac{v-f_y(s_T)}
             {v-f_y(s_0)}
        \right|,
    \end{equation}
    where $f_y(s)$ evaluates the level property associated with reward type
    $y$, and $v$ is its target value. Higher values indicate more accurate
    satisfaction of the given condition.

    \item \textbf{TPKL-Div ($\downarrow$)} measures local pattern similarity
    by comparing tile and local tile-pattern distributions between generated
    and reference levels \cite{lucas2019tile}. Given reference and generated
    distributions $P$ and $Q$, their KL divergence is
    \begin{equation}
        D_{\mathrm{KL}}(P\parallel Q)
        =
        \sum_{t\in\mathcal{T}}
        P(t)\log\frac{P(t)}{Q(t)}.
    \end{equation}
    We combine tile-level and pattern-level divergences with equal weight:
    \begin{equation}
        \mathrm{TPKL\text{-}Div}
        =
        \frac{1}{2}D_{\mathrm{KL}}(P_{\mathrm{tile}}\parallel Q_{\mathrm{tile}})
        +
        \frac{1}{2}D_{\mathrm{KL}}(P_{\mathrm{pattern}}\parallel
        Q_{\mathrm{pattern}}).
    \end{equation}
    Local patterns are extracted using $2\times2$ and $3\times3$ sliding
    windows. Lower values indicate closer local structural distributions.

    \item \textbf{ViTScore ($\uparrow$)} measures global visual-semantic
    similarity using representations extracted by a pretrained Vision
    Transformer \cite{zhu2024evaluate}. For a generated level $s_T$ and its
    task-specific reference set $\mathcal{D}_{\mathrm{ref}}^{y}$, we compute
    \begin{equation}
        \mathrm{ViTScore}(s_T)
        =
        \frac{1}{|\mathcal{D}_{\mathrm{ref}}^{y}|}
        \sum_{s\in\mathcal{D}_{\mathrm{ref}}^{y}}
        \cos\left(
            f_{\mathrm{ViT}}(s_T),
            f_{\mathrm{ViT}}(s)
        \right).
    \end{equation}
    Higher values indicate greater similarity in global visual-semantic
    structure.

    \item \textbf{Diversity ($\uparrow$)} measures structural variation using
    the normalized pairwise Hamming distance among $M$ levels generated from
    the same instruction \cite{baek2025human}:
    \begin{equation}
        \mathrm{Diversity}
        =
        \frac{2}{M(M-1)HW}
        \sum_{a<b}
        \sum_{u=1}^{H}
        \sum_{v=1}^{W}
        \mathbf{1}
        \left[
            s^{(a)}_{u,v}\neq s^{(b)}_{u,v}
        \right].
    \end{equation}
    Higher values indicate greater variation in tile arrangements and should
    be interpreted together with the other generation-quality metrics.
\end{itemize}

\newpage

\subsubsection{Results}

As shown in Table~\ref{tab:fewshot_multimetric}, \method{} achieves the strongest controllability on both unseen and seen domains, confirming that reward transfer primarily improves condition satisfaction. Its local pattern similarity remains competitive, but the lower ViTScore and Diversity relative to some baselines indicate that this improvement does not necessarily preserve global visual structure or output variation. Notably, VLM-RM achieves high semantic similarity and diversity despite low controllability, showing that these metrics alone do not imply successful instruction grounding. Future work could jointly incorporate domain-aware structural objectives and diversity regularization to improve visual-semantic consistency and content variation without sacrificing controllability.

\begin{table*}[!h]
\centering
\footnotesize
\caption{\textbf{Few-shot generation performance across evaluation metrics.}
We report results for unseen target domains, seen source domains, and their aggregate.
Arrows indicate whether higher or lower values are preferred.}
\label{tab:fewshot_multimetric}

\begin{tabular}{@{}llcccc@{}}
\toprule
Split & Method
& Progress$\uparrow$
& TPKL-Div$\downarrow$
& ViTScore$\uparrow$
& Diversity$\uparrow$ \\
\midrule

\multirow{6}{*}{Unseen}
& IPCGRL \cite{baek2025ipcgrl}
& 0.594\std{0.006} & 0.891\std{0.010}
& 0.611\std{0.004} & 0.492\std{0.020} \\
& MIPCGRL \cite{kim2026multi}
& 0.596\std{0.005} & 0.879\std{0.009}
& 0.604\std{0.008} & 0.464\std{0.025} \\
& VIPCGRL \cite{baek2025human}
& 0.612\std{0.008} & 0.918\std{0.004}
& 0.616\std{0.002} & 0.528\std{0.007} \\
& VLM-RM \cite{rocamonde2024vision}
& 0.201\std{0.020} & 1.086\std{0.006}
& 0.621\std{0.001} & 0.710\std{0.004} \\
\cmidrule(lr){2-6}
& \method{} ($-\mathcal{L}_{\mathrm{dir}}$)
& 0.685\std{0.004} & 0.892\std{0.004}
& 0.603\std{0.007} & 0.469\std{0.014} \\
& \method{}
& 0.689\std{0.003} & 0.889\std{0.005}
& 0.606\std{0.004} & 0.471\std{0.006} \\

\midrule

\multirow{6}{*}{Seen}
& IPCGRL \cite{baek2025ipcgrl}
& 0.675\std{0.004} & 0.889\std{0.010}
& 0.614\std{0.003} & 0.489\std{0.020} \\
& MIPCGRL \cite{kim2026multi}
& 0.662\std{0.002} & 0.876\std{0.012}
& 0.611\std{0.005} & 0.459\std{0.028} \\
& VIPCGRL \cite{baek2025human}
& 0.685\std{0.003} & 0.916\std{0.003}
& 0.626\std{0.001} & 0.515\std{0.005} \\
& VLM-RM \cite{rocamonde2024vision}
& 0.189\std{0.013} & 1.089\std{0.005}
& 0.620\std{0.001} & 0.714\std{0.004} \\
\cmidrule(lr){2-6}
& \method{} ($-\mathcal{L}_{\mathrm{dir}}$)
& 0.704\std{0.003} & 0.893\std{0.002}
& 0.604\std{0.005} & 0.467\std{0.011} \\
& \method{}
& 0.709\std{0.005} & 0.891\std{0.004}
& 0.609\std{0.004} & 0.470\std{0.007} \\

\midrule

\multirow{6}{*}{Aggregate}
& IPCGRL \cite{baek2025ipcgrl}
& 0.659\std{0.004} & 0.890\std{0.010}
& 0.614\std{0.003} & 0.490\std{0.020} \\
& MIPCGRL \cite{kim2026multi}
& 0.649\std{0.002} & 0.876\std{0.012}
& 0.610\std{0.005} & 0.460\std{0.027} \\
& VIPCGRL \cite{baek2025human}
& 0.670\std{0.003} & 0.917\std{0.003}
& 0.624\std{0.001} & 0.518\std{0.005} \\
& VLM-RM \cite{rocamonde2024vision}
& 0.191\std{0.013} & 1.088\std{0.005}
& 0.620\std{0.001} & 0.713\std{0.003} \\
\cmidrule(lr){2-6}
& \method{} ($-\mathcal{L}_{\mathrm{dir}}$)
& 0.700\std{0.003} & 0.893\std{0.002}
& 0.604\std{0.005} & 0.467\std{0.011} \\
& \method{}
& 0.705\std{0.005} & 0.891\std{0.004}
& 0.608\std{0.003} & 0.470\std{0.007} \\

\bottomrule
\end{tabular}
\end{table*}
\clearpage

\section{Cross-domain Semantic Alignment Details}
\label{app:text_level_condition_alignment}
\subsection{Derivation and Validity}

We provide a least-squares derivation of the cross-domain semantic direction used in the main text.
For each domain--reward-type group $\mathcal{I}_{g,k}$, consider a centered linear model relating the normalized condition value $c_i$ to the normalized text representation $\tilde{\mathbf{z}}_i$:
\begin{equation}
    \tilde{\mathbf{z}}_i
    =
    \mathbf{a}_{g,k}
    +
    c_i\boldsymbol{\beta}_{g,k}
    +
    \boldsymbol{\epsilon}_i.
\end{equation}
The least-squares estimate is obtained by minimizing
\begin{equation}
    \min_{\mathbf{a}_{g,k},\,\boldsymbol{\beta}_{g,k}}
    \sum_{i\in\mathcal{I}_{g,k}}
    \left\|
        \tilde{\mathbf{z}}_i
        -
        \mathbf{a}_{g,k}
        -
        c_i\boldsymbol{\beta}_{g,k}
    \right\|_2^2.
\end{equation}
After eliminating the intercept through group-wise centering, the estimated slope is
\begin{equation}
    \boldsymbol{\beta}_{g,k}
    =
    \frac{
        \sum_{i\in\mathcal{I}_{g,k}}
        (c_i-\bar{c}_{g,k})
        (\tilde{\mathbf{z}}_i-\bar{\mathbf{z}}_{g,k})
    }{
        \sum_{i\in\mathcal{I}_{g,k}}
        (c_i-\bar{c}_{g,k})^2
    }
    =
    \frac{\mathbf{v}_{g,k}}{S_{g,k}},
\label{eq:appendix_slope}
\end{equation}
where $S_{g,k}$ is the centered condition sum of squares. Because $S_{g,k}$ is a positive scalar for a non-degenerate group, normalizing the slope removes this factor:
\begin{equation}
    \frac{\boldsymbol{\beta}_{g,k}}
         {\|\boldsymbol{\beta}_{g,k}\|_2}
    =
    \frac{\mathbf{v}_{g,k}}
         {\|\mathbf{v}_{g,k}\|_2}
    =
    \mathbf{d}_{g,k}.
\end{equation}

Thus, the proposed semantic direction is equivalent to the normalized direction of a centered linear regression. Its magnitude depends on the domain-specific condition scale, whereas its orientation captures the semantic change associated with increasing the condition.

A direction estimate is treated as valid only when the group contains sufficient samples and non-negligible condition variation:
\begin{equation}
    n_{g,k}=|\mathcal{I}_{g,k}|\geq N_{\min},
    \qquad
    \sigma^2_{g,k}
    =
    \frac{1}{n_{g,k}}
    \sum_{i\in\mathcal{I}_{g,k}}
    (c_i-\bar{c}_{g,k})^2
    >
    \epsilon_{\mathrm{var}}.
\label{eq:appendix_direction_validity}
\end{equation}
Defining
\begin{equation}
    \mathcal{V}_k
    =
    \left\{
        g
        \mid
        n_{g,k}\geq N_{\min},
        \;
        \sigma^2_{g,k}>\epsilon_{\mathrm{var}}
    \right\},
\end{equation}
the set of valid cross-domain pairs is
\begin{equation}
    \mathcal{P}
    =
    \left\{
        (g,g',k)
        \mid
        g<g',
        \;
        g,g'\in\mathcal{V}_k
    \right\}.
\end{equation}
The alignment loss is evaluated only over these pairs. Consequently, the objective aligns the orientation of equivalent quantitative changes without constraining domain-specific representation means, distributions, or condition ranges.

\subsection{Implementation Details}
\label{sec:direction_implementation}

We implement cross-domain semantic alignment directly on the 64-dimensional text representations. The condition values are normalized to $[0,1]$ for each reward type. Within each mini-batch of size $B$, samples are partitioned by domain and reward type using the binary mask
\begin{equation}
m_{g,k,i}
=
\mathbf{1}\{g_i=g\}\,
\mathbf{1}\{y_i=k\}
\end{equation}
forming a tensor of size $G\times K\times B$. Group-wise means, centered condition values, and regression statistics in Eq.~\eqref{eq:appendix_slope} are then computed simultaneously for all domain--reward-type groups using vectorized JAX operations.

We use $N_{\min}=2$ and $\epsilon_{\mathrm{var}}=10^{-4}$ for the validity criterion in Eq.~\eqref{eq:appendix_direction_validity}. Invalid groups are masked before direction normalization to prevent unstable gradients from degenerate regression estimates. For additional numerical stability, all representations and direction vectors are normalized as
\begin{equation}
    \operatorname{Norm}_{\epsilon}(\mathbf{x})
    =
    \frac{\mathbf{x}}
    {\sqrt{\max(\|\mathbf{x}\|_2^2,\epsilon^2)}},
    \qquad
    \epsilon=10^{-6}.
\end{equation}
Pairwise cosine similarities are computed for all domains simultaneously, after which an upper-triangular mask retains each distinct domain pair once. The loss is averaged over valid pairs; when a mini-batch contains no valid pair, it evaluates to zero. The implementation uses conditional masking rather than multiplication to prevent undefined intermediate values from propagating through masked terms.

The released configuration uses $\lambda_{\mathrm{dir}}=0.03$, while the contrastive, reward-classification, and condition-regression losses each have weight $1.0$. Condition regression uses the mean absolute error. Training is performed for 3,000 epochs with a batch size of 2,048 using AdamW, an initial learning rate of $10^{-3}$, and weight decay of $10^{-5}$. The CLIP backbone remains frozen, while the text projection network receives gradients from the alignment objective.

\clearpage
\subsection{Code Implementation}
\begin{code}[!h]
\caption{JAX implementation of cross-domain semantic alignment.}
\label{code:cross_domain_alignment}
\begin{lstlisting}[style=pythonpaper]
def normalize(x, eps=1e-6):
    sq_norm = jnp.sum(x * x, axis=-1, keepdims=True)
    return x * jax.lax.rsqrt(jnp.maximum(sq_norm, eps ** 2))


def alignment_loss(z, domain, reward_type, condition, G, K,
                   min_group_size=2, variance_eps=1e-4):
    z = normalize(z)

    domain_mask = domain[None, :] == jnp.arange(G)[:, None]
    reward_mask = reward_type[None, :] == jnp.arange(K)[:, None]
    mask = (domain_mask[:, None] & reward_mask[None, :]).astype(jnp.float32)

    n = mask.sum(-1)
    safe_n = jnp.maximum(n, 1.0)

    c_mean = (mask * condition).sum(-1) / safe_n
    z_mean = (mask[..., None] * z).sum(-2) / safe_n[..., None]

    dc = condition - c_mean[..., None]
    dz = z - z_mean[..., None, :]

    variance = (mask * dc ** 2).sum(-1) / safe_n
    valid = (n >= min_group_size) & (variance > variance_eps)

    direction = (mask[..., None] * dc[..., None] * dz).sum(-2)
    direction = normalize(jnp.where(valid[..., None], direction, 0.0))

    cosine = jnp.sum(
        direction[:, None] * direction[None, :], axis=-1
    )

    pairs = valid[:, None] & valid[None, :]
    pairs = pairs & jnp.triu(
        jnp.ones((G, G), dtype=bool), k=1
    )[..., None]

    loss = jnp.where(pairs, 1.0 - cosine, 0.0).sum()
    return loss / jnp.maximum(pairs.sum(), 1)
\end{lstlisting}
\end{code}

\clearpage

\subsection{Effect of Directional Alignment on Few-Shot Reward Prediction}
\label{sec:direction_reward_prediction_analysis}

\begin{figure*}[!h]
    \centering
    \includegraphics[width=0.60\textwidth]
    {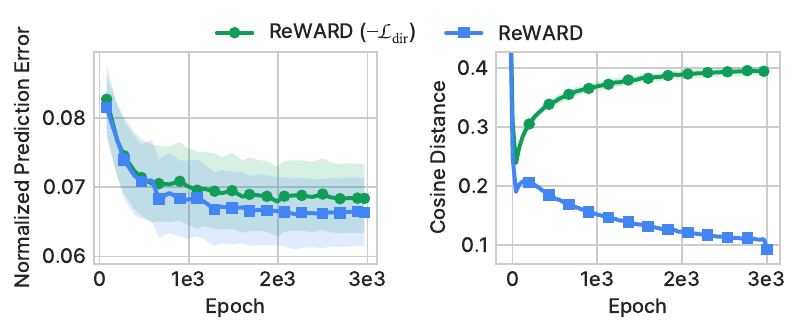}

    \caption{\textbf{Effect of directional alignment on few-shot reward prediction.}
    We compare \method{} with its directional-alignment ablation,
    \method{} ($-\mathcal{L}_{\mathrm{dir}}$), in the few-shot target-domain
    setting. Left: \method{} achieves a lower normalized reward-prediction error
    after convergence. Right: directional alignment progressively reduces the
    cosine distance between domain-specific condition directions, whereas the
    distance increases when $\mathcal{L}_{\mathrm{dir}}$ is removed.
    Shaded regions indicate confidence intervals across the five leave-one-domain-out target folds.}
    \label{fig:decoder_training_losses}
\end{figure*}

We further examine how directional alignment affects representation geometry
and reward prediction in the few-shot target-domain setting.
Figure~\ref{fig:decoder_training_losses} compares the full \method{} model with
an ablation that removes $\mathcal{L}_{\mathrm{dir}}$.
Without directional alignment, the cosine distance between domain-specific
condition directions increases during training, indicating that point-wise
reward supervision alone does not preserve a consistent ordering of
continuous conditions across domains.
In contrast, \method{} progressively reduces this distance, demonstrating that
$\mathcal{L}_{\mathrm{dir}}$ organizes condition changes along more coherent
cross-domain directions.
This improved geometry is accompanied by a consistently lower normalized
reward-prediction error after convergence.
Together, these results support the role of directional alignment in improving
few-shot reward inference by regularizing how continuous conditions are
represented across domains.

\subsection{Effect of Directional Alignment on Few-Shot Generation Results}
\label{sec:direction_generation_analysis}

The results in Table~\ref{tab:crossdomain_significant} show that both variants of ReWARD consistently improve upon VIPCGRL, particularly on unseen domains. ReWARD outperforms VIPCGRL across all five unseen domains, while the variant without directional alignment also yields significant improvements in every unseen domain. These results indicate that the proposed cross-domain reward transfer framework provides the primary gain over representation-based reward modeling alone.

\begin{table*}[!h]
\centering
\tiny
\setlength{\tabcolsep}{1.1pt}
\renewcommand{\arraystretch}{1.00}
\caption{\textbf{Performance differences and statistical comparisons for cross-domain few-shot generation.} Each entry reports the mean performance change from the baseline to the target method, followed by the corresponding $p$-value. Significant comparisons are shown in bold.}

\label{tab:crossdomain_significant}

\resizebox{\textwidth}{!}{
\begin{tabular}{ll cc cc cc cc cc}
\toprule
& & \multicolumn{2}{c}{Doom}
& \multicolumn{2}{c}{Pok\'emon}
& \multicolumn{2}{c}{Sokoban}
& \multicolumn{2}{c}{Dungeon}
& \multicolumn{2}{c}{Zelda} \\
\cmidrule(lr){3-4}
\cmidrule(lr){5-6}
\cmidrule(lr){7-8}
\cmidrule(lr){9-10}
\cmidrule(lr){11-12}

Baseline & Target method
& Seen & Unseen
& Seen & Unseen
& Seen & Unseen
& Seen & Unseen
& Seen & Unseen \\
\midrule

VIPCGRL
& ReWARD ($-\mathcal{L}_{\mathrm{dir}}$)
& +0.010 (0.082)
& \textbf{+0.052 ($<$.001)}
& \textbf{+0.026 (0.005)}
& \textbf{+0.122 ($<$.001)}
& +0.010 (0.172)
& \textbf{+0.048 (0.006)}
& \textbf{+0.020 (0.046)}
& \textbf{+0.073 ($<$.001)}
& \textbf{+0.030 (0.005)}
& \textbf{+0.063 (0.009)} \\

& ReWARD
& \textbf{+0.014 (0.047)}
& \textbf{+0.060 ($<$.001)}
& \textbf{+0.041 (0.003)}
& \textbf{+0.135 ($<$.001)}
& \textbf{+0.015 (0.029)}
& \textbf{+0.048 ($<$.001)}
& \textbf{+0.028 (0.024)}
& \textbf{+0.069 (0.002)}
& \textbf{+0.023 (0.021)}
& \textbf{+0.060 (0.002)} \\

\midrule

ReWARD ($-\mathcal{L}_{\mathrm{dir}}$)
& ReWARD
& +0.004 (0.323)
& +0.007 (0.052)
& +0.016 (0.101)
& \textbf{+0.013 (0.021)}
& +0.005 (0.227)
& +0.000 (0.490)
& +0.008 (0.085)
& -0.004 (0.845)
& -0.007 (0.765)
& -0.003 (0.586) \\

\bottomrule
\end{tabular}
}

\vspace{1pt}
\begin{minipage}{\textwidth}
\tiny
Positive and negative changes indicate higher and lower target-method
performance than the corresponding baseline.
Paired one-sided tests are conducted over matched seeds.
Bold entries have a $p$-value below 0.05.
\end{minipage}
\end{table*}

Directional alignment provides a more targeted, complementary improvement within the proposed framework. Compared with ReWARD ($-\mathcal{L}_{\mathrm{dir}}$), the full model obtains higher mean performance in several domains, with a significant improvement on the unseen Pok\'emon domain. The remaining differences are relatively small and are not consistently significant, suggesting that directional alignment does not uniformly improve every downstream setting. Instead, it regularizes domain-specific condition representations and is most beneficial when cross-domain semantic directions would otherwise be weakly aligned under limited target-domain supervision. This interpretation is consistent with Figure~\ref{fig:decoder_training_losses}, where directional alignment reduces the discrepancy between domain-specific condition directions and improves few-shot reward prediction after convergence.

\clearpage

\section{Reward Prediction from Shared Representations}
\label{sec:appendix_reward_prediction}

\subsection{Reward Factorization and Objective}

Given an instruction representation $\mathbf{z}_i$, the reward decoder models the reward specification as a discrete reward-function type $y_i$ and a continuous target condition $c_i$. This structured prediction can be factorized as
\begin{equation}
    p_{\theta}(y_i,c_i\mid\mathbf{z}_i)
    =
    p_{\theta}(y_i\mid\mathbf{z}_i)\,
    p_{\theta}(c_i\mid y_i,\mathbf{z}_i).
\label{eq:appendix_reward_factorization}
\end{equation}
The decoder produces reward-type logits and type-specific condition predictions:
\begin{equation}
    \mathbf{q}_i,\hat{\mathbf{c}}_i
    =
    D_{\theta}(\mathbf{z}_i),
    \qquad
    \mathbf{q}_i\in\mathbb{R}^{K},
    \quad
    \hat{\mathbf{c}}_i\in[0,1]^{K}.
\label{eq:appendix_reward_decoder}
\end{equation}
The categorical component is parameterized as
\begin{equation}
    p_{\theta}(y_i=k\mid\mathbf{z}_i)
    =
    \frac{\exp(q_{i,k})}
    {\sum_{j=1}^{K}\exp(q_{i,j})}.
\end{equation}
For condition prediction, only the output associated with the ground-truth reward type is supervised. The implemented mean absolute error can be interpreted as the negative log-likelihood of a Laplace observation model with a fixed scale. Omitting constants and absorbing the scale into the loss coefficient gives
\begin{equation}
    \mathcal{L}_{\mathrm{dec}}
    =
    \frac{1}{|\mathcal{D}_{L}|}
    \sum_{i\in\mathcal{D}_{L}}
    \left[
        \lambda_{\mathrm{cls}}
        \operatorname{CE}(\mathbf{q}_i,y_i)
        +
        \lambda_{\mathrm{reg}}
        \left|
            \hat{c}_{i,y_i}-c_i
        \right|
    \right],
\label{eq:appendix_decoder_loss}
\end{equation}
where $\mathcal{D}_{L}$ denotes the reward-labeled training samples. Supervising only $\hat{c}_{i,y_i}$ prevents condition outputs associated with unrelated reward types from affecting the regression objective.

Let $v_i$ denote the raw target value before normalization. Because condition distributions are non-negative and right-skewed, we first apply a logarithmic transformation and then perform reward-type-specific min--max normalization:
\begin{equation}
    c_i
    =
    \mathcal{N}_{y_i}(v_i)
    =
    \frac{
        \log(1+v_i)-\ell_{y_i}
    }{
        u_{y_i}-\ell_{y_i}
    },
\label{eq:appendix_condition_normalization}
\end{equation}
where $\ell_k$ and $u_k$ are the minimum and maximum log-transformed values for reward type $k$, precomputed over the full dataset by pooling samples across all domains.
These fold-independent normalization bounds are shared across domains and are therefore not domain-specific.
The inverse transformation is
\begin{equation}
    \mathcal{N}^{-1}_{k}(c)
    =
    \exp\left(
        c(u_k-\ell_k)+\ell_k
    \right)-1.
\label{eq:appendix_condition_denormalization}
\end{equation}

For a reward-unannotated instruction, the predicted reward parameters are
\begin{equation}
    \hat{y}_i
    =
    \arg\max_k q_{i,k},
    \qquad
    \hat{v}_i
    =
    \mathcal{N}^{-1}_{\hat{y}_i}
    \left(
        \hat{c}_{i,\hat{y}_i}
    \right).
\label{eq:appendix_reward_inference}
\end{equation}
These parameters instantiate the temporal reward used for policy optimization:
\begin{equation}
    r^{\mathrm{pred}}_t
    =
    \left|
        \hat{v}_i-f_{\hat{y}_i}(s_{t-1})
    \right|_1
    -
    \left|
        \hat{v}_i-f_{\hat{y}_i}(s_t)
    \right|_1.
\label{eq:appendix_predicted_reward}
\end{equation}
The reward is therefore positive when the evaluated level property moves closer to the predicted target condition.

\clearpage

\subsection{Implementation Details}
\label{sec:appendix_reward_implementation}

The reward decoder receives the 64-dimensional normalized text representation.
It uses a two-layer shared trunk with 128 hidden units, GELU activations, layer normalization, and a dropout rate of $0.1$.
The trunk is followed by separate classification and regression branches, each consisting of a 64-dimensional hidden layer and a $K$-dimensional output layer.
A sigmoid activation constrains the predicted condition values to $[0,1]$.
The classification and regression losses are equally weighted.
Decoder gradients update the trainable text projection network, whereas the pretrained CLIP backbone remains frozen.

The normalization bounds $\ell_k$ and $u_k$ are precomputed over the full dataset for each reward type and stored as non-trainable checkpoint variables.
They remain fixed and are independent of the training and evaluation folds.
At inference time, the decoder selects the reward type with the highest logit, gathers its corresponding condition prediction, and converts it to the original scale using Eq.~\eqref{eq:appendix_condition_denormalization}.
The predicted reward type and condition are then passed to the corresponding level evaluator to construct an executable reward.

This reward prediction determines how reward-unannotated target-domain instructions are used during downstream RL training.
All methods use the same reward-labeled source-domain data and the same 3\% of reward-labeled target-domain instructions.
IPCGRL, MIPCGRL, and VIPCGRL cannot use the remaining 97\% for policy learning because they require ground-truth reward specifications.
In contrast, \method{} predicts reward types and target conditions for these reward-unannotated instructions, allowing the full target-domain instruction set to contribute to RL training without additional ground-truth reward supervision.

\subsection{Reward-Condition Prediction on Unseen Domains} \label{sec:unseen_reward_regression} 
We evaluate whether the learned representation supports continuous reward-condition prediction on unseen domains. As shown in Table~\ref{tab:unseen_reward_regression}, few-shot target-domain supervision substantially improves all regression metrics over the zero-shot setting, indicating that a small amount of target data is important for grounding domain-specific condition scales. Compared with the variant without $\mathcal{L}_{\mathrm{dir}}$, the full \method{} model achieves better results on most metrics for Pok\'emon, Sokoban, Dungeon, and Zelda, although the ablation performs slightly better on Doom and several MAE measurements. Overall, these results suggest that directional alignment generally improves cross-domain condition representations, while its benefit varies across target domains.

\begin{table*}[!h]
\centering
\footnotesize
\caption{\textbf{Reward-condition regression performance on unseen domains.}
All error metrics are computed using condition values min--max normalized within each domain and reward type.
For this diagnostic analysis, metrics are measured at the best epoch for each run and then averaged across runs, whereas all main experiments use the
final-epoch checkpoints.
Lower values are better for MSE, RMSE, and MAE, whereas higher values are better for $R^2$ and Pearson $r$.
The best result for each target domain is shown in bold.}
\label{tab:unseen_reward_regression}
\begin{tabular}{lllccccc}
\toprule
Target Domain & Method & Setting
& MSE $\downarrow$
& RMSE $\downarrow$
& MAE $\downarrow$
& $R^2$ $\uparrow$
& Pearson $r$ $\uparrow$ \\
\midrule

\multirow{3}{*}{Doom}
& \method{}
& Zero-shot
& $0.0308$
& $0.1756$
& $0.1372$
& $0.0023$
& $0.3709$ \\
& \method{} ($-\mathcal{L}_{\mathrm{dir}}$)
& Few-shot
& $\mathbf{0.0059}$
& $\mathbf{0.0765}$
& $\mathbf{0.0398}$
& $\mathbf{0.8105}$
& $\mathbf{0.9033}$ \\
& \method{}
& Few-shot
& $0.0064$
& $0.0800$
& $0.0407$
& $0.7927$
& $0.8922$ \\
\midrule

\multirow{3}{*}{Pok\'emon}
& \method{}
& Zero-shot
& $0.0451$
& $0.2123$
& $0.1481$
& $0.0927$
& $0.6654$ \\
& \method{} ($-\mathcal{L}_{\mathrm{dir}}$)
& Few-shot
& $0.0094$
& $0.0971$
& $0.0507$
& $0.8102$
& $0.9032$ \\
& \method{}
& Few-shot
& $\mathbf{0.0090}$
& $\mathbf{0.0949}$
& $\mathbf{0.0490}$
& $\mathbf{0.8188}$
& $\mathbf{0.9079}$ \\
\midrule

\multirow{3}{*}{Sokoban}
& \method{}
& Zero-shot
& $0.0254$
& $0.1593$
& $0.1064$
& $0.7045$
& $0.8395$ \\
& \method{} ($-\mathcal{L}_{\mathrm{dir}}$)
& Few-shot
& $0.0201$
& $0.1417$
& $\mathbf{0.0832}$
& $0.7662$
& $0.8793$ \\
& \method{}
& Few-shot
& $\mathbf{0.0194}$
& $\mathbf{0.1393}$
& $0.0846$
& $\mathbf{0.7741}$
& $\mathbf{0.8808}$ \\
\midrule

\multirow{3}{*}{Dungeon}
& \method{}
& Zero-shot
& $0.0609$
& $0.2467$
& $0.1635$
& $-0.0085$
& $0.6095$ \\
& \method{} ($-\mathcal{L}_{\mathrm{dir}}$)
& Few-shot
& $0.0282$
& $0.1679$
& $\mathbf{0.0894}$
& $0.5333$
& $0.7712$ \\
& \method{}
& Few-shot
& $\mathbf{0.0281}$
& $\mathbf{0.1675}$
& $0.0899$
& $\mathbf{0.5351}$
& $\mathbf{0.7731}$ \\
\midrule

\multirow{3}{*}{Zelda}
& \method{}
& Zero-shot
& $0.1670$
& $0.4087$
& $0.1908$
& $-1.3588$
& $0.7033$ \\
& \method{} ($-\mathcal{L}_{\mathrm{dir}}$)
& Few-shot
& $0.0178$
& $0.1334$
& $0.0666$
& $0.7486$
& $0.8686$ \\
& \method{}
& Few-shot
& $\mathbf{0.0158}$
& $\mathbf{0.1258}$
& $\mathbf{0.0658}$
& $\mathbf{0.7764}$
& $\mathbf{0.8835}$ \\
\bottomrule
\end{tabular}
\end{table*}

\begin{table*}[!t] \centering \scriptsize \caption{\textbf{Reward-condition prediction under different supervision settings.} Each scatter plot compares the ground-truth and predicted normalized condition values, where the diagonal indicates perfect prediction.} \label{tab:decoder_scatter} \setlength{\tabcolsep}{3pt} \begin{tabular}{@{} >{\centering\arraybackslash}m{0.14\textwidth} >{\centering\arraybackslash}m{0.82\textwidth} @{}} \method{} (Zero-shot) & \includegraphics[ width=\linewidth ]{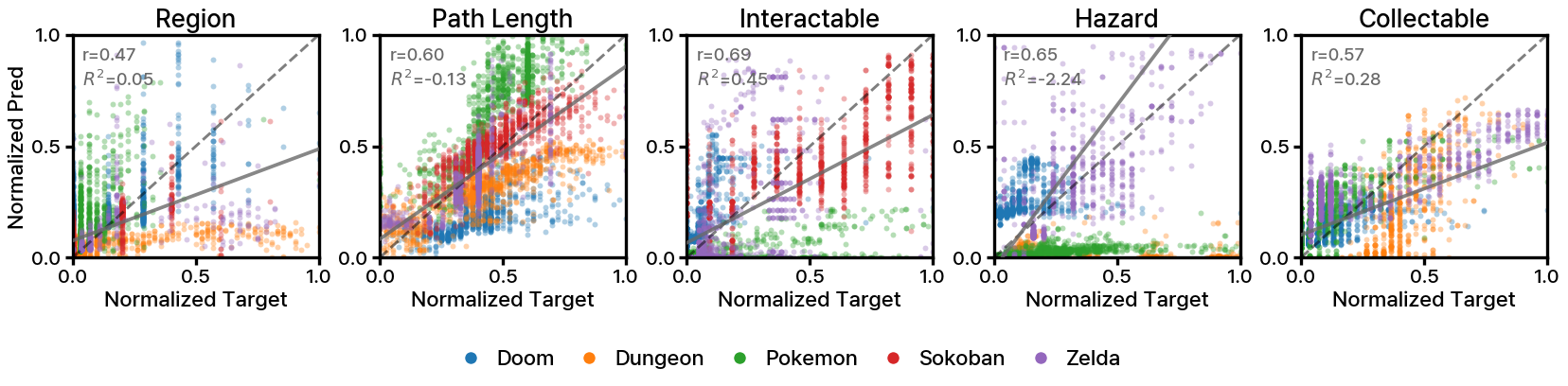} \\[2pt] \method{} ($-\mathcal{L}_{\mathrm{dir}}$) & \includegraphics[ width=\linewidth ]{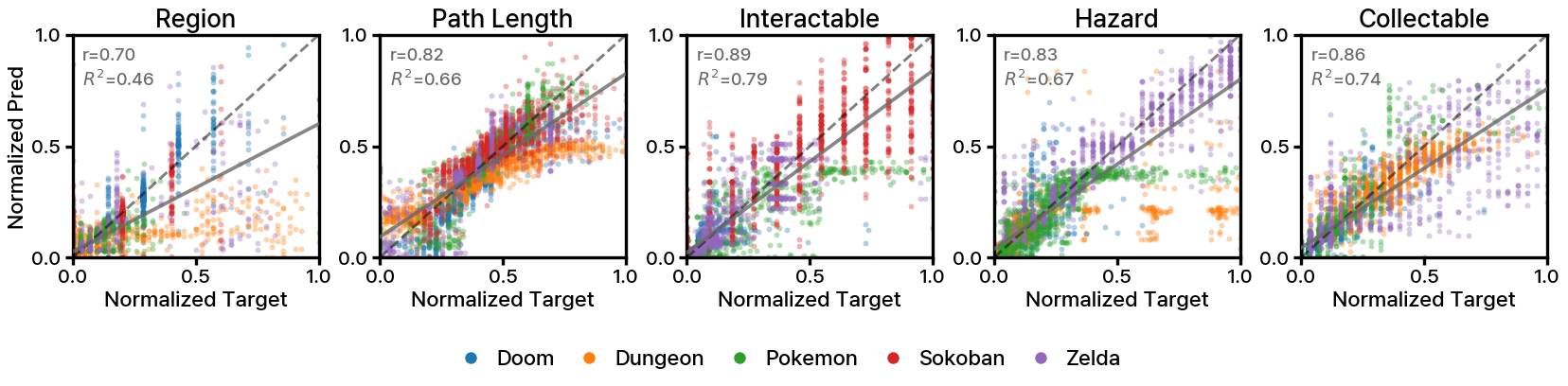} \\[2pt] \method{} & \includegraphics[ width=\linewidth ]{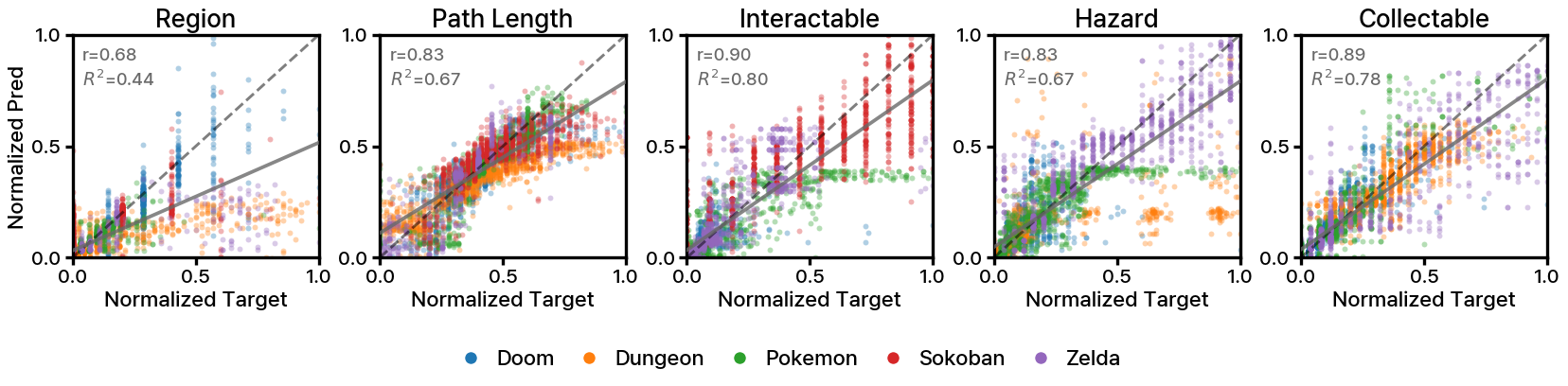} \\ \end{tabular} \end{table*}

\clearpage

\subsection{Code Implementation}

\begin{code}[!h]
\caption{JAX implementation of structured reward prediction.}
\label{code:reward_prediction}
\begin{lstlisting}[style=pythonpaper]
class RewardDecoder(nn.Module):
    num_classes: int = 5
    hidden_dim: int = 128
    num_layers: int = 2
    dropout_rate: float = 0.1

    @nn.compact
    def __call__(self, z, training=False):
        x = z
        for _ in range(self.num_layers):
            x = nn.Dense(self.hidden_dim)(x)
            x = nn.gelu(x)
            x = nn.LayerNorm()(x)
            x = nn.Dropout(self.dropout_rate)(
                x, deterministic=not training
            )

        cls = nn.gelu(nn.Dense(self.hidden_dim // 2)(x))
        reg = nn.gelu(nn.Dense(self.hidden_dim // 2)(x))

        logits = nn.Dense(self.num_classes)(cls)
        condition = jax.nn.sigmoid(nn.Dense(self.num_classes)(reg))
        return logits, condition


def decoder_loss(logits, condition_pred, reward_type, condition):
    cls_loss = optax.softmax_cross_entropy_with_integer_labels(
        logits, reward_type
    ).mean()

    selected = condition_pred[
        jnp.arange(condition.shape[0]), reward_type
    ]
    reg_loss = jnp.abs(selected - condition).mean()
    return cls_loss + reg_loss


def decode_reward(logits, condition_pred, norm_min, norm_max):
    reward_type = jnp.argmax(logits, axis=-1)
    condition_norm = condition_pred[
        jnp.arange(logits.shape[0]), reward_type
    ]

    condition_log = (
        condition_norm
        * (norm_max[reward_type] - norm_min[reward_type])
        + norm_min[reward_type]
    )
    condition_raw = jnp.expm1(jnp.maximum(condition_log, 0.0))
    return reward_type, condition_raw
\end{lstlisting}
\end{code}

\clearpage

\section{Full-Shot Evaluation of Representation Utility}
\label{app:fullshot_representation}

We further evaluate the utility of the learned representations through
downstream level generation. In this full-shot setting, every instruction is
paired with its ground-truth reward, and all methods train on the same complete
instruction set and reward supervision. Each domain configuration is used to
jointly train a single conditional policy. Holding reward availability
constant provides a downstream measure of how effectively each representation
supports multi-domain policy control.

\subsection{Joint Training Domain Configurations}
\label{app:fullshot_domain_configurations}

We construct separate joint-training settings containing two, three, and five
domains. The two- and three-domain settings each contain three fixed domain
configurations, while the five-domain setting jointly includes all domains.
Table~\ref{tab:fullshot_domain_configurations} lists the exact compositions.
For each domain count, the reported performance is aggregated across its
configurations and five training seeds.

\begin{table}[!h]
\centering
\small
\caption{\textbf{Domain configurations used for full-shot representation
evaluation.} All domains within each configuration are jointly used to train
a shared representation and conditional policy.}
\label{tab:fullshot_domain_configurations}
\begin{tabular}{cl}
\toprule
Domains & Jointly trained domains \\
\midrule
2 & Dungeon, Pok\'emon \\
2 & Sokoban, Zelda \\
2 & Pok\'emon, Doom \\
\midrule
3 & Dungeon, Pok\'emon, Sokoban \\
3 & Pok\'emon, Doom, Zelda \\
3 & Sokoban, Doom, Zelda \\
\midrule
5 & Doom, Dungeon, Pok\'emon, Sokoban, Zelda \\
\bottomrule
\end{tabular}
\end{table}

As more domains are jointly trained, the representation must preserve a
broader range of domain-specific condition meanings while maintaining
consistent semantic structure across domains. These configurations therefore
evaluate whether the learned representation remains useful as multi-domain
learning becomes more demanding.

\subsection{Statistical Significance Analysis}
\label{app:fullshot_significance}

Table~\ref{tab:fullshot_pairwise_significance} summarizes the pairwise statistical comparisons for the full-shot evaluation.
All ReWARD variants significantly outperform IPCGRL across every domain-count setting and MIPCGRL in the three- and five-domain settings.
Full ReWARD also significantly outperforms VIPCGRL with two and five domains, although the difference is not significant with three domains.
Direct comparisons with the ablations show a significant improvement over $-\mathcal{L}_{\mathrm{dec}}$ only in the two-domain setting and no significant improvement over $-\mathcal{L}_{\mathrm{dir}}$, indicating that the benefits of combining the objectives vary across multi-domain training settings.

\begin{table*}[!h]
\centering
\footnotesize
\renewcommand{\arraystretch}{0.95}
\caption{\textbf{Performance differences and statistical comparisons for
full-shot generation.}
Each entry reports the mean Progress change followed by the corresponding raw
$p$-value. Significant comparisons are shown in bold.}
\label{tab:fullshot_pairwise_significance}
\begin{tabular}{@{}llccc@{}}
\toprule
Target method & Baseline
& 2 Domains
& 3 Domains
& 5 Domains \\
\midrule

\textbf{ReWARD ($-\mathcal{L}_{\mathrm{dec}}$)}
& IPCGRL
& \textbf{+0.012 (0.003)}
& \textbf{+0.031 ($<$.001)}
& \textbf{+0.052 ($<$.001)} \\
\cmidrule(lr){2-5}
& MIPCGRL
& +0.004 (0.274)
& \textbf{+0.038 ($<$.001)}
& \textbf{+0.066 ($<$.001)} \\
\cmidrule(lr){2-5}
& VIPCGRL
& +0.012 (0.102)
& \textbf{+0.018 (0.004)}
& +0.013 (0.092) \\

\midrule

\textbf{ReWARD ($-\mathcal{L}_{\mathrm{dir}}$)}
& IPCGRL
& \textbf{+0.022 (0.004)}
& \textbf{+0.022 ($<$.001)}
& \textbf{+0.056 ($<$.001)} \\
\cmidrule(lr){2-5}
& MIPCGRL
& +0.015 (0.057)
& \textbf{+0.030 ($<$.001)}
& \textbf{+0.070 ($<$.001)} \\
\cmidrule(lr){2-5}
& VIPCGRL
& \textbf{+0.022 (0.015)}
& \textbf{+0.010 (0.009)}
& \textbf{+0.015 (0.049)} \\

\midrule

\textbf{ReWARD}
& IPCGRL
& \textbf{+0.025 ($<$.001)}
& \textbf{+0.016 (0.016)}
& \textbf{+0.059 ($<$.001)} \\
\cmidrule(lr){2-5}
& MIPCGRL
& +0.017 (0.053)
& \textbf{+0.023 ($<$.001)}
& \textbf{+0.073 ($<$.001)} \\
\cmidrule(lr){2-5}
& VIPCGRL
& \textbf{+0.024 (0.022)}
& +0.003 (0.279)
& \textbf{+0.017 (0.030)} \\

\midrule

\textbf{ReWARD}
& ReWARD ($-\mathcal{L}_{\mathrm{dec}}$)
& \textbf{+0.013 (0.008)}
& -0.015 (0.990)
& +0.008 (0.104) \\
\cmidrule(lr){2-5}
& ReWARD ($-\mathcal{L}_{\mathrm{dir}}$)
& +0.002 (0.327)
& -0.007 (0.970)
& +0.003 (0.241) \\

\bottomrule
\end{tabular}

\vspace{2pt}
\begin{minipage}{\textwidth}
\tiny
\textit{Positive and negative changes indicate higher and lower target-method
performance than the corresponding baseline. Paired one-sided $t$-tests are
conducted on matched seed-level means. Bold entries have a raw $p$-value below
$0.05$.}
\end{minipage}
\end{table*}

\clearpage

\section{Robustness to Natural Language Variations}
\label{app:instruction_variations}
Robust instruction following requires a model to remain invariant to linguistic
surface forms while preserving their domain-specific meanings. In multi-domain
level generation tasks, however, fixed instruction templates may introduce two forms of shortcut
learning: a domain name can act as a categorical identifier, and a condition
keyword can directly indicate the corresponding reward type. Performance on a
fixed template therefore does not necessarily demonstrate semantic grounding.
We examine these two factors separately. First, we test whether \method{} can
identify the target domain from a description of its mechanics without
observing its explicit name. Second, we test whether it can recognize the same
design objective when it is expressed using different but semantically related
terms.

\subsection{Semantic Grounding of Domain Identity}
\label{app:domain_prefix_variation}

An explicit domain name provides an unambiguous categorical signal but may
allow the model to identify the domain without understanding its mechanics.
We therefore compare explicit domain-name conditioning with descriptive domain
conditioning, which removes the categorical identifier and specifies the
domain only through its characteristic mechanics. For example, the former may
state ``Generate a Sokoban level with more boxes,'' whereas the latter may
state ``Generate a puzzle level where the player pushes objects to target
positions.''
This comparison probes whether the learned representation grounds domain
identity in functional semantics rather than merely associating each domain
with a proper-name token. Such grounding is important for natural user
instructions that omit canonical domain names and for adaptation to domains
specified only through behavioral or structural descriptions.

\begin{table}[!h]
\centering
\small
\caption{\textbf{Examples of domain-identity prefixes.}
We compare prefixes that identify the target domain using its explicit name or a description of its characteristic mechanics.}
\label{tab:instruction_prefix_examples}
\begin{tabular}{p{1.4cm}p{3.0cm}p{8.8cm}}
\toprule
Domain & Explicit Domain Prefix & Descriptive Domain Prefix \\
\midrule

Doom
& For a Doom map,
& Given a map (clear interconnected rooms of enemies and find pickups), \\

Pok\'{e}mon
& For a Pok\'{e}mon map,
& For a level (explore an open area, encounter creatures, gather items), \\

Sokoban
& In Sokoban,
& In a game (push objects onto targets within confined spaces), \\

Dungeon
& In Dungeon,
& In a game (navigate rooms, avoid enemies, collect treasures), \\

Zelda
& Within Zelda,
& Designing a level (traverse a room, fight creatures, unlock paths), \\
\bottomrule
\end{tabular}
\end{table}

\begin{figure}[!h]
    \centering
    \includegraphics[width=0.41\linewidth]
    {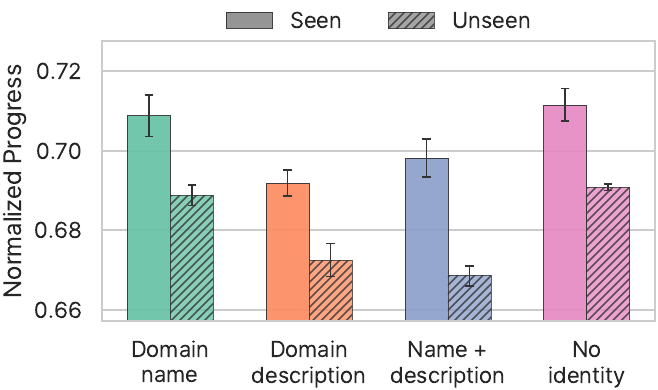}
    \caption{\textbf{Effect of domain-identity conditioning.}
    We compare explicit domain names, descriptions of domain mechanics, their combination, and instructions without an identity prefix in seen and unseen domains.}
    \label{fig:domain_identity_ablation}
\end{figure}

As shown in Figure~\ref{fig:domain_identity_ablation}, descriptive domain conditioning yields lower controllability than explicit domain-name conditioning in both seen and unseen domains.
By contrast, explicit domain names and instructions without a domain-identity prefix achieve relatively strong performance.
The latter result does not necessarily indicate domain-invariant understanding, as the model may infer the target domain from domain-specific condition terms appearing elsewhere in the instruction.
These findings suggest that the current policy relies more effectively on explicit identifiers or condition-level lexical cues than on descriptions of domain mechanics.
For RL policies to operate across a broader range of domains and natural instructions, future work should strengthen their ability to infer domain identity directly from functional or behavioral descriptions.

\newpage

\subsection{Lexical Robustness of Condition Grounding}
\label{app:condition_terminology_variation}

Even when the target domain is correctly identified, a model may associate a
design objective with a fixed keyword rather than its underlying semantics.
Such lexical shortcuts can produce strong performance on templated
instructions while failing when users express the same objective through
ordinary paraphrases.
We therefore replace canonical condition terms with semantically related
expressions. For example, collectable-related conditions may use ``items,''
``treasures,'' or ``pickups,'' whereas enemy-related conditions may use
``monsters,'' ``foes,'' or ``threats.'' A semantically grounded model should
map these expressions to a consistent reward type and condition interpretation.
This requirement is particularly challenging in multi-domain settings because
broad terms such as ``objects'' and ``items'' may refer to different structural
entities across domains.

\begin{table}[!h]
\centering
\small
\caption{\textbf{Examples of domain-specific condition terminology.}
We replace canonical condition terms with semantically related expressions to
evaluate robustness to lexical variation.}
\label{tab:condition_keyword_examples}
\begin{tabular}{p{2.2cm}p{4.2cm}p{6.8cm}}
\toprule
Design Objective & Canonical Term & Alternative Expressions \\
\midrule
Collectables
& collectables
& items, treasures, pickups, rewards, objects to collect \\

Enemies
& enemies
& monsters, foes, threats, hostile creatures, opponents \\

Paths
& path
& route, corridor, traversal distance, navigation path,
way through the level \\

Walls
& walls
& obstacles, barriers, blocked tiles, enclosed structures, solid tiles \\

Objects
& objects
& blocks, movable pieces, boxes, interactive elements,
target-related objects \\
\bottomrule
\end{tabular}
\end{table}

\begin{figure}[!h]
    \centering
    \includegraphics[width=0.41\linewidth]
    {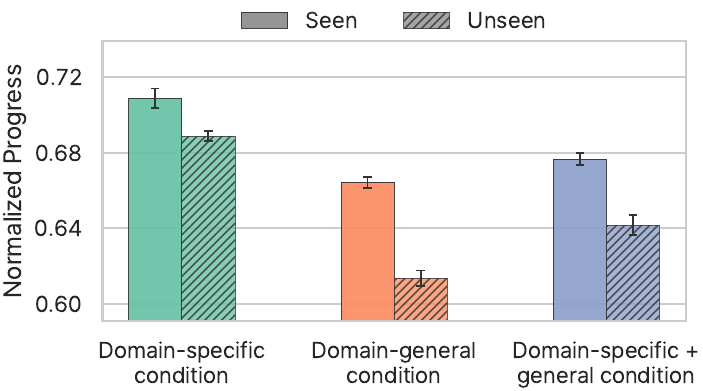}
    \caption{\textbf{Effect of lexical variation in condition expressions.} We compare domain-specific condition terms, domain-general alternatives, and their combination in seen and unseen domains.}
    \label{fig:domain_condition_ablation}
\end{figure}

Figure~\ref{fig:domain_condition_ablation} shows that \method{} generally
maintains controllability under semantically related condition terms. This
suggests that its instruction representation captures objective semantics
beyond exact keyword matching. Performance nevertheless decreases for broad
or domain-dependent expressions, indicating that lexical invariance remains
limited when a term admits multiple structural interpretations.
More specific terms such as ``enemies,'' ``walls,'' and ``boxes'' provide
clearer grounding than generic terms such as ``objects'' and ``items.'' The
model is therefore robust to ordinary paraphrasing but remains sensitive to
semantic ambiguity across domains. This distinction is important because
robustness to synonyms reflects lexical generalization, whereas resolving
ambiguous terms requires contextual reasoning about both the target domain and
its available level entities.

\clearpage
\section{Zero-shot Generation Results}
As shown in Table~\ref{tab:zeroshot_quantitative}, \method{} transfers useful reward knowledge to unseen domains even without target-domain reward annotations, although its effectiveness varies across domains and the target-domain improvements are not consistently significant. Compared with the few-shot results reported in the main experiments, zero-shot generation exhibits a larger gap between seen- and unseen-domain controllability. Few-shot supervision substantially reduces this gap while maintaining comparable source-domain performance, indicating that its main benefit is to ground predicted reward parameters in the target domain rather than simply improve policy learning. Cross-domain alignment provides a complementary representation prior in both settings, but cannot independently resolve domain-specific reward scales and structural realizations. These results demonstrate that source-domain knowledge provides a useful initialization, while limited target-domain annotations are important for reliable reward calibration and policy generalization.

\begin{table*}[!h]
\centering
\tiny
\setlength{\tabcolsep}{1.1pt}
\renewcommand{\arraystretch}{0.90}
\caption{\textbf{Zero-shot generalization to unseen domains.}
Each domain is treated as the unseen target in turn, with no target-domain reward annotations provided during training.
Unseen denotes performance on the target domain, while Seen denotes performance on the remaining four reward-labeled source domains.
Best results are shown in bold, and second-best results are underlined.}
\label{tab:zeroshot_quantitative}

\resizebox{\textwidth}{!}{
\begin{tabular}{l cc cc cc cc cc}
\toprule
 & \multicolumn{2}{c}{Doom}
 & \multicolumn{2}{c}{Pok\'emon}
 & \multicolumn{2}{c}{Sokoban}
 & \multicolumn{2}{c}{Dungeon}
 & \multicolumn{2}{c}{Zelda} \\
\cmidrule(lr){2-3}
\cmidrule(lr){4-5}
\cmidrule(lr){6-7}
\cmidrule(lr){8-9}
\cmidrule(lr){10-11}
 & Unseen & Seen
 & Unseen & Seen
 & Unseen & Seen
 & Unseen & Seen
 & Unseen & Seen \\
\midrule

IPCGRL \cite{baek2025ipcgrl}
& 0.681\std{0.010}
& 0.615\std{0.005}
& 0.567\std{0.008}
& 0.654\std{0.011}
& 0.658\std{0.009}
& 0.649\std{0.004}
& 0.458\std{0.009}
& 0.677\std{0.004}
& \best{0.561\std{0.010}}
& 0.664\std{0.002} \\

MIPCGRL \cite{kim2026multi}
& 0.714\std{0.017}
& 0.611\std{0.007}
& \best{0.576\std{0.010}}
& 0.662\std{0.004}
& 0.597\std{0.013}
& 0.632\std{0.003}
& \secondbest{0.477\std{0.017}}
& 0.659\std{0.004}
& \secondbest{0.556\std{0.013}}
& 0.661\std{0.014} \\

VIPCGRL \cite{baek2025human}
& 0.715\std{0.035}
& 0.657\std{0.005}
& 0.488\std{0.036}
& 0.664\std{0.032}
& 0.627\std{0.042}
& 0.688\std{0.004}
& \best{0.534\std{0.013}}
& 0.707\std{0.010}
& 0.470\std{0.029}
& 0.703\std{0.002} \\

\textbf{\method{} ($-\mathcal{L}_{\mathrm{dir}}$)}
& \best{0.739\std{0.006}}
& \best{0.690\sigmark{*}\std{0.027}}
& \secondbest{0.575\sigmark{**}\std{0.008}}
& \secondbest{0.707\sigmark{*}\std{0.004}}
& \best{0.706\sigmark{**}\std{0.018}}
& \best{0.717\sigmark{**}\std{0.011}}
& 0.398\std{0.010}
& \secondbest{0.728\sigmark{*}\std{0.011}}
& 0.525\sigmark{**}\std{0.014}
& \secondbest{0.735\sigmark{**}\std{0.014}} \\

\textbf{\method{}}
& \secondbest{0.738\std{0.013}}
& \secondbest{0.682\sigmark{*}\std{0.025}}
& 0.568\sigmark{**}\std{0.013}
& \best{0.709\sigmark{*}\std{0.003}}
& \secondbest{0.700\sigmark{**}\std{0.018}}
& \secondbest{0.714\sigmark{**}\std{0.012}}
& 0.410\std{0.007}
& \best{0.756\sigmark{**}\std{0.009}}
& 0.531\sigmark{*}\std{0.008}
& \best{0.738\sigmark{**}\std{0.011}} \\

\bottomrule
\end{tabular}
}

\vspace{1pt}
\begin{minipage}{\textwidth}
\tiny\raggedleft
\textit{Significant improvements over VIPCGRL are determined using paired one-sided
$t$-tests:
\raisebox{-0.35ex}{\textsuperscript{*}}$p<0.05$,
\raisebox{-0.35ex}{\textsuperscript{**}}$p<0.01$, and
\raisebox{-0.35ex}{\textsuperscript{***}}$p<0.001$.}
\par
\end{minipage}
\end{table*}

\subsection{Statistical Analysis}
Table~\ref{tab:zeroshot_significance} shows that \method{} generally improves seen-domain performance, particularly over IPCGRL and MIPCGRL.
Unseen-domain effects are more variable: significant gains appear for selected domains and baselines, whereas Dungeon shows consistently negative mean differences.
Because the tests are one-sided toward improvement, these negative differences do not establish statistically significant performance degradation.
Overall, the results indicate that source-only reward transfer remains sensitive to domain-specific differences.

\begin{table*}[!h]
\centering
\tiny
\setlength{\tabcolsep}{1.3pt}
\renewcommand{\arraystretch}{1.00}
\caption{\textbf{Performance differences and statistical comparisons for zero-shot generation.}
Each entry reports the mean performance change followed by the corresponding
$p$-value. Significant comparisons are shown in bold.}
\label{tab:zeroshot_significance}

\resizebox{\textwidth}{!}{
\begin{tabular}{ll cc cc cc cc cc}
\toprule
& & \multicolumn{2}{c}{Doom}
& \multicolumn{2}{c}{Pok\'emon}
& \multicolumn{2}{c}{Sokoban}
& \multicolumn{2}{c}{Dungeon}
& \multicolumn{2}{c}{Zelda} \\
\cmidrule(lr){3-4}
\cmidrule(lr){5-6}
\cmidrule(lr){7-8}
\cmidrule(lr){9-10}
\cmidrule(lr){11-12}

Target method & Baseline
& Seen & Unseen
& Seen & Unseen
& Seen & Unseen
& Seen & Unseen
& Seen & Unseen \\
\midrule

\textbf{\method{}}
& IPCGRL
& \textbf{+0.068 (0.002)}
& \textbf{+0.056 ($<$.001)}
& \textbf{+0.055 ($<$.001)}
& +0.001 (0.397)
& \textbf{+0.065 ($<$.001)}
& \textbf{+0.041 ($<$.001)}
& \textbf{+0.079 ($<$.001)}
& -0.048 (0.999)
& \textbf{+0.074 ($<$.001)}
& -0.029 (0.995) \\

\cmidrule(lr){2-12}

& MIPCGRL
& \textbf{+0.072 (0.006)}
& \textbf{+0.024 (0.041)}
& \textbf{+0.047 ($<$.001)}
& -0.008 (0.742)
& \textbf{+0.081 ($<$.001)}
& \textbf{+0.103 ($<$.001)}
& \textbf{+0.097 ($<$.001)}
& -0.067 (0.999)
& \textbf{+0.078 ($<$.001)}
& -0.025 (0.972) \\

\cmidrule(lr){2-12}

& VIPCGRL
& \textbf{+0.025 (0.045)}
& +0.022 (0.129)
& \textbf{+0.045 (0.020)}
& \textbf{+0.080 (0.009)}
& \textbf{+0.026 (0.004)}
& \textbf{+0.073 (0.005)}
& \textbf{+0.049 (0.002)}
& -0.124 (1.000)
& \textbf{+0.035 (0.001)}
& \textbf{+0.062 (0.015)} \\

\midrule

\textbf{\method{}} ($-\mathcal{L}_{\mathrm{dir}}$)
& IPCGRL
& \textbf{+0.075 (0.002)}
& \textbf{+0.058 ($<$.001)}
& \textbf{+0.054 ($<$.001)}
& +0.008 (0.186)
& \textbf{+0.068 ($<$.001)}
& \textbf{+0.047 (0.004)}
& \textbf{+0.051 (0.001)}
& -0.060 (1.000)
& \textbf{+0.071 ($<$.001)}
& -0.036 (0.993) \\

\cmidrule(lr){2-12}

& MIPCGRL
& \textbf{+0.079 (0.002)}
& \textbf{+0.025 (0.016)}
& \textbf{+0.045 ($<$.001)}
& -0.001 (0.599)
& \textbf{+0.085 ($<$.001)}
& \textbf{+0.109 ($<$.001)}
& \textbf{+0.069 ($<$.001)}
& -0.079 (0.999)
& \textbf{+0.075 ($<$.001)}
& -0.031 (0.989) \\

\cmidrule(lr){2-12}

& VIPCGRL
& \textbf{+0.033 (0.037)}
& +0.024 (0.135)
& \textbf{+0.043 (0.034)}
& \textbf{+0.086 (0.004)}
& \textbf{+0.029 (0.003)}
& \textbf{+0.079 (0.005)}
& \textbf{+0.020 (0.024)}
& -0.135 (1.000)
& \textbf{+0.032 (0.005)}
& \textbf{+0.055 (0.006)} \\

\bottomrule
\end{tabular}
}

\vspace{1pt}
\begin{minipage}{\textwidth}
\tiny
Positive and negative changes indicate higher and lower target-method
performance than the corresponding baseline.
Paired one-sided $t$-tests are conducted over five matched seeds.
Bold entries have a $p$-value below 0.05.
\end{minipage}
\end{table*}

\newpage

\subsection{Comprehensive Evaluation of Generation Quality}

\subsubsection{Metrics}
\label{app:zeroshot_comprehensive_metric}
We evaluate generation performance in terms of controllability, local pattern
similarity, global semantic similarity, and structural diversity. We use the same evaluation metrics defined in
Section~\ref{app:fewshot_comprehensive_metric}:

\begin{itemize}
    \setlength{\itemsep}{2pt}

    \item \textbf{Progress ($\uparrow$)} evaluates how accurately the generated
    level satisfies the target condition.

    \item \textbf{TPKL-Div ($\downarrow$)} compares local tile-pattern
    distributions between generated and reference levels.

    \item \textbf{ViTScore ($\uparrow$)} evaluates their global visual-semantic
    similarity using pretrained visual representations.

    \item \textbf{Diversity ($\uparrow$)} measures structural variation among
    levels generated from the same instruction.
\end{itemize}

\subsubsection{Results}

As shown in Table~\ref{tab:zeroshot_multimetric}, \method{} attains the highest
Progress across all evaluation splits and produces the closest local pattern
distributions on unseen domains. However, its unseen-domain controllability
advantage is modest compared with its clearer gains on seen domains,
indicating that source-domain reward knowledge remains difficult to calibrate
without target-domain annotations. VIPCGRL achieves higher ViTScore and
Diversity, suggesting that \method{} prioritizes condition satisfaction and
local structural regularity over global semantic similarity and output
variation. The small difference between \method{} and its alignment ablation
further indicates that directional alignment alone provides limited zero-shot
adaptation. Future work could incorporate self-supervised target-domain
calibration and diversity-aware objectives to improve global structure and
variation without weakening controllability.

\begin{table*}[!h]
\centering
\footnotesize
\caption{\textbf{Zero-shot generation performance across evaluation metrics.}
We report results for unseen target domains, seen source domains, and their
aggregate when no target-domain reward annotations are provided.
Arrows indicate whether higher or lower values are preferred.}
\label{tab:zeroshot_multimetric}

\begin{tabular}{@{}llcccc@{}}
\toprule
Split & Method
& Progress$\uparrow$
& TPKL-Div$\downarrow$
& ViTScore$\uparrow$
& Diversity$\uparrow$ \\
\midrule

\multirow{5}{*}{Unseen}
& IPCGRL \cite{baek2025ipcgrl}
& 0.584\std{0.004} & 0.862\std{0.011}
& 0.606\std{0.005} & 0.441\std{0.012} \\
& MIPCGRL \cite{kim2026multi}
& 0.587\std{0.006} & 0.876\std{0.009}
& 0.597\std{0.004} & 0.449\std{0.019} \\
& VIPCGRL \cite{baek2025human}
& 0.566\std{0.008} & 0.921\std{0.012}
& 0.615\std{0.003} & 0.528\std{0.013} \\
\cmidrule(lr){2-6}
& \method{} ($-\mathcal{L}_{\mathrm{dir}}$)
& 0.586\std{0.004} & 0.836\std{0.005}
& 0.610\std{0.004} & 0.431\std{0.015} \\
& \method{}
& 0.588\std{0.008} & 0.834\std{0.005}
& 0.612\std{0.001} & 0.427\std{0.008} \\

\midrule

\multirow{5}{*}{Seen}
& IPCGRL \cite{baek2025ipcgrl}
& 0.652\std{0.003} & 0.865\std{0.010}
& 0.610\std{0.003} & 0.442\std{0.011} \\
& MIPCGRL \cite{kim2026multi}
& 0.645\std{0.004} & 0.876\std{0.008}
& 0.604\std{0.002} & 0.450\std{0.017} \\
& VIPCGRL \cite{baek2025human}
& 0.685\std{0.006} & 0.917\std{0.006}
& 0.631\std{0.000} & 0.510\std{0.006} \\
\cmidrule(lr){2-6}
& \method{} ($-\mathcal{L}_{\mathrm{dir}}$)
& 0.716\std{0.005} & 0.874\std{0.005}
& 0.616\std{0.005} & 0.468\std{0.013} \\
& \method{}
& 0.720\std{0.005} & 0.874\std{0.003}
& 0.617\std{0.002} & 0.469\std{0.004} \\

\midrule

\multirow{5}{*}{Aggregate}
& IPCGRL \cite{baek2025ipcgrl}
& 0.638\std{0.003} & 0.864\std{0.010}
& 0.609\std{0.004} & 0.442\std{0.011} \\
& MIPCGRL \cite{kim2026multi}
& 0.633\std{0.003} & 0.876\std{0.009}
& 0.603\std{0.002} & 0.450\std{0.017} \\
& VIPCGRL \cite{baek2025human}
& 0.662\std{0.006} & 0.918\std{0.007}
& 0.628\std{0.001} & 0.514\std{0.007} \\
\cmidrule(lr){2-6}
& \method{} ($-\mathcal{L}_{\mathrm{dir}}$)
& 0.690\std{0.004} & 0.866\std{0.005}
& 0.615\std{0.005} & 0.461\std{0.013} \\
& \method{}
& 0.694\std{0.004} & 0.866\std{0.003}
& 0.616\std{0.001} & 0.461\std{0.004} \\

\bottomrule
\end{tabular}
\end{table*}

\clearpage
\section{Qualitative Results}

\subsection{Region Partitioning Task}
\begin{table*}[!h]
\centering
\vspace{-0.2cm}
\caption{\textbf{Domain-specific grounding of shared region semantics.}
The shared descriptors \texttt{few}, \texttt{several}, and \texttt{many}
correspond to different target region counts across domains.
\method{} grounds these descriptors according to each domain-specific scale,
producing region counts closer to their targets than the baseline.
\textit{Target} and \textit{Result} denote the desired and achieved numbers
of regions, respectively.}
\label{tab:domain_specific_region_transition}
\scriptsize
\setlength{\tabcolsep}{2pt}
\renewcommand{\arraystretch}{1.0}

\begin{tabular}{@{}
>{\centering\arraybackslash}m{.075\textwidth}
>{\raggedright\arraybackslash\sloppy}m{.285\textwidth}
>{\raggedright\arraybackslash\sloppy}m{.285\textwidth}
>{\raggedright\arraybackslash\sloppy}m{.285\textwidth}
@{}}
\toprule
Instruction
& \instcell{In \textit{Doom}, 
  \texttt{\{few\textbar{}\allowbreak{}several\textbar{}\allowbreak{}many\}}
  separate passable regions split the map.}
& \instcell{In \textit{Dungeon}, the map contains
  \texttt{\{few\textbar{}\allowbreak{}several\textbar{}\allowbreak{}many\}}
  separate passable regions split the map.}
& \instcell{In \textit{Pok\'emon}, the map contains
  \texttt{\{few\textbar{}\allowbreak{}several\textbar{}\allowbreak{}many\}}
  separate passable regions split the map.}
\\
\midrule

VIPCGRL
&
\parbox[t]{\linewidth}{
  \centering
  \makebox[\linewidth][s]{
    \begin{minipage}[t]{.32\linewidth}
      \centering
      \includegraphics[width=\linewidth]
      {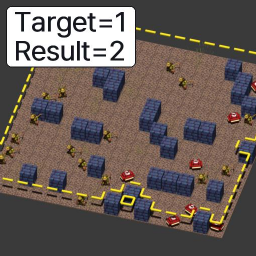}
    \end{minipage}
    \hfill
    \begin{minipage}[t]{.32\linewidth}
      \centering
      \includegraphics[width=\linewidth]
      {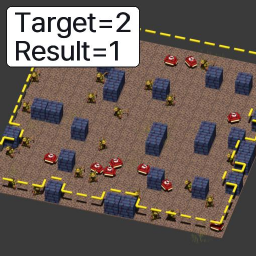}
    \end{minipage}
    \hfill
    \begin{minipage}[t]{.32\linewidth}
      \centering
      \includegraphics[width=\linewidth]
      {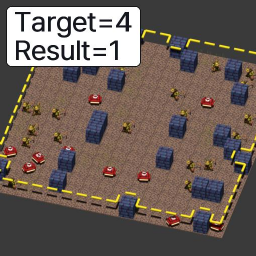}
    \end{minipage}
  }
}
&
\parbox[t]{\linewidth}{
  \centering
  \makebox[\linewidth][s]{
    \begin{minipage}[t]{.32\linewidth}
      \centering
      \includegraphics[width=\linewidth]
      {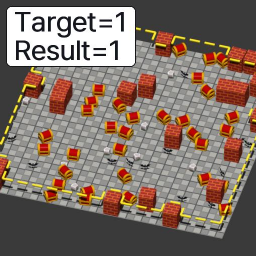}
    \end{minipage}
    \hfill
    \begin{minipage}[t]{.32\linewidth}
      \centering
      \includegraphics[width=\linewidth]
      {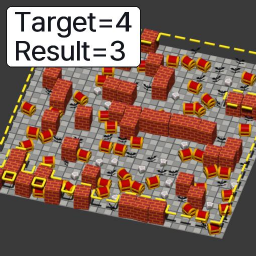}
    \end{minipage}
    \hfill
    \begin{minipage}[t]{.32\linewidth}
      \centering
      \includegraphics[width=\linewidth]
      {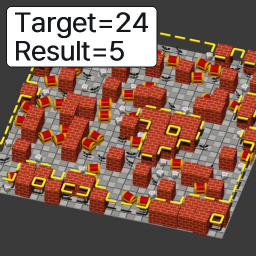}
    \end{minipage}
  }
}
&
\parbox[t]{\linewidth}{
  \centering
  \makebox[\linewidth][s]{
    \begin{minipage}[t]{.32\linewidth}
      \centering
      \includegraphics[width=\linewidth]
      {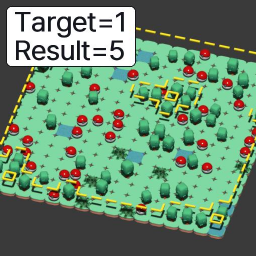}
    \end{minipage}
    \hfill
    \begin{minipage}[t]{.32\linewidth}
      \centering
      \includegraphics[width=\linewidth]
      {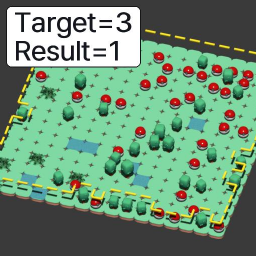}
    \end{minipage}
    \hfill
    \begin{minipage}[t]{.32\linewidth}
      \centering
      \includegraphics[width=\linewidth]
      {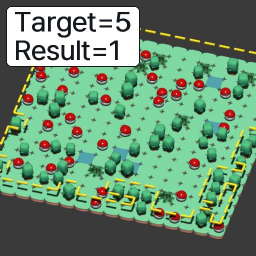}
    \end{minipage}
  }
}
\\

\method{}
&
\parbox[t]{\linewidth}{
  \centering
  \makebox[\linewidth][s]{
    \begin{minipage}[t]{.32\linewidth}
      \centering
      \includegraphics[width=\linewidth]
      {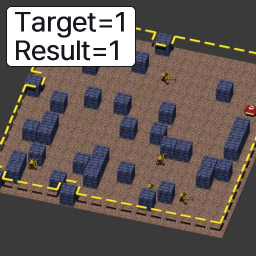}
    \end{minipage}
    \hfill
    \begin{minipage}[t]{.32\linewidth}
      \centering
      \includegraphics[width=\linewidth]
      {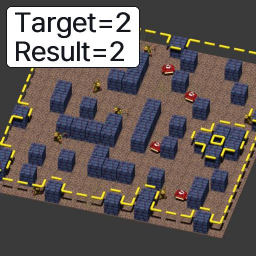}
    \end{minipage}
    \hfill
    \begin{minipage}[t]{.32\linewidth}
      \centering
      \includegraphics[width=\linewidth]
      {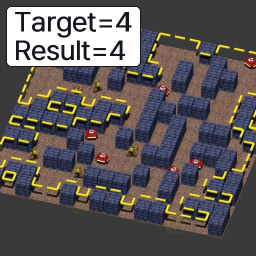}
    \end{minipage}
  }
}
&
\parbox[t]{\linewidth}{
  \centering
  \makebox[\linewidth][s]{
    \begin{minipage}[t]{.32\linewidth}
      \centering
      \includegraphics[width=\linewidth]
      {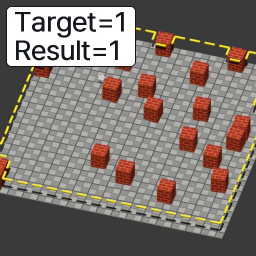}
    \end{minipage}
    \hfill
    \begin{minipage}[t]{.32\linewidth}
      \centering
      \includegraphics[width=\linewidth]
      {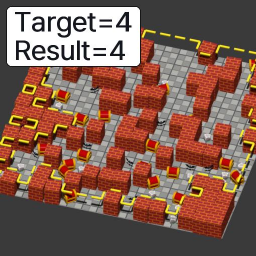}
    \end{minipage}
    \hfill
    \begin{minipage}[t]{.32\linewidth}
      \centering
      \includegraphics[width=\linewidth]
      {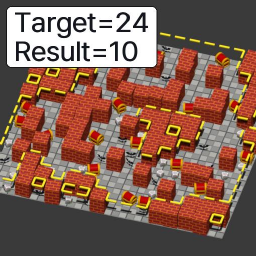}
    \end{minipage}
  }
}
&
\parbox[t]{\linewidth}{
  \centering
  \makebox[\linewidth][s]{
    \begin{minipage}[t]{.32\linewidth}
      \centering
      \includegraphics[width=\linewidth]
      {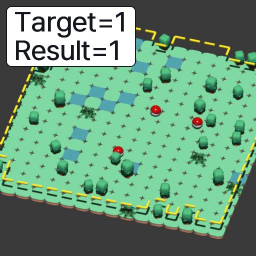}
    \end{minipage}
    \hfill
    \begin{minipage}[t]{.32\linewidth}
      \centering
      \includegraphics[width=\linewidth]
      {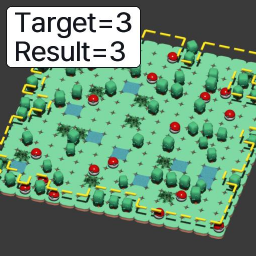}
    \end{minipage}
    \hfill
    \begin{minipage}[t]{.32\linewidth}
      \centering
      \includegraphics[width=\linewidth]
      {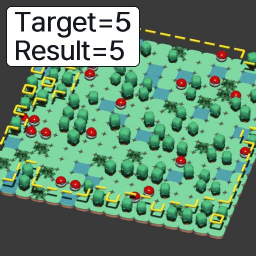}
    \end{minipage}
  }
}
\\

\bottomrule
\end{tabular}
\end{table*}

\vspace{-0.2cm}

\subsection{Path-Length Control Task}

\begin{table*}[!h]
\centering
\vspace{-0.2cm}
\caption{\textbf{Domain-specific grounding of shared path semantics.}
The shared descriptors \texttt{minimal}, \texttt{traversable}, and \texttt{lengthy} correspond to different target path lengths across domains. \method{} grounds these descriptors according to each domain-specific scale, producing path lengths closer to their targets than the baseline. \textit{Target} and \textit{Result} denote the desired and achieved path lengths, respectively.}
\label{tab:domain_specific_path_transition}
\scriptsize
\setlength{\tabcolsep}{2pt}
\renewcommand{\arraystretch}{1.0}
\begin{tabular}{@{}
>{\centering\arraybackslash}m{.075\textwidth}
>{\raggedright\arraybackslash\sloppy}m{.285\textwidth}
>{\raggedright\arraybackslash\sloppy}m{.285\textwidth}
>{\raggedright\arraybackslash\sloppy}m{.285\textwidth}
@{}}
\toprule
Instruction
& \instcell{In \textit{Doom}, the
  \texttt{\{minimal\textbar{}\allowbreak{}traversable\textbar{}\allowbreak{}lengthy\}}
  path stretches through the map.}
& \instcell{In \textit{Dungeon}, the
  \texttt{\{minimal\textbar{}\allowbreak{}traversable\textbar{}\allowbreak{}lengthy\}}
  path stretches through the map.}
& \instcell{In \textit{Pok\'emon}, the
  \texttt{\{minimal\textbar{}\allowbreak{}traversable\textbar{}\allowbreak{}lengthy\}}
  path stretches through the map.}
\\
\midrule
VIPCGRL & \parbox[t]{\linewidth}{\centering \makebox[\linewidth][s]{\begin{minipage}[t]{.32\linewidth}\centering \includegraphics[width=\linewidth]{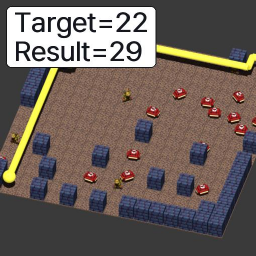}\end{minipage}\hfill\begin{minipage}[t]{.32\linewidth}\centering \includegraphics[width=\linewidth]{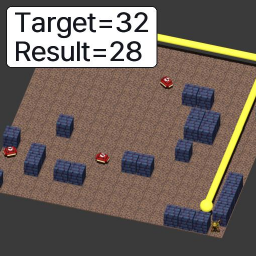}\end{minipage}\hfill\begin{minipage}[t]{.32\linewidth}\centering \includegraphics[width=\linewidth]{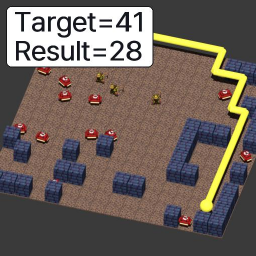}\end{minipage}}} & \parbox[t]{\linewidth}{\centering \makebox[\linewidth][s]{\begin{minipage}[t]{.32\linewidth}\centering \includegraphics[width=\linewidth]{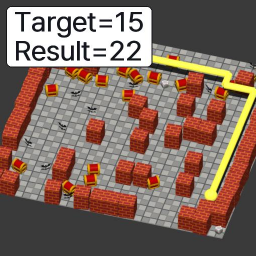}\end{minipage}\hfill\begin{minipage}[t]{.32\linewidth}\centering \includegraphics[width=\linewidth]{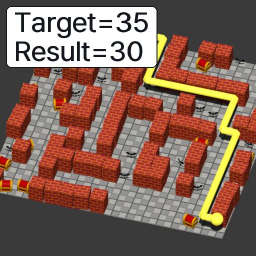}\end{minipage}\hfill\begin{minipage}[t]{.32\linewidth}\centering \includegraphics[width=\linewidth]{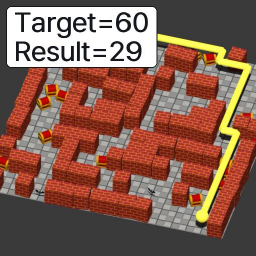}\end{minipage}}} & \parbox[t]{\linewidth}{\centering \makebox[\linewidth][s]{\begin{minipage}[t]{.32\linewidth}\centering \includegraphics[width=\linewidth]{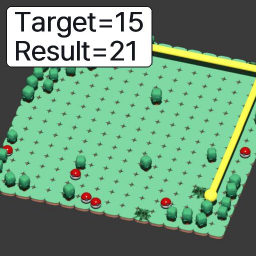}\end{minipage}\hfill\begin{minipage}[t]{.32\linewidth}\centering \includegraphics[width=\linewidth]{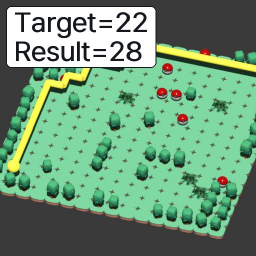}\end{minipage}\hfill\begin{minipage}[t]{.32\linewidth}\centering \includegraphics[width=\linewidth]{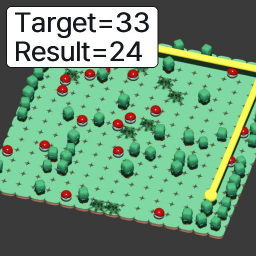}\end{minipage}}} \\
\method{} & \parbox[t]{\linewidth}{\centering \makebox[\linewidth][s]{\begin{minipage}[t]{.32\linewidth}\centering \includegraphics[width=\linewidth]{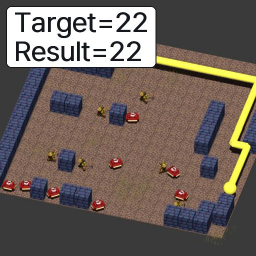}\end{minipage}\hfill\begin{minipage}[t]{.32\linewidth}\centering \includegraphics[width=\linewidth]{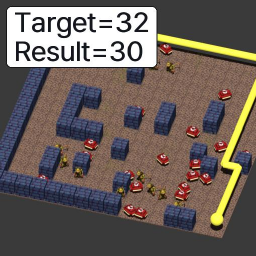}\end{minipage}\hfill\begin{minipage}[t]{.32\linewidth}\centering \includegraphics[width=\linewidth]{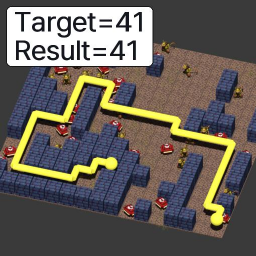}\end{minipage}}} & \parbox[t]{\linewidth}{\centering \makebox[\linewidth][s]{\begin{minipage}[t]{.32\linewidth}\centering \includegraphics[width=\linewidth]{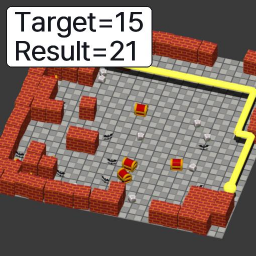}\end{minipage}\hfill\begin{minipage}[t]{.32\linewidth}\centering \includegraphics[width=\linewidth]{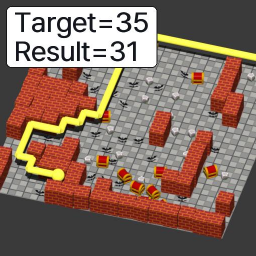}\end{minipage}\hfill\begin{minipage}[t]{.32\linewidth}\centering \includegraphics[width=\linewidth]{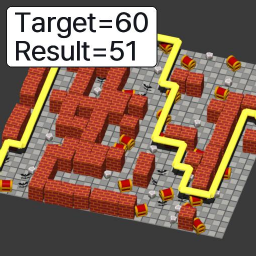}\end{minipage}}} & \parbox[t]{\linewidth}{\centering \makebox[\linewidth][s]{\begin{minipage}[t]{.32\linewidth}\centering \includegraphics[width=\linewidth]{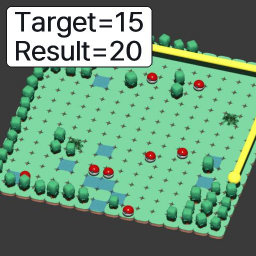}\end{minipage}\hfill\begin{minipage}[t]{.32\linewidth}\centering \includegraphics[width=\linewidth]{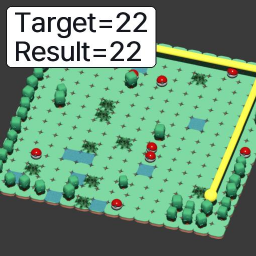}\end{minipage}\hfill\begin{minipage}[t]{.32\linewidth}\centering \includegraphics[width=\linewidth]{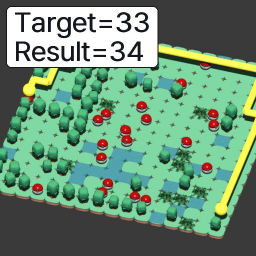}\end{minipage}}} \\
\bottomrule
\end{tabular}
\end{table*}

\subsection{Interactable Object Placement Task}
\begin{table*}[!h]
\centering
\vspace{-0.2cm}
\caption{\textbf{Domain-specific grounding of shared interactive-object semantics.}
The shared descriptors \texttt{few}, \texttt{several}, and \texttt{many}
correspond to different target numbers of interactive objects across domains.
\method{} grounds these descriptors according to each domain-specific scale,
producing object counts closer to their targets than the baseline.
\textit{Target} and \textit{Result} denote the desired and achieved numbers
of interactive objects, respectively.}
\label{tab:domain_specific_interactable_transition}
\scriptsize
\setlength{\tabcolsep}{2pt}
\renewcommand{\arraystretch}{1.0}

\begin{tabular}{@{}
>{\centering\arraybackslash}m{.075\textwidth}
>{\raggedright\arraybackslash\sloppy}m{.285\textwidth}
>{\raggedright\arraybackslash\sloppy}m{.285\textwidth}
>{\raggedright\arraybackslash\sloppy}m{.285\textwidth}
@{}}
\toprule
Instruction
& \instcell{In \textit{Sokoban}, \textit{boxes} are \
  \texttt{\{few\textbar{}\allowbreak{}several\textbar{}\allowbreak{}many\}}.}
& \instcell{In \textit{Zelda}, \textit{barrels} are \
  \texttt{\{few\textbar{}\allowbreak{}several\textbar{}\allowbreak{}many\}}.}
& \instcell{In \textit{Doom}, \textit{doors} are \
  \texttt{\{few\textbar{}\allowbreak{}several\textbar{}\allowbreak{}many\}}.}
\\
\midrule

VIPCGRL
&
\parbox[t]{\linewidth}{
  \centering
  \makebox[\linewidth][s]{
    \begin{minipage}[t]{.32\linewidth}
      \centering
      \includegraphics[width=\linewidth]
      {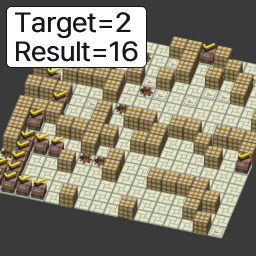}
    \end{minipage}
    \hfill
    \begin{minipage}[t]{.32\linewidth}
      \centering
      \includegraphics[width=\linewidth]
      {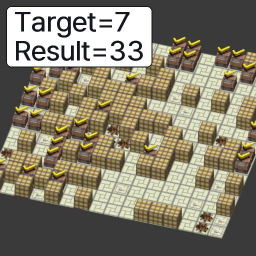}
    \end{minipage}
    \hfill
    \begin{minipage}[t]{.32\linewidth}
      \centering
      \includegraphics[width=\linewidth]
      {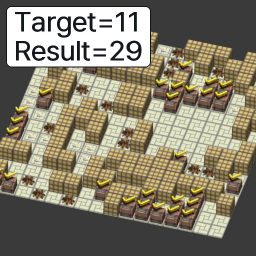}
    \end{minipage}
  }
}
&
\parbox[t]{\linewidth}{
  \centering
  \makebox[\linewidth][s]{
    \begin{minipage}[t]{.32\linewidth}
      \centering
      \includegraphics[width=\linewidth]
      {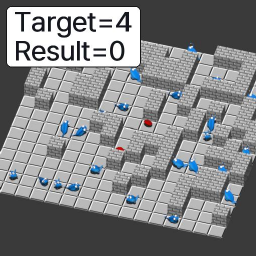}
    \end{minipage}
    \hfill
    \begin{minipage}[t]{.32\linewidth}
      \centering
      \includegraphics[width=\linewidth]
      {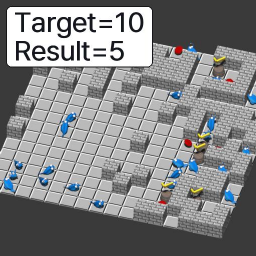}
    \end{minipage}
    \hfill
    \begin{minipage}[t]{.32\linewidth}
      \centering
      \includegraphics[width=\linewidth]
      {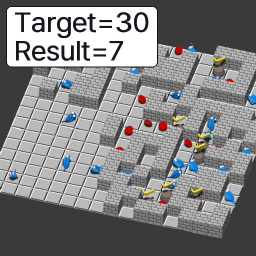}
    \end{minipage}
  }
}
&
\parbox[t]{\linewidth}{
  \centering
  \makebox[\linewidth][s]{
    \begin{minipage}[t]{.32\linewidth}
      \centering
      \includegraphics[width=\linewidth]
      {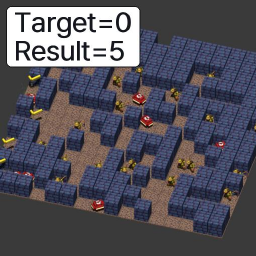}
    \end{minipage}
    \hfill
    \begin{minipage}[t]{.32\linewidth}
      \centering
      \includegraphics[width=\linewidth]
      {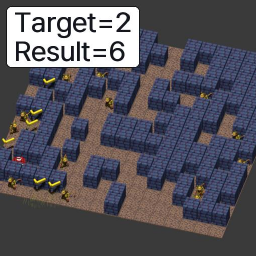}
    \end{minipage}
    \hfill
    \begin{minipage}[t]{.32\linewidth}
      \centering
      \includegraphics[width=\linewidth]
      {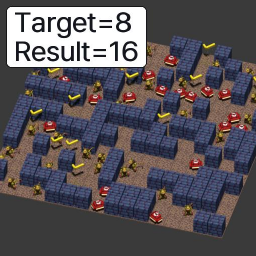}
    \end{minipage}
  }
}
\\

\method{}
&
\parbox[t]{\linewidth}{
  \centering
  \makebox[\linewidth][s]{
    \begin{minipage}[t]{.32\linewidth}
      \centering
      \includegraphics[width=\linewidth]
      {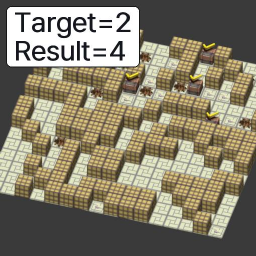}
    \end{minipage}
    \hfill
    \begin{minipage}[t]{.32\linewidth}
      \centering
      \includegraphics[width=\linewidth]
      {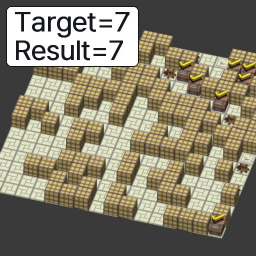}
    \end{minipage}
    \hfill
    \begin{minipage}[t]{.32\linewidth}
      \centering
      \includegraphics[width=\linewidth]
      {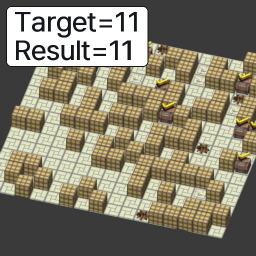}
    \end{minipage}
  }
}
&
\parbox[t]{\linewidth}{
  \centering
  \makebox[\linewidth][s]{
    \begin{minipage}[t]{.32\linewidth}
      \centering
      \includegraphics[width=\linewidth]
      {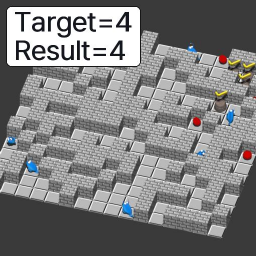}
    \end{minipage}
    \hfill
    \begin{minipage}[t]{.32\linewidth}
      \centering
      \includegraphics[width=\linewidth]
      {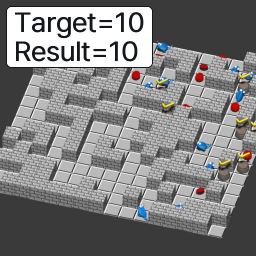}
    \end{minipage}
    \hfill
    \begin{minipage}[t]{.32\linewidth}
      \centering
      \includegraphics[width=\linewidth]
      {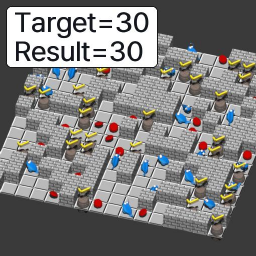}
    \end{minipage}
  }
}
&
\parbox[t]{\linewidth}{
  \centering
  \makebox[\linewidth][s]{
    \begin{minipage}[t]{.32\linewidth}
      \centering
      \includegraphics[width=\linewidth]
      {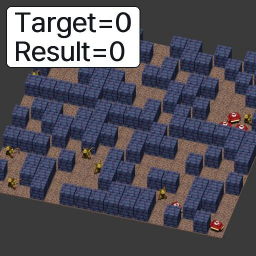}
    \end{minipage}
    \hfill
    \begin{minipage}[t]{.32\linewidth}
      \centering
      \includegraphics[width=\linewidth]
      {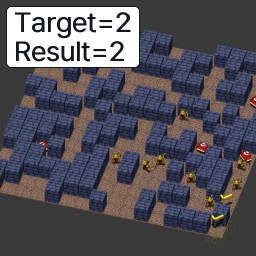}
    \end{minipage}
    \hfill
    \begin{minipage}[t]{.32\linewidth}
      \centering
      \includegraphics[width=\linewidth]
      {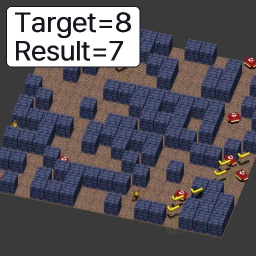}
    \end{minipage}
  }
}
\\

\bottomrule
\end{tabular}
\end{table*}

\clearpage

\subsection{Hazard Object Placement Task}
\begin{table*}[!h]
\centering
\caption{\textbf{Domain-specific grounding of shared hazard semantics.}
The shared descriptors \texttt{few}, \texttt{moderate}, and \texttt{many}
correspond to different target numbers of hazards across domains.
\method{} grounds these descriptors according to each domain-specific scale,
producing hazard counts closer to their targets than the baseline.
\textit{Target} and \textit{Result} denote the desired and achieved numbers
of hazards, respectively.}
\label{tab:domain_specific_hazard_transition}
\scriptsize
\setlength{\tabcolsep}{2pt}
\renewcommand{\arraystretch}{1.0}

\begin{tabular}{@{}
>{\centering\arraybackslash}m{.075\textwidth}
>{\raggedright\arraybackslash\sloppy}m{.285\textwidth}
>{\raggedright\arraybackslash\sloppy}m{.285\textwidth}
>{\raggedright\arraybackslash\sloppy}m{.285\textwidth}
@{}}
\toprule
Instruction
& \instcell{In \textit{Pok\'emon}, \textit{grasses} are
  \texttt{\{sparse\textbar{}\allowbreak{}moderate\textbar{}\allowbreak{}numerous\}}.}
& \instcell{In \textit{Doom}, \textit{demons} are 
  \texttt{\{few\textbar{}\allowbreak{}moderate\textbar{}\allowbreak{}many\}}.}
& \instcell{In \textit{Zelda}, \textit{monsters} are
  \texttt{\{few\textbar{}\allowbreak{}moderate\textbar{}\allowbreak{}many\}}.}
\\
\midrule

VIPCGRL
&
\parbox[t]{\linewidth}{
  \centering
  \makebox[\linewidth][s]{
    \begin{minipage}[t]{.32\linewidth}
      \centering
      \includegraphics[width=\linewidth]
      {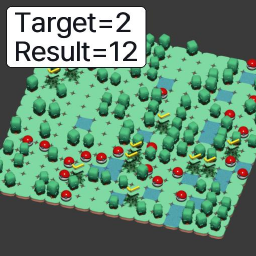}
    \end{minipage}
    \hfill
    \begin{minipage}[t]{.32\linewidth}
      \centering
      \includegraphics[width=\linewidth]
      {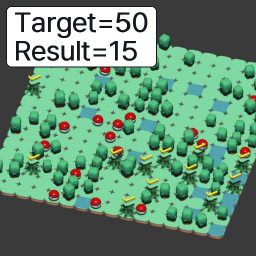}
    \end{minipage}
    \hfill
    \begin{minipage}[t]{.32\linewidth}
      \centering
      \includegraphics[width=\linewidth]
      {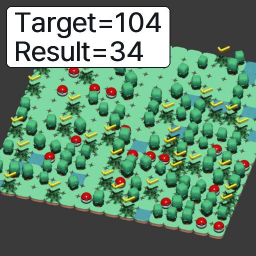}
    \end{minipage}
  }
}
&
\parbox[t]{\linewidth}{
  \centering
  \makebox[\linewidth][s]{
    \begin{minipage}[t]{.32\linewidth}
      \centering
      \includegraphics[width=\linewidth]
      {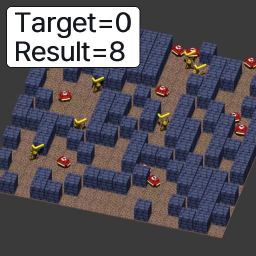}
    \end{minipage}
    \hfill
    \begin{minipage}[t]{.32\linewidth}
      \centering
      \includegraphics[width=\linewidth]
      {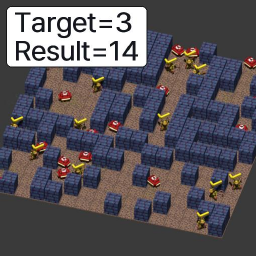}
    \end{minipage}
    \hfill
    \begin{minipage}[t]{.32\linewidth}
      \centering
      \includegraphics[width=\linewidth]
      {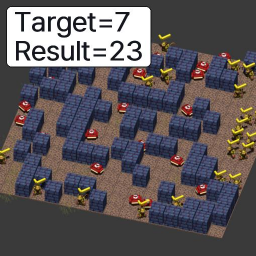}
    \end{minipage}
  }
}
&
\parbox[t]{\linewidth}{
  \centering
  \makebox[\linewidth][s]{
    \begin{minipage}[t]{.32\linewidth}
      \centering
      \includegraphics[width=\linewidth]
      {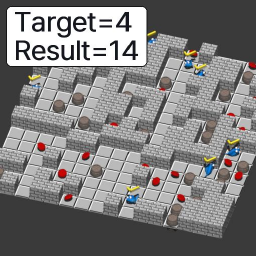}
    \end{minipage}
    \hfill
    \begin{minipage}[t]{.32\linewidth}
      \centering
      \includegraphics[width=\linewidth]
      {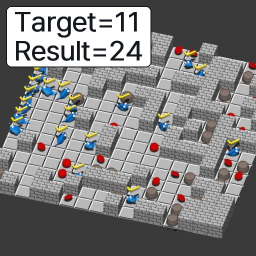}
    \end{minipage}
    \hfill
    \begin{minipage}[t]{.32\linewidth}
      \centering
      \includegraphics[width=\linewidth]
      {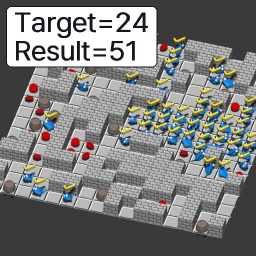}
    \end{minipage}
  }
}
\\

\method{}
&
\parbox[t]{\linewidth}{
  \centering
  \makebox[\linewidth][s]{
    \begin{minipage}[t]{.32\linewidth}
      \centering
      \includegraphics[width=\linewidth]
      {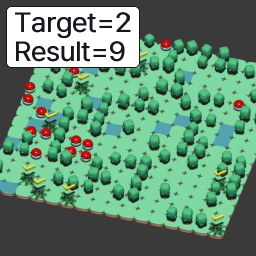}
    \end{minipage}
    \hfill
    \begin{minipage}[t]{.32\linewidth}
      \centering
      \includegraphics[width=\linewidth]
      {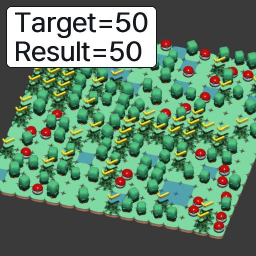}
    \end{minipage}
    \hfill
    \begin{minipage}[t]{.32\linewidth}
      \centering
      \includegraphics[width=\linewidth]
      {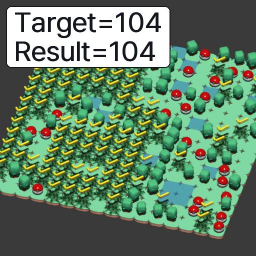}
    \end{minipage}
  }
}
&
\parbox[t]{\linewidth}{
  \centering
  \makebox[\linewidth][s]{
    \begin{minipage}[t]{.32\linewidth}
      \centering
      \includegraphics[width=\linewidth]
      {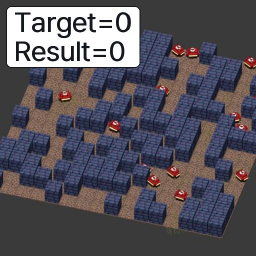}
    \end{minipage}
    \hfill
    \begin{minipage}[t]{.32\linewidth}
      \centering
      \includegraphics[width=\linewidth]
      {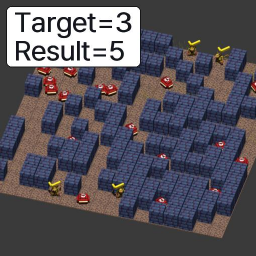}
    \end{minipage}
    \hfill
    \begin{minipage}[t]{.32\linewidth}
      \centering
      \includegraphics[width=\linewidth]
      {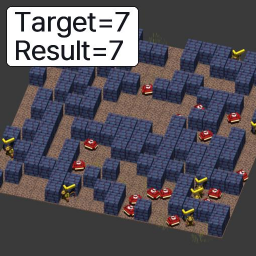}
    \end{minipage}
  }
}
&
\parbox[t]{\linewidth}{
  \centering
  \makebox[\linewidth][s]{
    \begin{minipage}[t]{.32\linewidth}
      \centering
      \includegraphics[width=\linewidth]
      {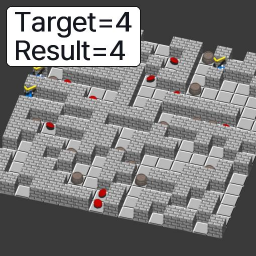}
    \end{minipage}
    \hfill
    \begin{minipage}[t]{.32\linewidth}
      \centering
      \includegraphics[width=\linewidth]
      {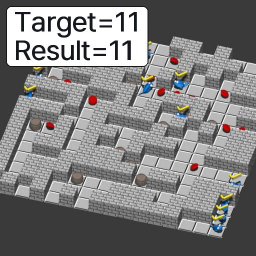}
    \end{minipage}
    \hfill
    \begin{minipage}[t]{.32\linewidth}
      \centering
      \includegraphics[width=\linewidth]
      {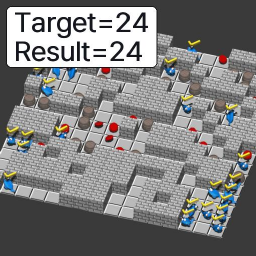}
    \end{minipage}
  }
}
\\

\bottomrule
\end{tabular}
\end{table*}

\subsection{Collectable Object Placement Task}

\begin{table*}[!h]
\centering
\caption{\textbf{Domain-specific grounding of shared collectable-object semantics.}
The shared descriptors \texttt{sparse}, \texttt{some}, and \texttt{plentiful}
correspond to different target numbers of collectable objects across domains.
\method{} grounds these descriptors according to each domain-specific scale,
producing collectable counts closer to their targets than the baseline.
\textit{Target} and \textit{Result} denote the desired and achieved numbers
of collectable objects, respectively.}
\label{tab:domain_specific_collectable_transition}
\scriptsize
\setlength{\tabcolsep}{2pt}
\renewcommand{\arraystretch}{1.0}

\begin{tabular}{@{}
>{\centering\arraybackslash}m{.075\textwidth}
>{\raggedright\arraybackslash\sloppy}m{.285\textwidth}
>{\raggedright\arraybackslash\sloppy}m{.285\textwidth}
>{\raggedright\arraybackslash\sloppy}m{.285\textwidth}
@{}}
\toprule
Instruction
& \instcell{In \textit{Pok\'emon}, pokeballs are 
  \texttt{\{sparse\textbar{}\allowbreak{}some\textbar{}\allowbreak{}plentiful\}}.}
& \instcell{In \textit{Dungeon}, treasures are 
  \texttt{\{sparse\textbar{}\allowbreak{}some\textbar{}\allowbreak{}plentiful\}}.}
& \instcell{In \textit{Doom}, items are
\texttt{\{sparse\textbar{}\allowbreak{}some\textbar{}\allowbreak{}plentiful\}}.}
\\
\midrule

VIPCGRL
&
\parbox[t]{\linewidth}{
  \centering
  \makebox[\linewidth][s]{
    \begin{minipage}[t]{.32\linewidth}
      \centering
      \includegraphics[width=\linewidth]
      {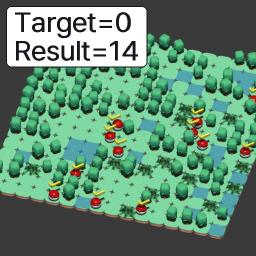}
    \end{minipage}
    \hfill
    \begin{minipage}[t]{.32\linewidth}
      \centering
      \includegraphics[width=\linewidth]
      {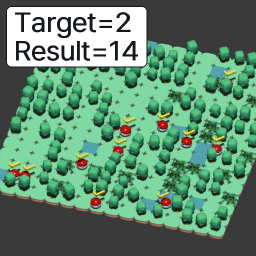}
    \end{minipage}
    \hfill
    \begin{minipage}[t]{.32\linewidth}
      \centering
      \includegraphics[width=\linewidth]
      {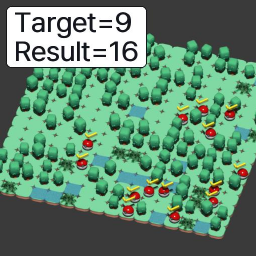}
    \end{minipage}
  }
}
&
\parbox[t]{\linewidth}{
  \centering
  \makebox[\linewidth][s]{
    \begin{minipage}[t]{.32\linewidth}
      \centering
      \includegraphics[width=\linewidth]
      {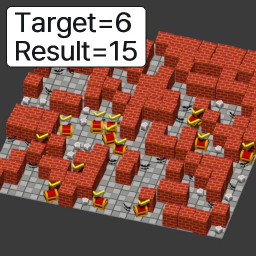}
    \end{minipage}
    \hfill
    \begin{minipage}[t]{.32\linewidth}
      \centering
      \includegraphics[width=\linewidth]
      {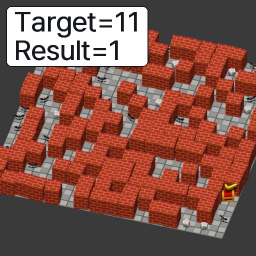}
    \end{minipage}
    \hfill
    \begin{minipage}[t]{.32\linewidth}
      \centering
      \includegraphics[width=\linewidth]
      {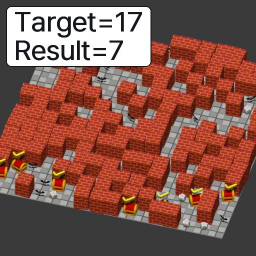}
    \end{minipage}
  }
}
&
\parbox[t]{\linewidth}{
  \centering
  \makebox[\linewidth][s]{
    \begin{minipage}[t]{.32\linewidth}
      \centering
      \includegraphics[width=\linewidth]
      {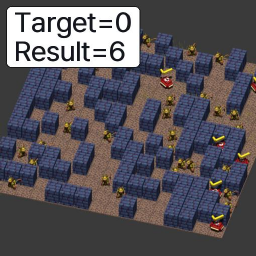}
    \end{minipage}
    \hfill
    \begin{minipage}[t]{.32\linewidth}
      \centering
      \includegraphics[width=\linewidth]
      {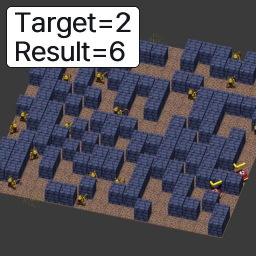}
    \end{minipage}
    \hfill
    \begin{minipage}[t]{.32\linewidth}
      \centering
      \includegraphics[width=\linewidth]
      {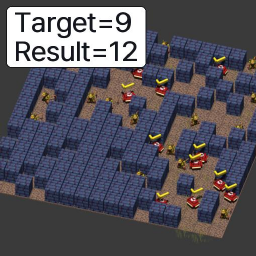}
    \end{minipage}
  }
}
\\

\method{}
&
\parbox[t]{\linewidth}{
  \centering
  \makebox[\linewidth][s]{
    \begin{minipage}[t]{.32\linewidth}
      \centering
      \includegraphics[width=\linewidth]
      {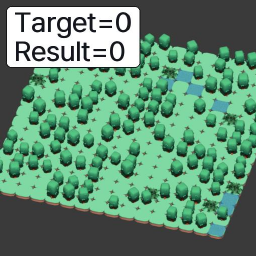}
    \end{minipage}
    \hfill
    \begin{minipage}[t]{.32\linewidth}
      \centering
      \includegraphics[width=\linewidth]
      {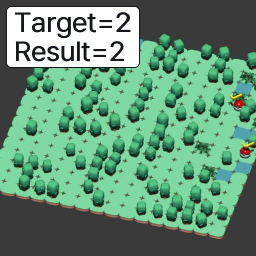}
    \end{minipage}
    \hfill
    \begin{minipage}[t]{.32\linewidth}
      \centering
      \includegraphics[width=\linewidth]
      {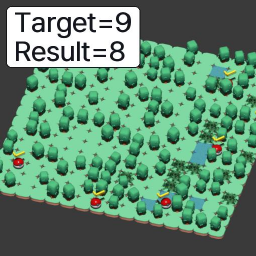}
    \end{minipage}
  }
}
&
\parbox[t]{\linewidth}{
  \centering
  \makebox[\linewidth][s]{
    \begin{minipage}[t]{.32\linewidth}
      \centering
      \includegraphics[width=\linewidth]
      {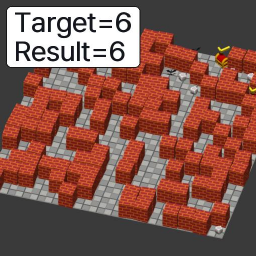}
    \end{minipage}
    \hfill
    \begin{minipage}[t]{.32\linewidth}
      \centering
      \includegraphics[width=\linewidth]
      {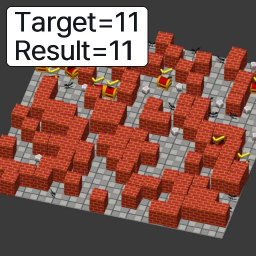}
    \end{minipage}
    \hfill
    \begin{minipage}[t]{.32\linewidth}
      \centering
      \includegraphics[width=\linewidth]
      {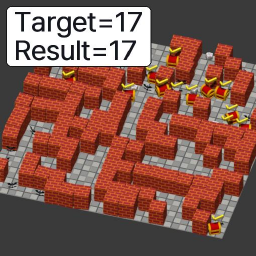}
    \end{minipage}
  }
}
&
\parbox[t]{\linewidth}{
  \centering
  \makebox[\linewidth][s]{
    \begin{minipage}[t]{.32\linewidth}
      \centering
      \includegraphics[width=\linewidth]
      {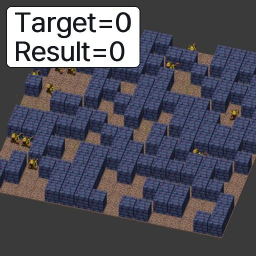}
    \end{minipage}
    \hfill
    \begin{minipage}[t]{.32\linewidth}
      \centering
      \includegraphics[width=\linewidth]
      {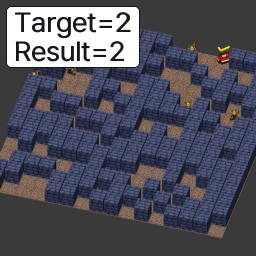}
    \end{minipage}
    \hfill
    \begin{minipage}[t]{.32\linewidth}
      \centering
      \includegraphics[width=\linewidth]
      {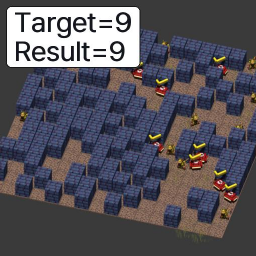}
    \end{minipage}
  }
}
\\

\bottomrule
\end{tabular}
\end{table*}

\clearpage

\section{Hyperparameter Settings}
\newlength{\configtablewidth}
\setlength{\configtablewidth}{0.6\columnwidth}

\newcolumntype{K}{>{\raggedright\arraybackslash}p{0.46\configtablewidth}}
\newcolumntype{V}{>{\raggedright\arraybackslash}p{0.50\configtablewidth}}

We provide the implementation details and hyperparameter settings used in our experiments. 
All level generation experiments are conducted on $16 \times 16$ grid-based maps. 
For reinforcement learning, we train the policy using PPO. 
For \method{}, we use a CLIP-style shared representation encoder and an additional reward decoder that predicts the reward type and condition value from the learned representation. 
Unless otherwise specified, we use the same hyperparameters across all seen/unseen game splits.

\FloatBarrier
\subsection{Shared Training Setup}

\begin{table}[!htbp]
\centering
\footnotesize
\caption{\textbf{Shared RL training setup.}
Common configuration used for all methods and experiments.}
\label{tab:shared_rl_setup}
\begin{tabular}{@{}K@{\hspace{0.04\configtablewidth}}V@{}}
\toprule
\texttt{config} & Value \\
\midrule
\multicolumn{2}{@{}l}{\textbf{PPO}} \\
\texttt{lr} & $1\times10^{-4}$ \\
\texttt{total\_timesteps} & $2\times10^{7}$ \\
\texttt{num\_steps} & 128 \\
\texttt{update\_epochs} & 10 \\
\texttt{NUM\_MINIBATCHES} & 4 \\
\texttt{GAMMA} & 0.99 \\
\texttt{GAE\_LAMBDA} & 0.95 \\
\texttt{CLIP\_EPS} & 0.2 \\
\texttt{ENT\_COEF} & 0.01 \\
\texttt{VF\_COEF} & 0.5 \\
\texttt{MAX\_GRAD\_NORM} & 0.5 \\
\texttt{activation} & relu \\
\texttt{hidden\_dims} & $(64, 256)$ \\
\midrule
\multicolumn{2}{@{}l}{\textbf{PCGRL Environment}} \\
\texttt{representation} & turtle \\
\texttt{map\_width} & 16 \\
\texttt{act\_shape} & $(1,1)$ \\
\texttt{max\_board\_scans} & 3.0 \\
\texttt{change\_pct} & $-1$ \\
\texttt{vrf\_size}/\texttt{arf\_size} & $-1$ (full $31{\times}31$) \\
\texttt{static\_tile\_prob}/\texttt{n\_freezies} & 0 \\
\midrule
\multicolumn{2}{@{}l}{\textbf{Protocol}} \\
\texttt{dataset\_reward\_enum} & $[0,1,2,3,4]$ \\
\texttt{seed} & $[0,1,2,3,4]$ \\
\texttt{game} & all \\
\bottomrule
\end{tabular}
\end{table}

\begin{table}[!htbp]
\centering
\footnotesize
\caption{\textbf{Shared representation encoder.}
Architecture, training configuration, and reward-decoder settings of the \method{} encoder.}
\label{tab:encoder_base}
\begin{tabular}{@{}K@{\hspace{0.04\configtablewidth}}V@{}}
\toprule
\texttt{config} & Value \\
\midrule
\multicolumn{2}{@{}l}{\textbf{Text Encoder (frozen)}} \\
Backbone & CLIP ViT-B/32 (12 layers, 512-d, 8 heads) \\
\texttt{token\_max\_len} & 77 \\
\texttt{freeze\_text\_enc} & true \\
\midrule
\multicolumn{2}{@{}l}{\textbf{State Encoder (trainable)}} \\
Architecture & \texttt{CNNResMapEncoder} ($64{\to}128{\to}256$) \\
\texttt{freeze\_state\_enc} & false \\
\midrule
\multicolumn{2}{@{}l}{\textbf{Shared / Training}} \\
\texttt{output\_dim} (embedding) & 64 \\
\texttt{dropout\_rate} & 0.3 \\
\texttt{batch\_size} & 2048 \\
\texttt{lr} & $1\times10^{-3}$ \\
\texttt{weight\_decay} & $1\times10^{-5}$ \\
\texttt{n\_epochs} & 3000 \\
\texttt{train\_ratio} & 0.99 \\
\texttt{split\_seed} & 42 \\
\texttt{instruction\_prefix} & name \\
\midrule
\multicolumn{2}{@{}l}{\textbf{Reward Decoder + Losses}} \\
decoder \texttt{hidden\_dim} & 128 \\
decoder \texttt{num\_layers} & 2 \\
\texttt{num\_reward\_classes} & 5 \\
\texttt{contrastive\_weight} & 1.0 \\
\texttt{cls\_weight} & 1.0 \\
\texttt{reg\_weight} & 1.0 \\
\texttt{regression\_loss} & mae \\
\texttt{delta\_weight} ($\mathcal{L}_{\text{dir}}$) & 0.03 \\
\texttt{decoder\_nograd} ($\mathcal{L}_{\text{dec}}$) & false \\
\bottomrule
\end{tabular}
\end{table}

\FloatBarrier
\subsection{Main Experiment Training Setup}

\begin{table}[!htbp]
\centering
\footnotesize
\caption{\textbf{Unseen-domain data scaling.}
Configuration for scaling RL training in unseen domains using predicted reward supervision.}
\label{tab:exp_unseenrate}
\begin{tabular}{@{}K@{\hspace{0.04\configtablewidth}}V@{}}
\toprule
\texttt{config} & Value \\
\midrule
\texttt{game} & all \\
\texttt{unseen\_games} & \{pk, dg, zd, dm, sk\} \\
\texttt{unseen\_ratio} & \{0.0, 0.03, 0.1, 0.4, 0.7, 1.0\} \\
\texttt{seen\_ratio} & 0.1 \\
\texttt{delta\_weight} & 0.03 \\
\texttt{decoder\_nograd} & false \\
\bottomrule
\end{tabular}
\end{table}

\begin{table}[!htbp]
\centering
\footnotesize
\caption{\textbf{Baseline configurations.}
Model-specific configurations used to evaluate generalization to different unseen games.}
\label{tab:baseline_differences}
\begin{tabular}{@{}K@{\hspace{0.04\configtablewidth}}V@{}}
\toprule
\texttt{config} & Value \\
\midrule
\texttt{unseen\_games} & \{pk, dg, zd, dm, sk\} \\
\midrule
\multicolumn{2}{@{}l}{\textbf{VLM-RM}} \\
\texttt{model} & \texttt{finetuned\_clip} \\
\texttt{use\_clip} & true \\
\texttt{encoder.model} & \texttt{clip} \\
\texttt{use\_pretrained\_clip\_reward} & true \\
\texttt{nlp\_input\_dim}  & 512 \\
\texttt{clip\_input\_channel} & 3 \\
\midrule
\multicolumn{2}{@{}l}{\textbf{IPCGRL}} \\
\texttt{model} & \texttt{nlpconv} \\
\texttt{use\_nlp}/\texttt{nlp\_input\_dim} & true / 768 \\
\texttt{encoder.model} & \texttt{mlp} \\
\texttt{embed\_type} & bert \\
\midrule
\multicolumn{2}{@{}l}{\textbf{MIPCGRL}} \\
\texttt{model} & \texttt{nlpconv} \\
\texttt{use\_nlp} / \texttt{nlp\_input\_dim} & true / 768 \\
\texttt{encoder.model} & \texttt{mlp} \\
\texttt{embed\_type} & bert \\
\texttt{is\_mipcgrl} & true \\
\texttt{classifier\_weight} & 1.0 \\
\midrule
\multicolumn{2}{@{}l}{\textbf{VIPCGRL}} \\
\texttt{model} & \texttt{cnnclipconv} \\
\texttt{use\_clip} & true \\
\texttt{encoder.model} & \texttt{cnnclip} \\
\texttt{nlp\_input\_dim} & 64 \\
\texttt{coef\_human\_sim} & 30 \\
\midrule
\multicolumn{2}{@{}l}{\textbf{\method{}}} \\
\texttt{model} & \texttt{cnnclipconv} \\
\texttt{use\_clip} & true \\
\texttt{encoder.model} & \texttt{cnnclip} \\
\texttt{use\_decoder\_reward\_shaping} & true \\
\texttt{reward\_decoder\_mode} & unseen \\
\texttt{coef\_human\_sim} & 0 \\
\bottomrule
\end{tabular}
\end{table}

\begin{table}[!htbp]
\centering
\footnotesize
\caption{\textbf{Full-shot domain scaling.}
Configuration for full-shot evaluation with varying numbers of game domains.}
\label{tab:exp_fullshot_domain}
\begin{tabular}{@{}K@{\hspace{0.04\configtablewidth}}V@{}}
\toprule
\texttt{config} & Value \\
\midrule
\texttt{game} & \{dgpk, skzd, pkdm\} (2-dom) \\
 & \{dgpksk, pkdmzd, skdmzd\} (3-dom) \\
 & all (5-dom) \\
\texttt{unseen\_games} & --- \\
\texttt{unseen\_ratio} & --- \\
\texttt{seen\_ratio} & 1.0 \\
\texttt{delta\_weight} & 0.03 \\
\texttt{decoder\_nograd} & false \\
\bottomrule
\end{tabular}
\end{table}

\newpage
\FloatBarrier
\subsection{Discussion Experiment Training Setup}

\begin{table}[!htbp]
\centering
\footnotesize
\caption{\textbf{Source-to-target transfer.}
Configuration for pairwise source-to-target transfer under few-shot adaptation.}
\label{tab:exp_source_target}
\begin{tabular}{@{}K@{\hspace{0.04\configtablewidth}}V@{}}
\toprule
\texttt{config} & Value \\
\midrule
\texttt{game} & source + target \\
 & source $\in$ \{4 non-target games, none\} \\
\texttt{unseen\_games} & \{dg, dm, pk, sk, zd\} (target) \\
\texttt{unseen\_ratio} & 0.03 \\
\texttt{seen\_ratio} & 0.1 \\
\texttt{delta\_weight} & 0.03 \\
\texttt{decoder\_nograd} & false \\
\bottomrule
\end{tabular}
\end{table}

\FloatBarrier
\subsection{Appendix Experiment Configurations}

\begin{table}[!htbp]
\centering
\footnotesize
\caption{\textbf{Instruction-variation ablation.}
Configuration for the ablation study on natural-language instruction variants.}
\label{tab:exp_prefix}
\begin{tabular}{@{}K@{\hspace{0.04\configtablewidth}}V@{}}
\toprule
\texttt{config} & Value \\
\midrule
\texttt{game} & all \\
\texttt{unseen\_games} & \{pk, dg, zd, dm, sk\} \\
\texttt{unseen\_ratio} & 0.03 \\
\texttt{seen\_ratio} & 0.1 \\
\texttt{delta\_weight} & 0.03 \\
\texttt{decoder\_nograd} & false \\
\texttt{instruction\_prefix} & \{name+desc, name, desc, none\} \\
\bottomrule
\end{tabular}
\end{table}

\begin{table}[!htbp]
\centering
\footnotesize
\caption{\textbf{Reward-decoder ablation.}
Configuration for analyzing reward-decoder training in the few-shot unseen-game setting.}
\label{tab:exp_loss_ablation}
\begin{tabular}{@{}K@{\hspace{0.04\configtablewidth}}V@{}}
\toprule
\texttt{config} & Value \\
\midrule
\texttt{game} & all \\
\texttt{unseen\_games} & \{pk, dg, zd, dm, sk\} \\
\texttt{unseen\_ratio} & 0.03 \\
\texttt{seen\_ratio} & 0.1 \\
\texttt{delta\_weight} ($\mathcal{L}_{\text{dir}}$) & \{0.0, 0.03\} \\
\texttt{decoder\_nograd} ($\mathcal{L}_{\text{dec}}$) & \{false, true\} \\
\bottomrule
\end{tabular}
\end{table}

\FloatBarrier

\clearpage

\section{Environment and Dataset}
\label{app:environment_dataset}

This section separates two components that serve different purposes in our
framework. The dataset preprocessing pipeline converts levels from five
source domains into text--level--reward triples for representation and reward
learning.  The online RL environment provides a shared editing process
in which a policy generates a level conditioned on one of these instructions.
Both components use the same tile abstraction and feature-measurement
functions, ensuring that the condition attached to an offline sample has the
same operational meaning when used as an online reward target.

\subsection{Multi-Domain Dataset Construction}
\label{app:dataset_construction}

\subsubsection{Source Data and Sampling Protocol}

We construct the dataset from five publicly available game-level sources:
Dungeon \cite{baek2025human}, \pokemon{} \cite{merino2023five}, Doom and
Zelda from the Video Game Level Corpus (VGLC) \cite{VGLC}, and Sokoban from
the Boxoban dataset \cite{guez2019investigation}.  Because these sources differ
in map size, tile vocabulary, and dataset organization, we first apply the
domain-specific procedures in Table~\ref{tab:domain_preprocessing} and then map every level to a $16\times16$ grid.

For all reported experiments, we retain exactly 1,000 distinct source levels per domain.
Subsampling is performed at the source level before task-specific copies are constructed, ensuring that all reward annotations derived from the same level remain together.
This produces 5,000 distinct level states and $5{,}000 \times 5 = 25{,}000$ candidate task records.
We then exclude domain--task pairs for which the corresponding task property is not meaningfully represented in the domain, along with the specified long-tailed outliers.
The resulting dataset contains 21,916 text--level--reward records.

\begin{table*}[!b]
\centering
\scriptsize
\setlength{\tabcolsep}{4pt}
\renewcommand{\arraystretch}{1.18}
\caption{\textbf{Domain-specific level preprocessing.}
All operations precede the common tile mapping.}
\begin{tabular}{@{}p{0.09\textwidth}p{0.20\textwidth}p{0.64\textwidth}@{}}
\toprule
Domain & Source format & Preprocessing and augmentation \\
\midrule

Doom
& VGLC Doom and Doom~II text maps
& Each large map is divided into non-overlapping $16\times16$ windows, with
out-of-bounds cells padded as void.  A window is retained when it contains at
most 64 void cells, at most 235 floor-plus-void cells, and at least one event
tile (enemy or object).  Up to 1,000 windows are retained. \\

\pokemon{}
& $10\times10$ one-hot tile maps
& We remove known duplicates and maps in which one native tile occupies at
least $95\%$ of the original grid.  The map is edge-padded by three cells on
each side; terrain tiles are preserved in the padding, while other repeated
boundary objects are replaced by floor.  Samples with at least 250 occurrences
of one tile after padding are removed.  Grass is treated as encounter terrain
and mapped to the hazard category.  Clockwise $90^\circ$ rotation is used to
augment the filtered set before the 1,000-level cap is applied. \\

Sokoban
& Boxoban $10\times10$ puzzles
& The wall/floor structure is resized to $16\times16$ by nearest-neighbor
interpolation, whereas boxes and the player are relocated according to their
normalized coordinates so that their counts are not multiplied by resizing.
We select 1,000 levels by greedy max--min sampling in an eight-dimensional
structural feature space containing global and quadrant wall ratios, floor
ratio, box count, and player count.  Box counts are then varied over the range
1--12. \\

Dungeon
& $16\times16$ integer grids
& We discard malformed arrays and filter over-represented legacy condition
groups.  Within each legacy direction-instruction group, the first half in
key order is retained, and the preprocessing pool is capped at 4,000 levels.
To provide variation for the collectable task, each floor tile is independently
replaced by a treasure with probability $0.1$. \\

Zelda
& VGLC room maps
& Non-empty $16\times11$ rooms are extracted.  One outer row and column are
removed from each side, giving a $14\times9$ interior; its shorter axis is
resized by nearest-neighbor interpolation to obtain $14\times14$, followed by
one-cell wall padding.  Original, clockwise-rotated, and vertically reflected
variants are generated.  Missing mob and object tiles are filled at valid
floor locations, and augmented copies of structurally uniform rooms are
removed. \\

\bottomrule
\end{tabular}
\label{tab:domain_preprocessing}
\end{table*}

\subsubsection{Unified Tile and State Representation}
\label{app:tile_representation}

Native tiles are mapped by functional role to five shared categories:
\tile{Empty}, \tile{Wall}, \tile{Interactable}, \tile{Hazard}, and
\tile{Collectable}.  Table~\ref{tab:tile_categories} gives the native elements
used by the three count tasks.  A dash indicates that the source domain does
not define the corresponding task.  This abstraction intentionally preserves
domain-specific realizations: for example, an interactable denotes a box in
Sokoban but a spawn, water, door, or other interaction-related structure in
other domains.

\begin{table*}[!h]
\centering
\small
\setlength{\tabcolsep}{3pt}
\renewcommand{\arraystretch}{1.15}
\caption{\textbf{Shared tile categories and their domain-specific realizations.}
The category index is used by both the offline encoder and the online
environment. Dashes denote unsupported domain--task pairs.}
\begin{tabular}{@{}c p{0.13\textwidth} p{0.17\textwidth}
                p{0.11\textwidth} p{0.11\textwidth} p{0.11\textwidth}
                p{0.11\textwidth} p{0.11\textwidth}@{}}
\toprule
Index & Category & Functional meaning & Doom & \pokemon{} & Sokoban & Dungeon & Zelda \\
\midrule
0 & \tile{Empty}
& Traversable background
& floor, stair & floor & floor, player & floor & floor \\
1 & \tile{Wall}
& Impassable structure
& wall, void & wall, tree, fence, house & wall & wall & wall, flood \\
2 & \tile{Interactable}
& Interaction-related structure
& spawn, danger, door & spawn, water & box & -- & door, block, start \\
3 & \tile{Hazard}
& Enemy or threatening element
& demon & grass & -- & bat & monster \\
4 & \tile{Collectable}
& Obtainable item
& item & pok\'{e}ball & -- & treasure & ruby \\
\bottomrule
\end{tabular}

\label{tab:tile_categories}
\end{table*}

For representation learning, the mapped level is converted to five one-hot
tile channels and concatenated with normalized horizontal and vertical
coordinate channels and a five-dimensional domain one-hot vector broadcast
over the spatial dimensions, yielding
$\mathbf{x}_s \in \mathbb{R}^{16 \times 16 \times 12}$.

\subsubsection{Task Features and Reward Annotations}
\label{app:dataset_annotation}

Let $\mathcal{P}=\{\tile{Empty},\tile{Hazard},\tile{Collectable}\}$ denote the
shared passable set.  In particular, \tile{Interactable} is excluded from
connectivity calculations.  For every preprocessed level $s$, we compute the
following five feature functions using the same implementation later used by
the RL reward:
\begin{align}
f_{\mathrm{RG}}(s)
&= N_{\mathrm{cc}}(s;\mathcal{P}),\\
f_{\mathrm{PL}}(s)
&= \max_{u,v\in\mathcal{P}} d_s(u,v),\\
f_{\mathrm{IC}}(s)
&= \#\tile{Interactable}(s),\\
f_{\mathrm{HZ}}(s)
&= \#\tile{Hazard}(s),\\
f_{\mathrm{CL}}(s)
&= \#\tile{Collectable}(s),
\end{align}
where $N_{\mathrm{cc}}$ is the number of 4-connected components and
$d_s(u,v)$ is the shortest-path distance between passable cells in $s$.
The path-length feature is therefore the traversable graph diameter.
Each candidate annotation stores the task identifier $k$ and the unnormalized
measurement $v=f_k(s)$; it does not replace $v$ by the ordinal language label.

Dungeon--Interactable, Sokoban--Hazard, and Sokoban--Collectable are
unsupported.  Their generated instruction field is marked \texttt{None}, and
these records are discarded before training.  Consequently, the balanced
1,000-level pool contains 22,000 supported text--level--reward candidates
before outlier removal.  We additionally remove three long-tailed regions of
the data: Dungeon path length $\geq80$, \pokemon{} interactable count
$\geq150$, and \pokemon{} collectable count $\geq29$.  This filtering is
applied identically to representation training and instruction-conditioned RL.

\subsubsection{Condition Language Construction}
\label{app:instruction_generation}

\begin{figure}[!t]
\centering
\includegraphics[width=\linewidth]{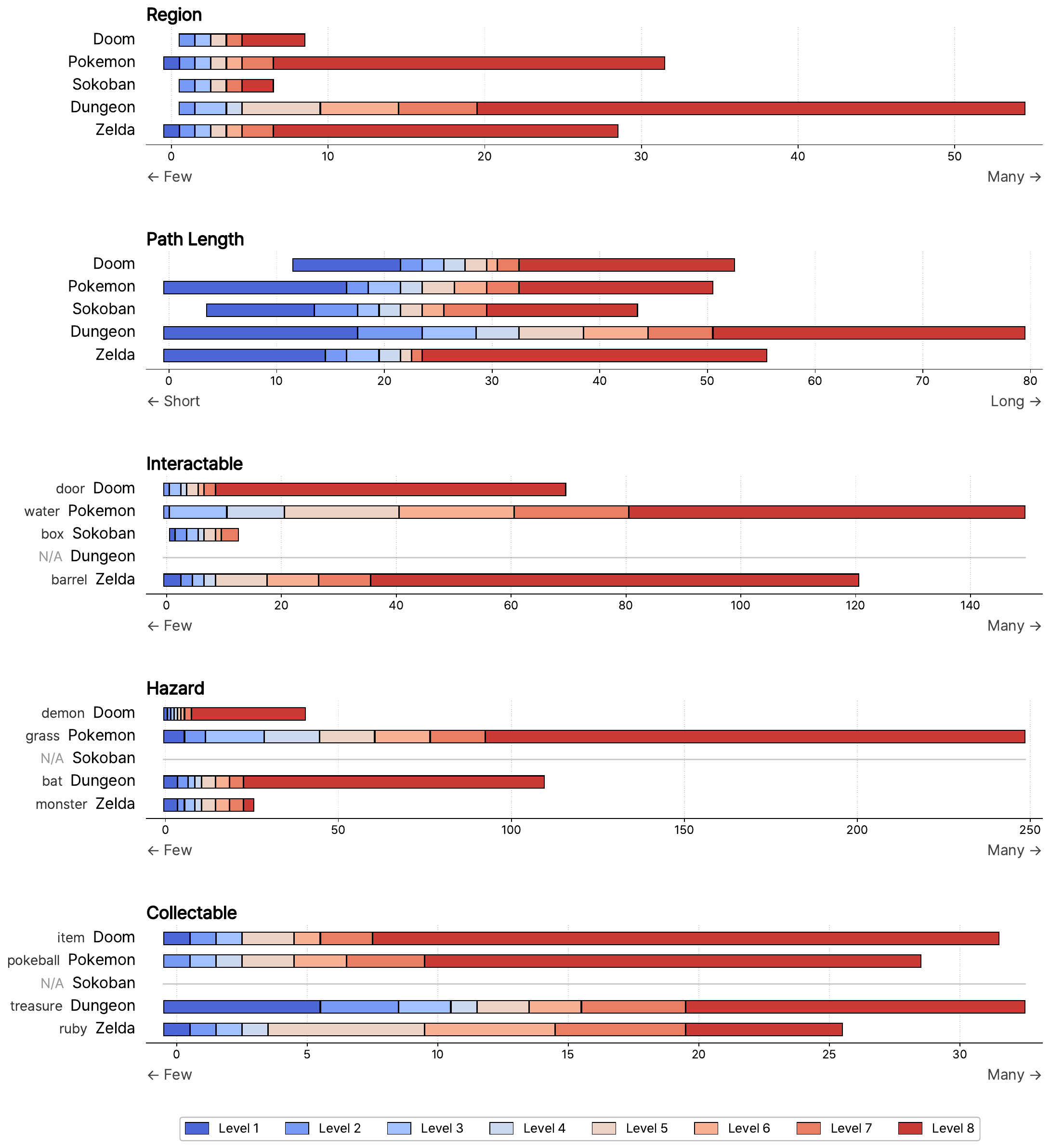}
\caption{\textbf{Domain- and task-specific ordinal intervals.}
Each colored segment is one of eight language levels.  Segment width shows
its numerical span, not its number of samples.  Gray N/A entries are not used
for instruction generation or evaluation.}
\label{fig:feature_thresholds}
\end{figure}

Raw feature scales differ substantially across domains.  We therefore assign
each supported domain--task pair seven fixed thresholds, producing eight
ordinal levels from low to high.  These levels control linguistic intensity
but do not alter the numerical target retained in the reward annotation.
Thus, an ordinal phrase such as ``many hazards'' denotes a high relative
condition within a particular domain rather than a shared absolute tile count.
Figure~\ref{fig:feature_thresholds} reports the complete domain-specific
intervals.

For each supported record, the annotation pipeline renders both the native
and unified maps and prompts \texttt{gpt-5.4-mini} to produce two descriptions:
one using native domain terminology and one using the shared category names.
Generation uses a maximum of 300 output tokens and temperature 2.0 through the
Batch API.  The prompt requires one factual sentence of at most ten words,
forbids explicit numerical values and design-command phrasing, and supplies
the domain, task definition, ordinal level, tile legend, and both map views.
The main experiments use the native-term description and prepend the explicit
domain name; the unified description is retained to support the lexical-variation ablations in Section~\ref{app:condition_terminology_variation}.

Each final sample is represented as
\begin{equation}
    (t,s,r)
    =
    \left(
        \text{instruction},
        \text{unified level},
        (k,v)
    \right),
\end{equation}
where $k\in\{\mathrm{RG},\mathrm{PL},\mathrm{IC},\mathrm{HZ},\mathrm{CL}\}$ and
$v=f_k(s)$.

\clearpage

\begin{table*}[!ht]
\caption{\textbf{Dataset samples.} Each sample consists of a level state, a natural-language instruction, and a numerical condition.}
\vspace{-0.12cm}
\centering

\small
\label{tab:dataset_sample}
\setlength{\tabcolsep}{4pt}
\renewcommand{\arraystretch}{1.0}

\begin{tabular}{@{}
>{\centering\arraybackslash}m{.07\textwidth}
>{\centering\arraybackslash}m{.08\textwidth}
>{\raggedright\arraybackslash\sloppy}m{.15\textwidth}
>{\raggedright\arraybackslash\sloppy}m{.15\textwidth}
>{\raggedright\arraybackslash\sloppy}m{.15\textwidth}
>{\raggedright\arraybackslash\sloppy}m{.15\textwidth}
>{\raggedright\arraybackslash\sloppy}m{.15\textwidth}
@{}}

\toprule
\multirow{6}{*}{Doom} & Level & 
      \centering\arraybackslash\includegraphics[width=0.9\linewidth]{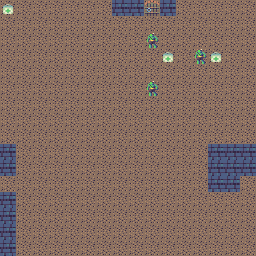} &
      \centering\arraybackslash\includegraphics[width=0.9\linewidth]{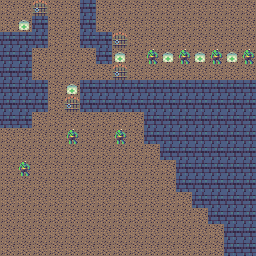} &
      \centering\arraybackslash\includegraphics[width=0.9\linewidth]{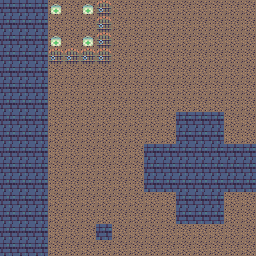} &
      \centering\arraybackslash\includegraphics[width=0.9\linewidth]{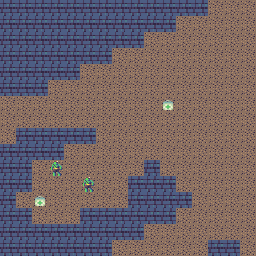} &
      \centering\arraybackslash\includegraphics[width=0.9\linewidth]{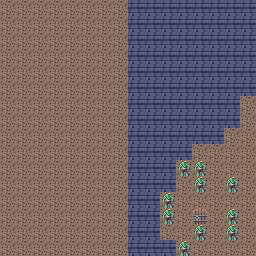} \\
      \cline{2-7} \noalign{\vskip 1pt}

& Instruction &
      Few separate passable clusters appear here. &
      Traversable paths are moderately long. &
      Doors are numerous. &
      Limited demons appear across the map. &
      Items are rare. \\ \cline{2-7} \noalign{\vskip 1pt}
& Task & Region & Path Length & Interactable & Hazard & Collectable \\ 
& Condition &
      1 &
      26 &
      7 &
      2 &
      0 \\

\midrule
\multirow{6}{*}{\pokemon{}} & Level & 
      \centering\arraybackslash\includegraphics[width=0.9\linewidth]{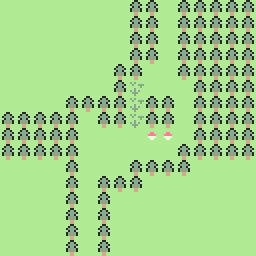} &
      \centering\arraybackslash\includegraphics[width=0.9\linewidth]{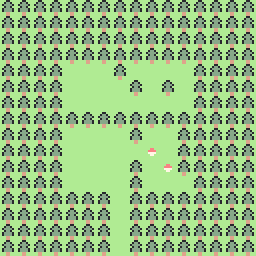} &
      \centering\arraybackslash\includegraphics[width=0.9\linewidth]{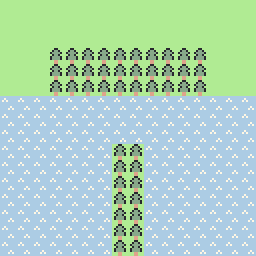} &
      \centering\arraybackslash\includegraphics[width=0.9\linewidth]{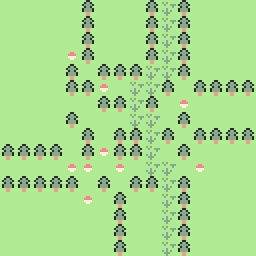} &
      \centering\arraybackslash\includegraphics[width=0.9\linewidth]{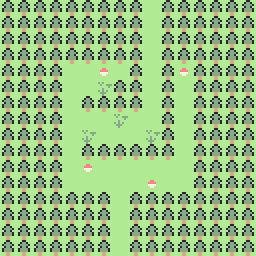} \\ \cline{2-7} \noalign{\vskip 1pt}
      
& Instruction &
      Multiple separate walkable zones. &
      Tiny traversable paths dominate. &
      Waters are abundant. &
      Grasses are limited. &
      Reasonable pokeballs are scattered here.\\ \cline{2-7} \noalign{\vskip 1pt}
& Task & Region & Path Length & Interactable & Hazard & Collectable \\ 
& Condition &
      4 &
      12 &
      146 &
      20 &
      4 \\

\midrule
\multirow{6}{*}{Sokoban}
& Level & 
      \centering\arraybackslash\includegraphics[width=0.9\linewidth]{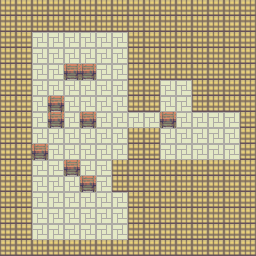} &
      \centering\arraybackslash\includegraphics[width=0.9\linewidth]{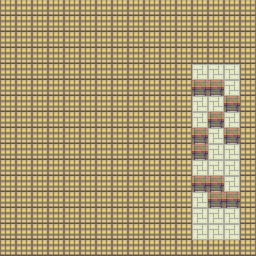} &
      \centering\arraybackslash\includegraphics[width=0.9\linewidth]{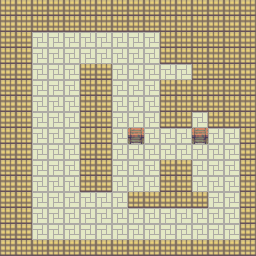} &
      \centering\arraybackslash\includegraphics[width=0.9\linewidth]{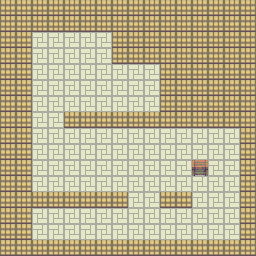} &
      \centering\arraybackslash\includegraphics[width=0.9\linewidth]{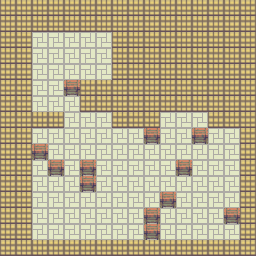} \\
       \cline{2-7} \noalign{\vskip 1pt}
 & Instruction &
      A moderate number of regions appear. &
      Many separate empty areas. &
      A medium-long path spans the empty space. &
      Few boxes are present. &
      Many boxes are scattered throughout. \\ \cline{2-7} \noalign{\vskip 1pt}
& Task & Region & Region & Path Length & Interactable & Interactable \\
& Condition &
      2 &
      5 &
      24 &
      1 &
      12 \\

\midrule
\multirow{5}{*}{Dungeon}
& Level & 
      \centering\arraybackslash\includegraphics[width=0.9\linewidth]{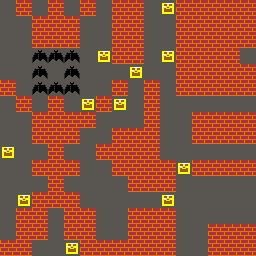} &
      \centering\arraybackslash\includegraphics[width=0.9\linewidth]{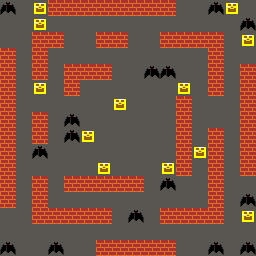} &
      \centering\arraybackslash\includegraphics[width=0.9\linewidth]{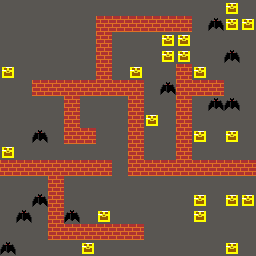} &
      \centering\arraybackslash\includegraphics[width=0.9\linewidth]{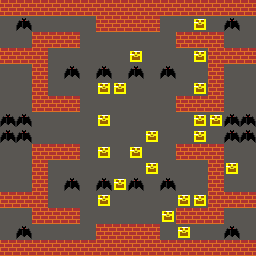} &
      \centering\arraybackslash\includegraphics[width=0.9\linewidth]{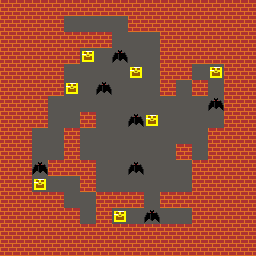} \\ \cline{2-7} \noalign{\vskip 1pt}
& Instruction &
      Several separate passable areas exist. &
      A condensed route spans the map. &
      The map has a lengthy path. &
      Many bats scatter the map. &
      Treasures are sparse. \\ \cline{2-7} \noalign{\vskip 1pt}
& Task & Region & Path Length & Path Length & Hazard & Collectable \\
& Condition &
      6 &
      30 &
      60 &
      20 &
      7 \\
       
\midrule
\multirow{6}{*}{Zelda} 
& Level &
      \centering\arraybackslash\includegraphics[width=0.9\linewidth]{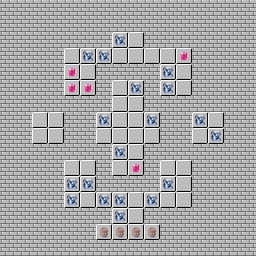} &
      \centering\arraybackslash\includegraphics[width=0.9\linewidth]{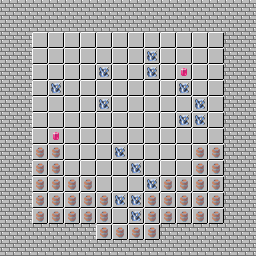} &
      \centering\arraybackslash\includegraphics[width=0.9\linewidth]{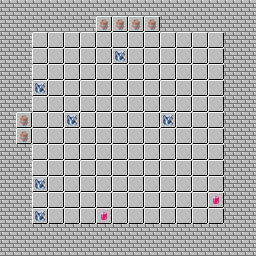} &
      \centering\arraybackslash\includegraphics[width=0.9\linewidth]{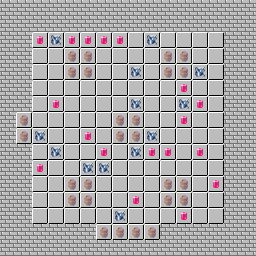} &
      \centering\arraybackslash\includegraphics[width=0.9\linewidth]{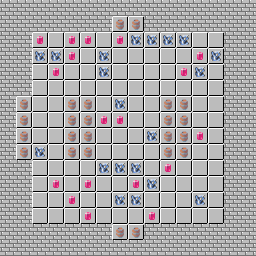} \\
       \cline{2-7} \noalign{\vskip 1pt}
& Instruction &
      Numerous disconnected regions. &
      The path is fairly short. &
      Limited barrels appear. &
      Monsters are moderately scattered. &
      Many rubies are scattered throughout. \\ \cline{2-7} \noalign{\vskip 1pt}
& Task & Region & Path Length & Interactable & Hazard & Collectable \\  
& Condition &
      5 &
      17 &
      6 &
      13 &
      18 \\

\bottomrule
\end{tabular}
\end{table*}

\clearpage

\subsection{Task-Wise Condition Normalization}
\label{app:condition_normalization}

Raw target conditions have substantially different numerical ranges across
level-design tasks. We therefore apply a logarithmic transformation followed
by task-wise min--max normalization. For a raw condition value $x_i$ associated
with reward type $k$, the normalized condition is
\begin{equation}
    u_i
    =
    \log\left(1+\max(x_i,0)\right),
    \qquad
    c_i
    =
    \mathcal{N}_k(x_i)
    =
    \frac{u_i-m_k}{M_k-m_k},
\end{equation}
where $m_k=\min_{i:y_i=k}u_i$ and $M_k=\max_{i:y_i=k}u_i$.

The statistics are computed by pooling samples from all domains within each
reward type. Although the normalization is task-specific, each task uses a
single global pair of statistics shared throughout ReWARD. These statistics
are fixed and reused across all domains, evaluation folds, and training stages,
rather than being estimated separately for each domain or experiment.

Table~\ref{tab:condition_normalization} reports the global normalization
statistics used in our experiments. Because the minimum raw value is zero for
every task, $m_k=0$ and the normalization reduces to
$c_i=\log(1+x_i)/M_k$. This transformation compresses the different raw
condition ranges and maps the target conditions of each task to $[0,1]$.

\begin{table}[!h]
\centering
\footnotesize
\caption{\textbf{Global task-wise condition-normalization statistics used
throughout ReWARD.} Statistics are computed from samples pooled across all
domains for each reward type and fixed across all experiments. Here, $n$
denotes the number of pooled samples.}
\label{tab:condition_normalization}
\begin{tabular}{lrrrrr}
\toprule
Task & $n$ & Raw min & Raw max & $m_k$ & $M_k$ \\
\midrule
Region       & 5000 & 0 & 43  & 0.000000 & 3.784190 \\
Path Length  & 4991 & 0 & 76  & 0.000000 & 4.343805 \\
Interactable & 3950 & 0 & 149 & 0.000000 & 5.010635 \\
Hazard       & 4000 & 0 & 248 & 0.000000 & 5.517453 \\
Collectable  & 3975 & 0 & 31  & 0.000000 & 3.465736 \\
\bottomrule
\end{tabular}
\end{table}

For reward instantiation, a predicted normalized condition is mapped back to
its original task scale using
\begin{equation}
    \mathcal{N}^{-1}_k(c)
    =
    \exp\left(m_k+c(M_k-m_k)\right)-1.
\end{equation}

\clearpage
\subsection{Multi-Game Level Generation Environment}
\label{app:rl_environment}

\subsubsection{Map Initialization and Policy Observation}
\label{app:rl_observation}

The online environment uses the same five editable categories as the dataset
and adds a non-editable \tile{Border} value for observation padding.  At reset,
each cell of the $16\times16$ editable map is sampled independently with
probabilities $0.30$ for \tile{Empty}, $0.40$ for \tile{Wall}, and $0.10$ for
each of \tile{Interactable}, \tile{Hazard}, and \tile{Collectable}.  We do not
freeze any initially placed tiles.  All five categories remain editable in
every domain; the N/A entries in Table~\ref{tab:tile_categories} restrict only
which instructions and task evaluations are defined for a domain.

Following the PCGRL formulation \cite{khalifa2020pcgrl}, we use the
\emph{Turtle} representation with a single editing agent initialized at the
map center.  The policy receives a $31\times31$ agent-centered receptive field,
which is the full $16\times16$ board padded with \tile{Border}.  Each cell
contains a one-hot vector over \tile{Border} and the five editable categories,
followed by one binary frozen-cell channel. The map observation therefore has
shape $31\times31\times7$; the frozen-cell channel is present for interface
consistency but is zero on editable map cells in our experiments.  For
\method{}, the 64-dimensional instruction representation is supplied separately
through the policy's language-observation vector.

\subsubsection{Action Space and Episode Horizon}
\label{app:rl_action}

At each step, the agent chooses one of nine discrete actions: five tile-writing
actions and four movements (up, down, left, and right).  A writing action
replaces the tile at the current agent position with the selected category.
A movement action changes only the agent position; attempts to cross the map
boundary are ignored.  The agent may revisit and overwrite a cell.  With
$\texttt{max\_board\_scans}=3$, the episode horizon is
\begin{equation}
    T
    =
    (16\cdot16)\times2\times3
    =
    1{,}536
\end{equation}
environment steps.  Episodes are not terminated early by a map-change
threshold.

\subsubsection{Executable Task Rewards}
\label{app:tasks_rewards}

For task $k$ and target $v$, the environment rewards the decrease in a
task-specific loss:
\begin{equation}
    \Delta_k(s_{t-1},s_t;v)
    =
    \mathcal{L}_k(s_{t-1};v)
    -
    \mathcal{L}_k(s_t;v).
\end{equation}
The losses are
\begin{align}
    \mathcal{L}_{\mathrm{RG}}(s;v)
    &=
    \left|f_{\mathrm{RG}}(s)-v\right|,\\
    \mathcal{L}_{\mathrm{PL}}(s;v)
    &=
    \left|f_{\mathrm{PL}}(s)-v\right|
    +
    0.5\left|f_{\mathrm{RG}}(s)-1\right|,\\
    \mathcal{L}_{k}(s;v)
    &=
    \left|f_k(s)-v\right|,
    \qquad
    k\in\{\mathrm{IC},\mathrm{HZ},\mathrm{CL}\}.
\end{align}
The auxiliary term in $\mathcal{L}_{\mathrm{PL}}$ discourages disconnected
solutions whose local paths happen to match the target length.

The implementation supports an optional spatial-spread improvement term for
the three count tasks, computed from the normalized mean pairwise Manhattan
distance between target tiles.  We set its weight to zero in the reported
experiments, so the executable count reward is determined by target-count
error only.  A small auxiliary penalty discourages changes that increase the
number of \emph{non-target} special tiles.  Let
$\Delta n_{\neg k}^{\mathrm{special}}$ denote the change in the total number of
\tile{Interactable}, \tile{Hazard}, and \tile{Collectable} tiles after excluding
the category optimized by $k$.  The final reward is
\begin{equation}
    R_t^{(k)}
    =
    \operatorname{clip}\!\left(
        w_k\Delta_k(s_{t-1},s_t;v)
        -
        \lambda_{\mathrm{sp}}
        \Delta n_{\neg k}^{\mathrm{special}},
        -2,2
    \right),
    \label{eq:environment_reward}
\end{equation}
where
\begin{align}
    w_{\mathrm{RG}}&=1.111,
    &w_{\mathrm{PL}}&=2.275,\\
    w_{\mathrm{IC}}=w_{\mathrm{HZ}}=w_{\mathrm{CL}}&=0.8912,
    &\lambda_{\mathrm{sp}}&=0.05.
\end{align}
The reward is evaluated after every action.  Because it is defined as a
difference of losses, an edit receives positive reward precisely when it moves
the current level closer to the requested condition, while movement actions
normally receive zero reward.

\clearpage

\section{Hardware and Computational Resources}
All experiments were conducted on a compute node equipped with 8 NVIDIA L40 GPUs with 48\,GB of memory, dual AMD EPYC 9274F processors, and 377\,GB of system memory, running Ubuntu 22.04. The framework was implemented in JAX 0.6.0 with CUDA 13 acceleration and used 600 parallel environments. Each training run was executed on a single GPU. Each encoder training run required approximately 3 hours of wall-clock time, while each downstream RL training run required approximately 30 minutes.

\end{document}